\documentclass{article}
\usepackage{ijcai27}

\usepackage{times}
\usepackage{xcolor}
\usepackage{url}
\usepackage[hidelinks]{hyperref}
\usepackage[utf8]{inputenc}
\usepackage[small]{caption}
\usepackage{graphicx}
\usepackage{tikz}
\usetikzlibrary{arrows.meta}
\usepackage{amsmath}
\usepackage{amsthm}
\usepackage{amssymb}
\usepackage{booktabs}
\usepackage{array}
\usepackage{algorithm}
\usepackage{algorithmic}
\newtheorem{proposition}{Proposition}

\newcommand{\std}[1]{{\scriptsize$\pm$#1}}
\newcommand{\sig}{$^{*}$}

\newcommand{\Amat}{A}
\newcommand{\cons}{A^{*}}
\newcommand{\negcons}{\mathrm{Neg}A^{*}}
\newcommand{\numk}{\mathrm{num}_k}
\newcommand{\denk}{\mathrm{den}_k}
\newcommand{\lbce}{\mathcal{L}_{\mathrm{BCE}}}
\newcommand{\Dk}{\mathcal{D}_k}
\newcommand{\Lk}{\mathcal{L}_k}
\newcommand{\Uk}{\mathcal{U}_k}
\newcommand{\lift}{\mathrm{lift}}

\title{FedCoCA: Modeling Label Co-occurrence with Conditional Probabilities\\for Federated Multi-Label Active Learning}

\author{
    Kaibo Xiang$^1$
    \and
    Yang Feng$^2$
    \And
    Qingfeng Liu$^1$\thanks{Corresponding author.}
    \affiliations
    $^1$Hosei University\\
    $^2$Department of Biostatistics, School of Global Public Health,\\
    New York University
    \emails
    kaiboxiang9@gmail.com, yang.feng@nyu.edu, qliu@hosei.ac.jp
}
\hypersetup{pdftitle={FedCoCA: Modeling Label Co-occurrence with Conditional Probabilities for Federated Multi-Label Active Learning},pdfauthor={Kaibo Xiang, Yang Feng, and Qingfeng Liu}}

\begin{document}

\maketitle
\thispagestyle{plain}\pagestyle{plain}

\begin{abstract}
We develop FedCoCA, a federated active learning method that improves multi-label prediction at a fixed annotation budget when clients have small, heterogeneous labeled pools.
To model label co-occurrence, FedCoCA pools statistics from clients' predicted label probabilities to construct a shared label conditional probability matrix (LCPM).
Each entry estimates the probability of one label given another. The reverse probability can differ substantially.
During training, each client aligns its local LCPM, estimated from its own model's predictions, with the shared LCPM to improve predictions using label relationships learned across clients.
When selecting examples for annotation (acquisition), FedCoCA uses asymmetries in the shared LCPM to help balance the influence of frequent and rare labels, reducing duplicate draws when frequent labels tend to accompany rarer ones.
At matched annotation budgets, FedCoCA improves round-averaged micro-F1 (pooling decisions across labels) by 1.5--4.7 percentage points over the strongest baseline on each of three text benchmarks.
With FedCoCA training held fixed, its acquisition rule achieves the highest round-averaged mean average precision (mAP) among the tested rules on all three.
On the RCV1 news benchmark, FedCoCA training improves round-averaged mAP over federated averaging under the same acquisition rule even without extra weight on positive labels.
\end{abstract}

\section{Introduction}

In federated multi-label active learning, clients train a shared model and select local examples for annotation. We call this selection step \emph{acquisition}. The challenge is to improve predictions at a fixed annotation budget when clients have small, heterogeneous labeled pools. Each annotation reveals all labels of an example, so label co-occurrence can inform both training and acquisition.

Consider examples carrying label $m$. We denote the conditional probability that label $n$ is also present by $P(n\mid m)$. A rare label $m$ may almost always occur with a frequent label $n$, yet few examples carrying $n$ also carry $m$. Thus $P(n\mid m)$ can be high while $P(m\mid n)$ is low. Evidence for $m$ can help predict $n$, and selecting examples likely to carry $m$ can yield positives for both labels.

FedHarmony \cite{kou2026fedharmony} aligns label correlation matrices across clients during training. Its symmetric coefficients do not distinguish $P(n\mid m)$ from $P(m\mid n)$. In centralized active learning, CMAL \cite{yu2022cmal} and CRAB \cite{qi2025multi} use label relationships estimated from annotations for acquisition. CRAB exploits asymmetric co-occurrence to reduce redundant draws. How can clients learn these directional relationships together and use them for both training and acquisition?

We develop \textbf{FedCoCA} to model label co-occurrence with a shared \emph{label conditional probability matrix} (LCPM). Clients use predicted label probabilities (soft predictions) on labeled examples to estimate individual and joint label counts. The server pools these counts before dividing each pair's count by that of the conditioning label. Clients with little local evidence for a pair can thus learn from other clients.

During training, each client fits its annotations and aligns its local LCPM, estimated from its own predictions, with the shared LCPM. If the local estimate of $P(n\mid m)$ falls below the shared estimate, the alignment loss encourages higher predicted probabilities for $n$, particularly on examples likely to carry $m$. The signal reverses when the local estimate exceeds the shared estimate.

For acquisition, FedCoCA draws candidates separately for each predicted label. These draws can overlap. When the shared estimate of $P(n\mid m)$ is high and substantially exceeds that of $P(m\mid n)$, FedCoCA skips examples with both predictions in the draw for $n$. The rarer label $m$ can still bring them into the candidate pool. FedCoCA also identifies predicted label pairs that occur less often than expected under independence.

We evaluate FedCoCA on news (RCV1) and legal texts (EURLEX and UKLEX). At matched budgets, FedCoCA improves round-averaged micro-F1 by 1.5--4.7 percentage points over the strongest baseline on each benchmark. With acquisition fixed, FedCoCA training outperforms our FedHarmony implementation on this metric across all three benchmarks. With FedCoCA training fixed, its acquisition rule achieves the highest round-averaged mean average precision (mAP) on all three. On RCV1, the mAP gain over federated averaging persists without extra weight on positive labels.

\section{Related Work}

Binary relevance treats each label as a separate classification problem \cite{boutell2004learning}. Classifier chains \cite{read2011classifier}, global and local correlation models \cite{zhu2018multi}, graph convolutions \cite{chen2019multi,ye2020attention}, and label-conditioned Transformers \cite{lanchantin2021general,liu2021query2label} model label relationships.

Federated averaging (FedAvg) weights local models by client data size \cite{mcmahan2017communication}. Heterogeneous data can cause local models to diverge \cite{zhao2018federated,li2020fedprox,karimireddy2020scaffold,kairouz2021advances}. FedLGT \cite{liu2024language} transfers label knowledge through a language-guided Transformer. FedHarmony \cite{kou2026fedharmony} aligns label correlations across clients. Both assume fully labeled data.

In centralized active learning, researchers have extended single-label acquisition rules \cite{sener2018active,gal2017deep,ash2020deep} to multi-label tasks \cite{wu2020multi}. Examples include MMC \cite{yang2009effective} and ADAPTIVE \cite{li2013active}. AUDI \cite{huang2013active} combines uncertainty and diversity, while BESRA \cite{tan2024harnessing} uses beta scoring rules. CMAL \cite{yu2022cmal} and CRAB \cite{qi2025multi} estimate conditional probabilities from annotations. CMAL ranks example--label pairs. CRAB reduces duplicate draws and identifies conflicting predictions.

In federated active learning, F-AL \cite{ahn2022federated}, KAFAL \cite{cao2023knowledge}, LoGo \cite{kim2023rethinking}, and FairFAL \cite{zong2026federated} address client heterogeneity and class imbalance \cite{wang2021addressing} in single-label settings. KAFAL relies on class probabilities from a softmax classifier.

% Local spacing for Table 1 and Figure 1 on page 3 of the signed preprint.
\newlength{\originaldblfloatsep}
\setlength{\originaldblfloatsep}{\dblfloatsep}
\setlength{\dblfloatsep}{6pt}
\begin{table*}[t]
\captionsetup{skip=4pt}
\centering
\small
\setlength{\tabcolsep}{3pt}
\begin{tabular*}{\textwidth}{@{\extracolsep{\fill}}lccccccc@{}}
\toprule
 & \multicolumn{3}{c}{Learning setting} & & \multicolumn{3}{c}{Use of label relationships} \\
\cmidrule(lr){2-4}\cmidrule(l){6-8}
Method & Federated & Multi-label & Active & \shortstack{Label relationship\\representation} &
\shortstack{Cross-client\\sharing} & \shortstack{Training\\alignment} & Acquisition \\
\midrule
LoGo (2023)       & $\checkmark$ & -- & $\checkmark$ & -- & -- & -- & -- \\
FairFAL (2026)    & $\checkmark$ & -- & $\checkmark$ & -- & -- & -- & -- \\
CMAL (2022)       & -- & $\checkmark$ & $\checkmark$ & Conditional probabilities & -- & -- & $\checkmark$ \\
CRAB (2025)       & -- & $\checkmark$ & $\checkmark$ & Conditional probabilities & -- & -- & $\checkmark$ \\
FedHarmony (2026) & $\checkmark$ & $\checkmark$ & -- & Correlation coefficients & $\checkmark$ & $\checkmark$ & -- \\
\midrule
\textbf{FedCoCA (ours)} & $\checkmark$ & $\checkmark$ & $\checkmark$ & \textbf{Shared LCPM} & $\checkmark$ & $\checkmark$ & $\checkmark$ \\
\bottomrule
\end{tabular*}
\caption{Comparison of FedCoCA with related methods in their original settings. LCPM denotes a label conditional probability matrix.}
\label{tab:related}
\end{table*}

FedHarmony (Table~\ref{tab:related}) aligns each client's matrix of symmetric $\phi$ coefficients (correlations between binary labels) with a target based on the other clients' matrices. FedCoCA instead shares one LCPM across all clients and retains both conditional probabilities for each aligned pair. It adopts FedHarmony's quality weighting of client updates and adapts CRAB's three acquisition paths (Section~\ref{sec:acquisition}, Appendix~H).

\begin{figure*}[t]
\centering
\captionsetup{skip=4pt}
\includegraphics[width=\textwidth]{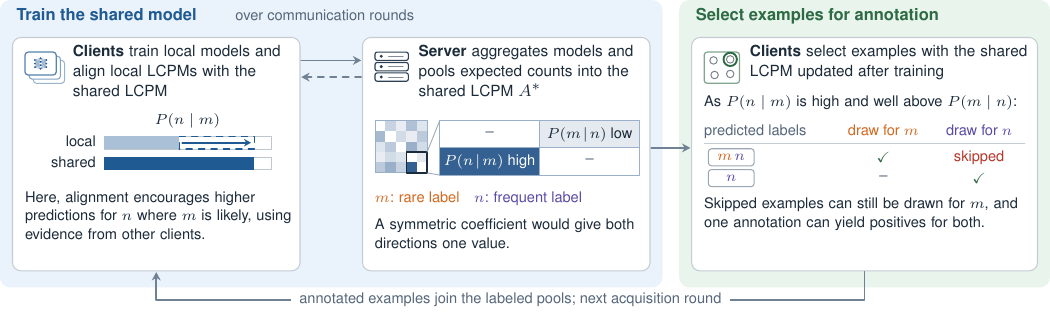}
\caption{Overview of FedCoCA in one acquisition round. The server pools expected counts from clients' soft predictions into the shared LCPM $\cons$, which retains both directions. For rare $m$ and frequent $n$, $P(n\mid m)$ can be high while $P(m\mid n)$ is low. Clients align local LCPMs with $\cons$ in training. Here the label-wise path (one of three in Section~\ref{sec:acquisition}) skips examples with both predictions in the draw for $n$.}
\label{fig:overview}
\end{figure*}

\section{Method}

Figure~\ref{fig:overview} gives an overview and Algorithm~\ref{alg:fedcoca} the complete procedure.

\subsection{Problem Setup}
There are $K$ clients and $C$ binary labels. Client $k$ splits its data $\Dk$ into a labeled pool $\Lk$ and an unlabeled pool $\Uk$. We evaluate the shared model before acquisition ($t=0$) and after each of $T$ selections ($t=1,\dots,T$). In each \emph{acquisition round} $t$, clients alternate local training and server aggregation over multiple \emph{communication rounds}. After evaluation, if $t<T$, client $k$ selects $B_k$ examples from $\Uk$ for annotation, where $B_k$ is its per-round budget. Each annotation reveals all $C$ labels.

For example $x$ and label $c$, a model with parameters $\theta$ outputs probability $p_c=f_c(x;\theta)$ through a sigmoid. Write $\theta_k$ for client $k$'s local parameters. We use binary cross-entropy (BCE), denoted $\lbce$. Let $\pi_{kc}$ denote the frequency of label $c$ in $\Lk$. In the main experiments, we weight positive terms by $(1-\pi_{kc})/\pi_{kc}$, clipped to $[0.1,50]$. We also evaluate unweighted BCE.

\subsection{The Label Conditional Probability Matrix}
\label{sec:consensus}
The columns of a label conditional probability matrix (LCPM) $\Amat$ index conditioning labels. For $m\ne n$, $\Amat[m,n]$ estimates $P(m\mid n)$ and $\Amat[n,m]$ estimates $P(n\mid m)$.

Draw example $i$ uniformly from the pooled labeled examples. Let $p_{ic}$ be the probability that the local model assigns to label $c$ on example $i$. Given $i$, draw each binary label $\widetilde Y_c$ independently with probability $p_{ic}$ of being present. Because the probabilities vary across examples, labels can be dependent in the resulting distribution $P_\theta$, where $\theta$ collectively denotes the client models.

Client $k$ computes expected counts for the pair $(m,n)$ and the conditioning label $n$, respectively,
\begin{equation}
\numk[m,n]=\sum_{i\in\Lk} p_{im}\,p_{in},\qquad \denk[n]=\sum_{i\in\Lk} p_{in}.
\label{eq:stats}
\end{equation}
The server pools these counts to construct the shared LCPM $\cons$. With $\varepsilon=10^{-6}$ for numerical stability, the off-diagonal entries are
\begin{equation}
\cons[m,n]=\frac{\sum_k \numk[m,n]}{\sum_k \denk[n]+\varepsilon}.
\label{eq:consensus}
\end{equation}
Client $k$ computes its local LCPM $\Amat_k$ using the same ratio over $\Lk$.

Dividing both sums by the pooled sample size gives the joint and marginal probabilities under $P_\theta$. For a positive marginal, we omit $\varepsilon$ in the probability identities and obtain
\begin{equation}
\cons[m,n]=P_\theta(\widetilde Y_m{=}1\mid \widetilde Y_n{=}1).
\label{eq:implied}
\end{equation}
Appendix~A gives the derivation. These model-implied probabilities match those of the observed labels when predictions equal the true label probabilities given $x$ and labels are conditionally independent given $x$. Pooling before division weights each client's estimate by the sum of its predicted probabilities for the conditioning label. Secure aggregation can compute the sums without exposing individual contributions \cite{bonawitz2017practical}.

A low conditional probability can reflect the rarity of the predicted label. Each client also sends its pool size $n_k=|\Lk|$. The server computes each label's marginal probability $P(m)=\sum_k\denk[m]/\sum_k n_k$. For positive marginals, we define \emph{lift} as the ratio of conditional to marginal probability.
\begin{equation}
\lift[m,n]=\frac{\cons[m,n]}{P(m)}=\frac{P_\theta(\widetilde Y_m{=}1,\widetilde Y_n{=}1)}{P(m)\,P(n)}.
\label{eq:lift}
\end{equation}
Lift is symmetric and falls below 1 when the predicted labels co-occur less often than expected under independence. We call $\negcons[m,n]=1-\cons[m,n]$ the \emph{conditional absence} of $m$ given $n$.

\subsection{Aligning Local LCPMs with the Shared LCPM}
\label{sec:training}
Let $r$ count communication rounds across the run. On mini-batch $\mathcal B$, client $k$ aligns its differentiable LCPM $\Amat_k^{\mathcal B}$ with the previous round's shared LCPM $\cons_{r-1}$. The server symmetrizes the target only for spectral clustering into $G=10$ label groups and broadcasts the grouping. Let $\mathcal G$ contain groups of at least two labels. For group $g\in\mathcal G$, $\Amat[g,g]$ denotes its within-group block. $\mathrm{MSE}_{\mathrm{off}}$ averages squared differences over corresponding off-diagonal entries in both directions. With alignment weight $\lambda=1$, client $k$ minimizes the loss
\begin{equation}
\mathcal{L}=\lbce+\frac{\lambda}{|\mathcal{G}|}\sum_{g\in\mathcal{G}}\mathrm{MSE}_{\mathrm{off}}\big(\Amat^{\mathcal{B}}_k[g,g],\,\cons_{r-1}[g,g]\big).
\label{eq:loss}
\end{equation}
Write $\Psi(\Amat,\cons)$ for the mean of these errors over groups. We skip alignment in the first communication round, before a target exists.

For $m,n$ in the same group, $\Amat_k^{\mathcal B}[n,m]$ is a weighted average of $p_{in}$ with weights proportional to $p_{im}$ (ignoring $\varepsilon$). If this estimate is below $\cons_{r-1}[n,m]$, this entry's loss encourages higher $p_{in}$, especially where $p_{im}$ is high. Above the target, the signal reverses.

Following FedHarmony \cite{kou2026fedharmony}, the server measures each client's discrepancy $d_k=\Psi(\Amat_k,\cons)$. With scale $\eta=1$, the normalized quality weights satisfy $q_k\propto\exp(-\eta d_k)$. Over the first $T_0=5$ rounds, the mixing coefficient $\rho(r)=\max(0,1-r/T_0)$ decays to zero. The server aggregates models with weights $w_k=\rho(r)\,n_k/\sum_j n_j+(1-\rho(r))\,q_k$. In our runs $q_k\in[0.091,0.104]$, so aggregation is nearly uniform after $T_0$ rounds. Without quality weighting, it remains size-weighted. Computing $d_k$ requires $\Amat_k$, which secure aggregation of the sums alone would conceal.

\subsection{Acquisition with the Shared LCPM}
\label{sec:acquisition}
Clients recompute the statistics in Eq.~(\ref{eq:stats}) on their labeled pools with the trained shared model. The server pools the statistics and broadcasts the updated shared LCPM $\cons$ and marginals $P(m)$. For each $x\in\Uk$, client $k$ forms a pseudo-label vector $\hat y$ whose entry $\hat y_c$ is 1 if $p_c>0.5$ and 0 otherwise. Following CRAB \cite{qi2025multi}, we draw candidates through three paths. Let $\sigma$ denote the standard deviation of the off-diagonal entries of $\cons$.
\begin{itemize}
\item \emph{Label-wise.} With threshold multiplier $s=1$, we check whether $\cons[n,m]>s\sigma$ and $\cons[n,m]-\cons[m,n]>s\sigma$ ($\sigma\approx0.12$ on RCV1 and EURLEX, $0.07$ on UKLEX). If so, label $n$ often accompanies $m$ and is more frequent, since $\cons[n,m]/\cons[m,n]=P(n)/P(m)$. When both are predicted, we skip the example in the draw for $n$ to reduce duplicate draws. The rarer label $m$ can still bring it into the candidate pool. For each label, we draw up to $N=2$ examples uniformly from its remaining candidates. Other paths retain the original pseudo-labels.
\item \emph{Conditional absence.} We set the lift threshold $\kappa=0.5$. For pairs with $\lift[m,n]<\kappa$, co-occurrence is less than half as likely as under independence. We draw up to $N$ examples per pair with both predicted labels.
\item \emph{Hard-to-learn.} For examples with no predicted label ($\hat y=\mathbf 0$), we reduce the initial cap $Z_0=10$ over rounds, drawing up to $Z(t)=\max(1,\lfloor Z_0(1-t/T)^2\rfloor)$.
\end{itemize}
The three paths form the candidate pool $\mathcal{U}^{*}$. If fewer than $B_k$ distinct examples remain, we double $N$, then remove the cap $Z(t)$ if needed. We compute per-label uncertainty $u(x,n)=1-|2p_n-1|$ from the original probabilities. We normalize column $n$ of $\cons$ by its largest off-diagonal entry and a scale factor $\gamma=2$. Summing these off-diagonal entries gives the LCPM weight $a_n$ in the ranking score $S(x)$, defined by
\begin{equation}
S(x)=\sum_{n} a_n\,u(x,n),\; a_n=\sum_{m\neq n}\frac{\cons[m,n]}{\gamma\max_{m'\neq n}\cons[m',n]}.
\label{eq:score}
\end{equation}
CRAB uses row sums, an ensemble beta score, and $k$-means. FedCoCA scores examples in one forward pass and selects the top $B_k$ candidates, filling any shortfall with the highest-scoring examples outside the pool. We draw the initial labeled pools uniformly at random.

For rare $m$, $\negcons[m,n]$ can be large even for related labels. Applied to observed labels from the full training split, CRAB's rule $\negcons[m,n]>2\sigma$ flags 99.9--100\% of pairs, including 94 of RCV1's 97 parent--child pairs. The lift rule flags none of these 97 pairs. In our runs it flags 9, 5, and 75 pairs per client per round on RCV1, EURLEX, and UKLEX, respectively (Appendix~B).

\begin{algorithm}[H]
\caption{FedCoCA}
\label{alg:fedcoca}
\textbf{Input}: clients with $\Lk$ (random initial pools) and $\Uk$; budgets $B_k$; initial weights $\theta_0$
\begin{algorithmic}[1]
\FOR{acquisition round $t=0,\dots,T$}
    \STATE $\theta\leftarrow\theta_0$
    \REPEAT
        \FOR{each client $k$ \textbf{in parallel}}
            \STATE train $\theta_k$ from $\theta$ on $\Lk$ with Eq.~(\ref{eq:loss})
            \STATE upload $\theta_k$ and $\numk,\denk$ of Eq.~(\ref{eq:stats}) under $\theta_k$
        \ENDFOR
        \STATE server computes $\cons$ by Eq.~(\ref{eq:consensus}), $\mathcal{G}$, and $w_k$, sets $\theta\leftarrow\sum_k w_k\theta_k$, and broadcasts $\theta,\cons,\mathcal{G}$
    \UNTIL{early stopping or the round limit}
    \STATE restore and evaluate the best validation checkpoint $\theta$; \textbf{if} $t=T$ \textbf{then} stop
    \STATE each client recomputes and uploads the statistics in Eq.~(\ref{eq:stats}) on $\Lk$ using $\theta$
    \STATE server broadcasts the updated shared LCPM $\cons$ and marginals $P(m)$ from pooled statistics
    \FOR{each client $k$ \textbf{in parallel}}
        \STATE compute lift and form $\mathcal{U}^{*}$ from the three paths
        \STATE select the top $B_k$ by $S(x)$ for annotation and move them from $\Uk$ to $\Lk$
    \ENDFOR
\ENDFOR
\end{algorithmic}
\end{algorithm}

\setlength{\dblfloatsep}{\originaldblfloatsep}
\begin{table*}[t]
\centering
\small
\setlength{\tabcolsep}{3.4pt}
% generated by analysis/make_latex_tables.py -- do not edit
\begin{tabular}{@{}lccccccccc@{}}
\toprule
 & \multicolumn{3}{c}{RCV1} & \multicolumn{3}{c}{EURLEX} & \multicolumn{3}{c}{UKLEX} \\
\cmidrule(lr){2-4}\cmidrule(lr){5-7}\cmidrule(l){8-10}
Method & OF1 & MaF1 & mAP & OF1 & MaF1 & mAP & OF1 & MaF1 & mAP \\
\midrule
\multicolumn{10}{@{}l}{\emph{Mean over AL rounds 0--10}} \\
Random & 45.9\std{0.5} & 15.8\std{0.7} & 18.5\std{0.8} & 42.5\std{0.8} & 25.4\std{0.7} & 28.6\std{0.6} & 54.9\std{1.0} & 35.4\std{0.6} & 40.9\std{1.0} \\
Uncertainty & 50.6\std{0.7} & 18.1\std{0.5} & 19.4\std{0.5} & 47.9\std{0.5} & 27.4\std{0.9} & 28.5\std{0.7} & 51.1\std{1.5} & 30.8\std{0.7} & 40.2\std{0.7} \\
AUDI & \underline{51.3\std{0.5}} & 19.0\std{0.5} & 20.5\std{0.6} & \underline{48.1\std{0.4}} & 28.3\std{1.1} & 29.4\std{0.7} & 53.9\std{1.3} & 33.5\std{1.1} & 43.9\std{1.3} \\
BESRA & 44.1\std{0.8} & 15.3\std{0.5} & 18.4\std{0.7} & 41.6\std{0.9} & 24.7\std{1.0} & 28.0\std{0.9} & 55.9\std{0.7} & 36.4\std{0.5} & 41.8\std{0.7} \\
FairFAL & 51.0\std{0.7} & \underline{19.4\std{0.6}} & \underline{21.2\std{0.6}} & 47.6\std{0.5} & \underline{28.6\std{1.1}} & \underline{29.9\std{1.0}} & 53.8\std{1.2} & 33.6\std{0.6} & 43.7\std{0.7} \\
LoGo & 49.2\std{1.3} & 17.7\std{0.6} & 19.5\std{0.6} & 47.1\std{0.7} & 26.7\std{0.9} & 27.8\std{0.8} & 53.0\std{2.3} & 33.0\std{1.2} & 41.3\std{1.1} \\
OrigCRAB & 47.2\std{0.6} & 17.6\std{0.8} & 20.2\std{1.0} & 46.0\std{0.7} & 27.6\std{0.8} & 29.7\std{0.9} & 55.1\std{1.4} & 35.1\std{1.1} & 42.3\std{1.2} \\
FedHarmony & 45.5\std{0.4} & 16.0\std{0.6} & 18.7\std{0.6} & 42.5\std{0.7} & 26.2\std{0.5} & 29.6\std{0.5} & \underline{58.0\std{0.7}} & \underline{40.8\std{0.9}} & \underline{46.6\std{1.0}} \\
FedCoCA & \textbf{56.0\std{0.4}} & \textbf{21.4\std{0.7}} & \textbf{24.2\std{0.8}} & \textbf{49.6\std{0.4}} & \textbf{31.2\std{0.8}} & \textbf{33.1\std{0.6}} & \textbf{61.4\std{1.0}} & \textbf{44.4\std{1.0}} & \textbf{53.2\std{0.9}} \\
\cmidrule(l){2-10}
$\Delta$ vs.\ best baseline & +4.7\sig & +2.0\sig & +3.0\sig & +1.5\sig & +2.5\sig & +3.2\sig & +3.3\sig & +3.6\sig & +6.6\sig \\
\midrule
\multicolumn{10}{@{}l}{\emph{Final round ($t{=}10$)}} \\
Random & 47.7\std{1.0} & 21.2\std{1.3} & 25.6\std{1.5} & 42.9\std{0.8} & 29.9\std{1.2} & 34.1\std{1.2} & 62.8\std{0.3} & 44.9\std{0.9} & 50.0\std{1.2} \\
Uncertainty & 51.6\std{2.0} & 22.9\std{1.0} & 25.1\std{1.0} & \textbf{50.0\std{0.5}} & 33.4\std{0.9} & 34.1\std{1.0} & 60.4\std{1.7} & 41.1\std{1.6} & 48.1\std{2.2} \\
AUDI & \underline{53.6\std{1.1}} & 24.3\std{0.7} & 26.9\std{1.1} & 49.4\std{0.6} & 33.8\std{1.3} & 35.0\std{1.0} & 63.0\std{0.7} & 44.2\std{1.1} & 52.3\std{2.0} \\
BESRA & 44.6\std{0.4} & 20.2\std{0.6} & 25.2\std{1.1} & 43.0\std{0.5} & 30.4\std{1.1} & 34.8\std{1.2} & 63.7\std{1.1} & 46.7\std{1.3} & 51.9\std{1.9} \\
FairFAL & 52.3\std{0.4} & \underline{24.6\std{0.4}} & \underline{27.8\std{0.7}} & 49.4\std{0.3} & \underline{34.2\std{1.2}} & 35.6\std{1.3} & 64.0\std{0.8} & 45.5\std{1.3} & 53.2\std{2.1} \\
LoGo & 51.0\std{2.7} & 22.5\std{1.3} & 25.2\std{1.1} & 48.9\std{0.7} & 32.1\std{0.9} & 32.9\std{1.0} & 62.9\std{0.7} & 44.4\std{1.0} & 51.0\std{0.6} \\
OrigCRAB & 50.8\std{1.1} & 23.2\std{1.2} & 26.8\std{1.2} & 46.9\std{0.6} & 32.4\std{1.0} & 35.0\std{1.0} & 62.7\std{0.7} & 44.0\std{0.9} & 50.7\std{1.9} \\
FedHarmony & 47.4\std{0.8} & 21.7\std{0.9} & 26.4\std{1.0} & 42.6\std{1.0} & 31.3\std{1.1} & \underline{35.7\std{1.0}} & \underline{65.0\std{0.5}} & \underline{50.1\std{1.1}} & \underline{55.0\std{1.2}} \\
FedCoCA & \textbf{60.8\std{0.6}} & \textbf{29.9\std{0.7}} & \textbf{34.4\std{0.8}} & \underline{49.9\std{0.8}} & \textbf{36.4\std{0.8}} & \textbf{39.1\std{0.8}} & \textbf{69.1\std{0.8}} & \textbf{56.4\std{1.3}} & \textbf{61.6\std{1.6}} \\
\cmidrule(l){2-10}
$\Delta$ vs.\ best baseline & +7.2\sig & +5.4\sig & +6.6\sig & $-$0.1 & +2.2\sig & +3.4\sig & +4.2\sig & +6.3\sig & +6.6\sig \\
\bottomrule
\end{tabular}

\caption{Scores averaged over active learning (AL) rounds 0--10 and at round~10 (\%, mean $\pm$ standard deviation over five seeds). OF1 and MaF1 denote micro-F1 and macro-F1. Bold and underlining mark the best and second-best scores. $\Delta$ is the paired gain over the strongest baseline per column ($^{*}p<0.05$). Acquisition baselines use FedAvg training. FedHarmony uses Random acquisition. See Appendix~D for all rounds.}
\label{tab:main}
\end{table*}

\begin{figure*}[t]
\centering
\includegraphics[width=\textwidth]{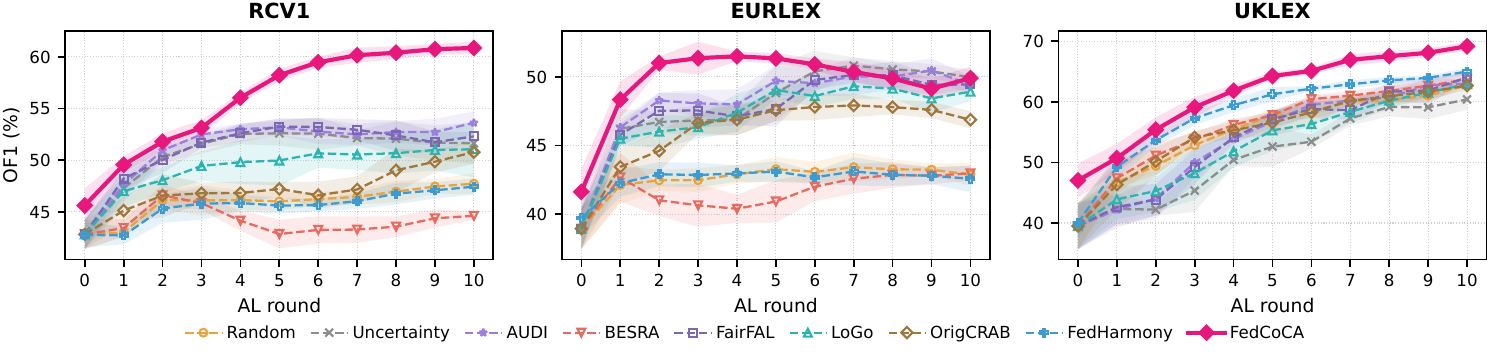}
\caption{Micro-F1 by acquisition round (mean $\pm$ standard deviation over five seeds). Appendix~D gives macro-F1 and mAP.}
\label{fig:curves}
\end{figure*}

\section{Experiments}

\subsection{Experimental Setup}
\paragraph{Data and Protocol.}
We use RCV1 news \cite{lewis2004rcv1} (101 topics, 23{,}149 training documents and the first 6{,}223 test documents), EURLEX from LexGLUE \cite{chalkidis2022lexglue,chalkidis2019large} (100 EuroVoc concepts, 55k train, 5k test), and UKLEX \cite{chalkidis2022uklex} (18 labels, 20k train, 8.5k test). All methods reserve 10\% of each training split for a labeled server validation set used only for early stopping and excluded from the annotation budget. These sets (2{,}315, 5{,}500, and 2{,}000 documents) exceed the initial labeled pools (1{,}041, 2{,}475, and 898 in total for seed 42). We partition the rest among $K=10$ clients using a Dirichlet distribution \cite{hsu2019measuring} with concentration $\alpha=0.25$ by default. Smaller $\alpha$ increases heterogeneity. Clients start with 5\% labeled at random and acquire another 3\% per round for $T=10$ rounds, reaching about 35\%. Including validation, the labeled fraction rises from 14.5\% to 41.5\% of the training split. We use test data only for reporting.

\paragraph{Training.}
We use TextCNN \cite{kim2014convolutional}, a convolutional text classifier, with an embedding dimension of 128, 128 filters per width (2, 3, 4), dropout 0.5, and up to 256 tokens for RCV1 and 512 otherwise. We use AdamW \cite{loshchilov2019decoupled} with learning rate $10^{-3}$, weight decay $10^{-4}$, batch size 32, and five local epochs. Each acquisition round starts from the initial model. We check validation micro-F1 every 10 communication rounds, retain the best checkpoint, and stop after three checks without improvement or 70 rounds.

\paragraph{Metrics.}
At threshold 0.5, micro-F1 (OF1) pools decisions across labels and macro-F1 (MaF1) averages per-label F1. For mAP, we compute average precision from each label's ranking and take the mean. Macro-F1 and mAP include only labels with at least one positive test example. We average rounds 0--10 per seed and report round~10 separately. We report means and standard deviations over seeds 42--46 and nominal $p$-values from two-sided paired $t$-tests unless stated otherwise.

\paragraph{Baselines.}
In the main comparison, the acquisition baselines use FedAvg training. They include uniform random sampling (Random), Uncertainty (summed per-label uncertainty), the centralized multi-label active learners AUDI and BESRA, and the federated active learners FairFAL and LoGo, which we adapt to multi-label outputs. OrigCRAB uses CRAB \cite{qi2025multi} with co-occurrence counts pooled across clients and a beta score from three Monte Carlo dropout passes \cite{gal2016dropout}. We pair our implementation of FedHarmony \cite{kou2026fedharmony} with Random acquisition. Its paper leaves the alignment distance and weight unspecified. For comparability, we match $\Psi$, $\lambda$, $G$, $\eta$, and $T_0$ to FedCoCA. Other baselines use published settings without tuning. All runs used NVIDIA L40S GPUs except two unweighted BCE runs on an A100 (Appendices~C and H).

\subsection{Main Results}
At matched budgets, FedCoCA leads on all three benchmarks (Table~\ref{tab:main}, Figure~\ref{fig:curves}). Round-averaged gains over the strongest baseline per column are 1.5--4.7 percentage points in micro-F1, 2.0--3.6 in macro-F1, and 3.0--6.6 in mAP. These gains hold on every seed. FedCoCA leads in eight of nine final-round comparisons. On EURLEX, its micro-F1 peaks at round~4. Uncertainty catches up by round~7 and finishes at 50.0 versus 49.9 for FedCoCA (not significant). FedCoCA's macro-F1 and mAP peak at the final round, retaining leads of 2.2 and 3.4 points (Appendix~D).

Before any acquisition, all methods use identical labeled pools. FedCoCA achieves round-0 micro-F1 of 45.6, 41.6, and 47.0 on RCV1, EURLEX, and UKLEX, respectively, against 42.8, 38.9, and 39.5 for FedAvg. This lead comes from training, which the next experiment separates from acquisition.

\begin{table*}[t]
\centering
\small
\setlength{\tabcolsep}{3.0pt}
% generated by analysis/make_latex_tables.py -- do not edit
\begin{tabular}{@{}lccccccccc@{}}
\toprule
Acquisition $\backslash$ training & \multicolumn{3}{c}{RCV1} & \multicolumn{3}{c}{EURLEX} & \multicolumn{3}{c}{UKLEX} \\
\cmidrule(l{2pt}r{2pt}){2-4}\cmidrule(l{2pt}r{2pt}){5-7}\cmidrule(l{2pt}r{2pt}){8-10}
 & FedAvg & FedHar. & FedCoCA & FedAvg & FedHar. & FedCoCA & FedAvg & FedHar. & FedCoCA \\
\midrule
Rnd 0 (training only) & 42.8 & 42.8 & 45.6 & 38.9 & 39.7 & 41.6 & 39.5 & 40.0 & 47.0 \\
\midrule
Random & 45.9 & 45.5 & 53.2 & 42.5 & 42.5 & 44.4 & 54.9 & 58.0 & 59.4 \\
Uncertainty & 50.6 & -- & 55.1 & 47.9 & -- & 48.5 & 51.1 & -- & 55.4 \\
AUDI & 51.3 & 50.5 & 55.6 & 48.1 & 48.0 & 48.9 & 53.9 & 53.6 & 56.4 \\
FairFAL & 51.0 & -- & 55.4 & 47.6 & -- & 48.8 & 53.8 & -- & 56.8 \\
OrigCRAB & 47.2 & 47.3 & 54.8 & 46.0 & 46.1 & 47.3 & 55.1 & 57.1 & 60.3 \\
FedCoCA & 49.4 & 48.8 & \textbf{56.0} & 48.4 & 48.3 & \textbf{49.6} & 54.9 & 58.5 & \textbf{61.4} \\
\bottomrule
\end{tabular}

\caption{Round-averaged micro-F1 (\%, rounds 0--10, five seeds) by acquisition rule and training method (FedHar.\ denotes FedHarmony). Rnd~0 precedes acquisition. Dashes indicate untested combinations. Bold marks the best score per benchmark. Appendix~C reports macro-F1, mAP, final scores, and paired tests.}
\label{tab:factorial}
\end{table*}

\subsection{Training versus Acquisition}
\label{sec:factorial}
Table~\ref{tab:factorial} compares six acquisition rules and three training methods. FedCoCA leads in 15 of 18 comparisons across benchmarks, metrics, and round-averaged or final scores (Appendix~C). The exceptions are macro-F1 on RCV1, where FairFAL with FedCoCA training leads by 0.2 points on average and 0.8 at the final round, and final micro-F1 on EURLEX.

FedCoCA training improves round-averaged micro-F1 over FedAvg and our implementation of FedHarmony for every matched acquisition rule on all three benchmarks. With FedCoCA acquisition, its gains over FedHarmony are 7.2 points on RCV1, 1.3 on EURLEX, and 2.9 on UKLEX. On RCV1 (seeds 42--44), round-0 micro-F1 rises from 41.9 without alignment to 45.7 at $\lambda=1$ and 46.7 at $\lambda=2$ (Appendix~C).

Under FedCoCA training, FedCoCA acquisition improves round-averaged mAP over the strongest alternative by 0.8 points on RCV1 ($p=0.086$, not significant), 2.3 on EURLEX, and 2.9 on UKLEX (Appendix~C). It leads in 44 of 45 comparisons across five alternatives, three benchmarks, and three metrics. FairFAL leads by 0.2 points in macro-F1 on RCV1. Of the 45 tests, 42 have nominal $p<0.05$ and 34 remain significant after Holm correction. Under FedAvg training, FedCoCA acquisition leads in round-averaged mAP on all three benchmarks but trails AUDI in micro-F1 on RCV1. On UKLEX its micro-F1 is 0.14 points below OrigCRAB ($p=0.594$, not significant).

When both components vary, our FedHarmony implementation with OrigCRAB acquisition reaches 47.3, 46.1, and 57.1 in round-averaged micro-F1 on RCV1, EURLEX, and UKLEX, against 56.0, 49.6, and 61.4 for FedCoCA. We compare FedCoCA training with FedAvg under both Random and FedCoCA acquisition, then compare the two acquisition rules under each training method. Training yields larger gains on RCV1 (6.6--7.3 points versus 2.8--3.5 for acquisition) and UKLEX (4.4--6.4 versus 0.0--2.0). Acquisition contributes more on EURLEX (5.2--5.8 versus 1.2--1.9 for training).

\subsection{Precision and Positive Weights}
At round~0, FedCoCA training improves micro-precision on RCV1 from 39.9 to 44.6 with little change in recall or mAP. On UKLEX it also improves recall (+6.7) and mAP (+7.2). With positive weighting, models overpredict at threshold 0.5 on RCV1 and EURLEX. FedAvg with Random acquisition on RCV1 averages 37.1\% micro-precision and 63.6\% micro-recall. We therefore repeated the RCV1 $2{\times}2$ comparison with unweighted BCE (Appendix~C). Round-averaged micro-F1 rose in all four combinations (FedAvg with Random acquisition, 45.9 to 60.8). FedCoCA's training advantage over FedAvg narrowed to 1.1 points in micro-F1, but persisted in mAP under both Random and FedCoCA acquisition (3.5 and 3.4 points, respectively, $p<0.05$). Positive weighting gave FedCoCA higher macro-F1 (21.4 versus 19.2).

\begin{table*}[t]
\centering
\small
\setlength{\tabcolsep}{4pt}
% generated by analysis/make_latex_tables.py -- do not edit
\begin{tabular}{@{}lrrrrrrrrr@{}}
\toprule
 & \multicolumn{3}{c}{RCV1} & \multicolumn{3}{c}{EURLEX} & \multicolumn{3}{c}{UKLEX} \\
\cmidrule(lr){2-4}\cmidrule(lr){5-7}\cmidrule(l){8-10}
Variant ($\Delta$ vs.\ reference) & OF1 & MaF1 & mAP & OF1 & MaF1 & mAP & OF1 & MaF1 & mAP \\
\midrule
\multicolumn{10}{@{}l}{\emph{Shared LCPM and acquisition design}} \\
$\cons$ = mean of client ratios & $-$1.77\sig & $-$1.14\sig & $-$1.71\sig & +0.05 & $-$0.31 & $-$0.36 & $-$0.68 & $-$0.20 & $-$1.01\sig \\
absence rule $\negcons > 2\sigma$ & $-$0.59\sig & $-$0.66\sig & $-$1.81\sig & $-$0.81\sig & $-$3.83\sig & $-$4.36\sig & $-$0.79\sig & $-$1.63\sig & $-$2.35\sig \\
alignment target = label counts & $-$0.47 & +3.31\sig & +2.23\sig & +1.81\sig & $-$0.45 & $-$0.95\sig & $-$1.67\sig & $-$1.34\sig & $-$2.17\sig \\
CRAB on each client's own counts$^\dagger$ & +0.64 & +0.34 & +0.25 & +0.22 & +0.04 & +0.20 & +0.27 & $-$0.18 & $-$0.09 \\
\midrule
\multicolumn{10}{@{}l}{\emph{Component ablation}} \\
w/o label-wise path (Pos) & $-$1.87\sig & $-$2.69\sig & $-$2.19\sig & -- & -- & -- & $-$1.02\sig & $-$2.05\sig & $-$2.00\sig \\
w/o conditional-absence path (Neg) & $-$0.00 & +0.04 & +0.03 & -- & -- & -- & +0.16 & +0.40 & $-$0.34 \\
w/o hard-to-learn path (Hard) & +0.03 & +0.16 & +0.10 & -- & -- & -- & $-$1.48\sig & $-$2.62\sig & $-$2.54\sig \\
uniform weights ($a_n{=}1$) & $-$0.00 & +0.19 & +0.18 & -- & -- & -- & $-$0.04 & $-$0.25 & $-$0.28 \\
frequency weights ($a_n{=}P(n)$) & $-$0.03 & +0.18 & +0.24 & -- & -- & -- & $-$0.30 & $-$0.80 & $-$0.46\sig \\
statistics on labeled + unlabeled & +0.00 & +0.53 & +0.07 & -- & -- & -- & $-$0.15 & +0.01 & $-$0.31 \\
w/o quality-weighted aggregation & +0.90\sig & +1.41\sig & +1.19\sig & -- & -- & -- & $-$0.39 & $-$1.25 & $-$1.25\sig \\
\bottomrule
\end{tabular}

\caption{Changes in round-averaged micro-F1, macro-F1, and mAP (percentage points, five paired seeds) relative to FedCoCA. $^{*}$ indicates $p<0.05$. The reference for $^\dagger$ is OrigCRAB with pooled counts. Component ablations cover RCV1 and UKLEX. Appendix~C reports final scores and win counts.}
\label{tab:design}
\end{table*}

\subsection{What the Shared LCPM Contributes}
\label{sec:design}
On RCV1, the shared LCPM estimated under FedCoCA training is closer to the empirical conditional probabilities than its FedAvg counterpart at every acquisition step (mean absolute error 0.112 versus 0.228 at $t=9$). On EURLEX and UKLEX this advantage holds consistently only through $t=6$ and $t=3$, respectively. Thereafter, FedAvg is usually as close or closer (Appendix~A).

Using observed label counts instead of soft predictions to estimate the alignment target raises round-averaged macro-F1 and mAP on RCV1 by 3.3 and 2.2 points and micro-F1 on EURLEX by 1.8. It lowers all three scores on UKLEX and mAP on EURLEX. With FedCoCA acquisition, both targets outperform FedAvg and FedHarmony training in round-averaged micro-F1 on all three benchmarks (Appendix~C).

Averaging local LCPMs instead of pooling prediction statistics lowers round-averaged micro-F1, macro-F1, and mAP by 1.8, 1.1, and 1.7 points on RCV1 and mAP by 1.0 point on UKLEX, with no significant change on EURLEX. Replacing lift with $\negcons[m,n]>2\sigma$ in either direction reduces every score by 0.6--4.4 points across benchmarks. For OrigCRAB, pooling label counts across clients yields no significant gain over using local counts.

\subsection{Ablation Study}
We replace each path's candidates in turn with an equal number of random examples (Table~\ref{tab:design}). Removing the label-wise path reduces round-averaged micro-F1, macro-F1, and mAP by 1.9, 2.7, and 2.2 points on RCV1 and 1.0, 2.0, and 2.0 points on UKLEX. This test removes the entire path and cannot isolate the effect of reducing duplicate draws. Replacing the hard-to-learn path lowers the three scores by 1.5, 2.6, and 2.5 points on UKLEX (4.0 points in final macro-F1), with no significant change on RCV1. We count one attribution per proposing path and one for each example added to fill the budget (Appendix~E). The hard-to-learn path accounts for 42\% of selection attributions on UKLEX, 3\% on RCV1, and 0.7\% on EURLEX.

The conditional-absence path accounts for 0.9\%, 0.3\%, and 6.5\% of selection attributions on RCV1, EURLEX, and UKLEX. Removing this path or using uniform weights ($a_n=1$) has no significant effect on round-averaged scores. Frequency weights ($a_n=P(n)$) reduce mAP by 0.5 points on UKLEX. Replacing nearly uniform aggregation with size weighting improves all three scores on RCV1 (+0.9, +1.4, +1.2) and lowers mAP on UKLEX ($-1.25$). Including unlabeled examples when estimating local and shared LCPMs has no significant effect.

\begin{figure}[t]
\centering
\includegraphics[width=\columnwidth]{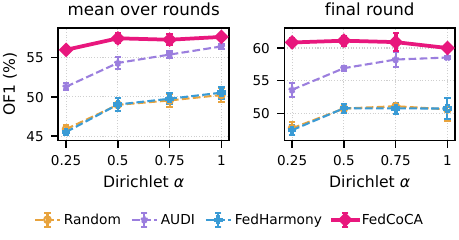}
\caption{RCV1 micro-F1 (OF1) over five seeds at four levels of client heterogeneity. Smaller $\alpha$ means greater heterogeneity.}
\label{fig:hetero}
\end{figure}

\subsection{Heterogeneity and Sensitivity}
FedCoCA leads in all round-averaged and final metrics on RCV1 at every $\alpha$ (Figure~\ref{fig:hetero}, Appendix~F). As $\alpha$ rises from 0.25 to 1, its round-averaged micro-F1 lead over AUDI narrows from 4.7 to 1.2 points. The macro-F1 lead ranges from 2.4 to 4.4 points. With Random acquisition, FedHarmony and FedAvg differ by at most 0.4 points in round-averaged micro-F1.

Raising $\lambda$ from 0 to 2 increases round-averaged micro-F1 from 47.2 to 58.4 on RCV1 (seeds 42--44). Varying $G$, $N$, $Z_0$, $s$, or $\kappa$ changes micro-F1 by at most 0.3 points and macro-F1 and mAP by at most 1.0 point (Appendix~F). We set $\lambda=1$ in advance.

\subsection{Runtime and Communication}
Prediction statistics and acquisition messages add at most 0.17\% to model communication (Appendix~G). FedCoCA training takes 2.7--3.2 times as long per communication round as FedAvg, similar to FedHarmony. Acquisition on RCV1 takes 0.6\,s per round for FedCoCA, 17.5\,s for LoGo, and 93.5\,s for BESRA.

\section{Conclusion}
FedCoCA uses the shared LCPM to transfer label relationships across clients during training and reduce duplicate draws during acquisition. It leads in all three round-averaged metrics at matched budgets on three benchmarks. With FedCoCA training held fixed, its acquisition rule leads in round-averaged mAP on all three. On RCV1, the mAP gain over FedAvg training persists with unweighted BCE.

The scope of our evaluation is limited to TextCNN, ten clients, a labeled server validation set, and our own FedHarmony implementation. The shared LCPM can differ from empirical conditional probabilities. We tested unweighted BCE only on RCV1, where reduced overprediction may explain much of the micro-F1 gain with positive weighting. The conditional-absence path and ranking weights show no significant round-averaged benefit in our ablations. Quality weighting requires local LCPMs and yields nearly uniform aggregation. FedCoCA training costs about three times as much per communication round as FedAvg.

\section*{Use of AI Tools}
An AI coding assistant was used to implement and test the experiment code, to compute the statistics in the tables (paired differences and $t$-tests), and to generate the tables and data figures from the run records. An AI assistant also helped polish the wording and redraw the workflow figure. We used OpenAI Codex to revise the section structure and check the typesetting. The authors checked the code, the analysis and every reported number against the run records.

\section*{Acknowledgments}
Qingfeng Liu acknowledges financial support from JSPS KAKENHI Grant Number JP25K05040 and the Zengin Foundation for Studies on Economics and Finance (Grant No.~2432). This work was supported in part through the NYU IT High Performance Computing resources, services, and staff expertise.

\bibliographystyle{named}
\bibliography{fedcoca}

\onecolumn\appendix\raggedbottom

\noindent The appendices support the main paper. Appendix~\ref{app:A} derives the interpretation of the shared LCPM, Appendix~\ref{app:B} analyses the conditional-absence rule, Appendices~\ref{app:C}--\ref{app:G} give the full results behind every claim in Section~4, including the runs without positive weights and runtime and communication, and Appendices~\ref{app:H} and \ref{app:I} list implementation details, the components of every method and what is needed to reproduce the results. The reported results are based on 519 runs. Unless otherwise noted, we used seeds 42--46 for the main experiments and 42--44 for sensitivity analysis. We excluded an exploratory variant that used observed label counts to estimate $\cons$ for acquisition. Many label pairs never co-occurred in the labeled pools. The resulting zero counts triggered the conditional-absence rule for these pairs, confounding the comparison.

\paragraph{Conventions.} Values are mean $\pm$ population standard deviation over seeds. ``Mean'' is the average of the 11 evaluations at acquisition rounds 0--10, a normalized area under the acquisition curve with equal weight per round; ``final'' is round 10. $\Delta$ is a difference paired by seed; $^{*}$ marks a paired $t$-test with $p<0.05$; ($w$/5) is the number of seeds on which the first method is higher. OF1 and MaF1 use threshold 0.5.

%------------------------------------------------------------------------
\section{Conditional Probabilities in the Shared LCPM}
\label{app:A}

Let $p_{ic}\in(0,1)$ be the predicted probability of label $c$ for instance $i$ and $\mathcal{D}_{L}=\bigcup_k\Lk$ the pooled labeled data, $M=|\mathcal{D}_{L}|$, where every instance is scored by the model of the client that holds it (the local models during training, the trained shared model at acquisition time).

\begin{proposition}
Draw $i$ uniformly from $\mathcal{D}_{L}$ and, given $i$, draw $\widetilde Y_c\sim\mathrm{Bern}(p_{ic})$ independently over $c$, as in the factorized Bernoulli model that binary cross-entropy fits. Then for $m\neq n$ with $\sum_k\denk[n]>0$,
\[
\frac{\sum_k\numk[m,n]}{\sum_k\denk[n]}=P_\theta(\widetilde Y_m{=}1\mid\widetilde Y_n{=}1).
\]
\end{proposition}

\noindent\emph{Proof.} By conditional independence given $i$, $P_\theta(\widetilde Y_m{=}1,\widetilde Y_n{=}1\mid i)=p_{im}p_{in}$ and $P_\theta(\widetilde Y_n{=}1\mid i)=p_{in}$. Averaging over the uniform choice of $i$ gives $P_\theta(\widetilde Y_m{=}1,\widetilde Y_n{=}1)=\frac1M\sum_{i\in\mathcal{D}_{L}}p_{im}p_{in}=\frac1M\sum_k\numk[m,n]$ and $P_\theta(\widetilde Y_n{=}1)=\frac1M\sum_k\denk[n]$. The ratio is the conditional probability. $\square$

The diagonal $\numk[n,n]=\sum_{i\in\Lk} p_{in}^2$ does not have this meaning, but it is never used: the alignment loss and the ranking weights only use off-diagonal entries. As in Eq.~(\ref{eq:implied}), we omit the stabilizer $\varepsilon=10^{-6}$ in these identities.

\paragraph{Pooling versus averaging ratios.} Writing $\Amat_k[m,n]=\numk[m,n]/\denk[n]$,
\[
\cons[m,n]=\sum_k \omega_{k,n}\,\Amat_k[m,n],\qquad \omega_{k,n}=\frac{\denk[n]}{\sum_j \mathrm{den}_j[n]},
\]
so the shared LCPM weights client $k$ by its share of the predicted mass of label $n$, which is exactly the probability that a draw with $\widetilde Y_n=1$ comes from client $k$. Averaging client ratios assigns $\omega_{k,n}=1/K$ even to a client that rarely predicts label $n$ and has a noisy estimate. Table~\ref{tab:A-design-mean} shows the cost of averaging: $-1.8$ OF1, $-1.1$ MaF1 and $-1.7$ mAP on RCV1, $-1.0$ mAP on UKLEX.

\paragraph{When $\cons$ equals the data's conditional probability.} If the model recovers the true per-label probabilities, $p_{ic}=P(Y_c{=}1\mid x_i)$, and the labels are conditionally independent given $x$, then $\mathbb{E}[p_{im}p_{in}]=\mathbb{E}[Y_mY_n]$ and $\cons$ estimates the data's $P(Y_m{=}1\mid Y_n{=}1)$ on the pooled data. Neither condition holds in general: labels are correlated even given the input, and models trained on a few hundred labeled instances per client are not calibrated. Label counts, $\sum_i y_{im}y_{in}/\sum_i y_{in}$, estimate the data's conditional probability directly, but they describe the labels, not the models' predictions.

\paragraph{Differentiability.} For distinct labels $m,n$ in the same group, the mini-batch LCPM entry $\Amat_k^{\mathcal{B}}[n,m]=\sum_{i\in\mathcal{B}}p_{in}p_{im}/\sum_{i\in\mathcal{B}}p_{im}$ estimates $P(n\mid m)$. Its derivatives are
\begin{gather*}
\frac{\partial \Amat_k^{\mathcal{B}}[n,m]}{\partial p_{in}}=\frac{p_{im}}{\sum_{j\in\mathcal B}p_{jm}},\\
\frac{\partial \Amat_k^{\mathcal{B}}[n,m]}{\partial p_{im}}=\frac{p_{in}-\Amat_k^{\mathcal{B}}[n,m]}{\sum_{j\in\mathcal B}p_{jm}}.
\end{gather*}
When this entry falls below the shared target, its alignment loss favors higher $p_{in}$, especially for large $p_{im}$. Above the target the signal reverses. The second expression shows how the same loss also affects $p_{im}$.

\begin{figure}[!htbp]
\centering
\includegraphics[width=\textwidth]{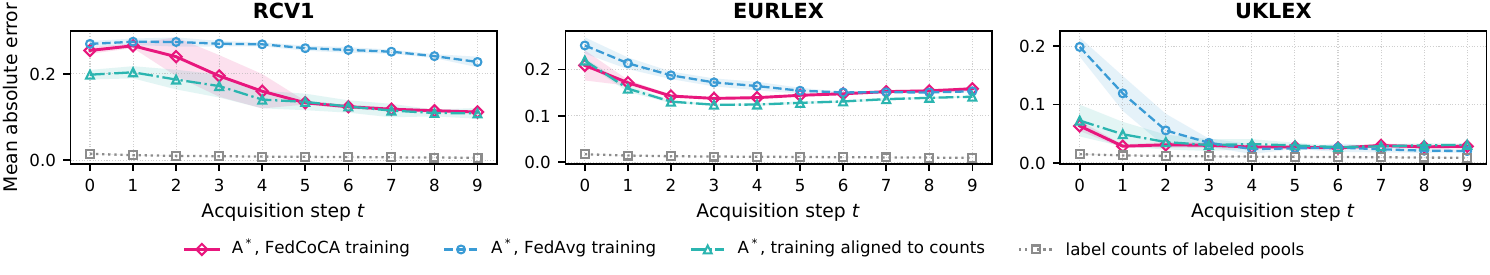}
\caption{Mean absolute error relative to empirical conditional probabilities (Table~\ref{tab:A-corr}). Shading shows one standard deviation across five seeds.}
\label{fig:A-corr}
\end{figure}

\paragraph{Empirical check.} For evaluation only, we compute empirical conditional probabilities from the observed labels of all examples in the clients' training pools, excluding the server validation set. Table~\ref{tab:A-corr} and Figure~\ref{fig:A-corr} report mean absolute error (MAE) over off-diagonal entries whose conditioning label occurs in these pools. Counts from the labeled pools yield the lowest errors (0.006--0.017). For the shared LCPM used in acquisition, FedCoCA training yields lower error than FedAvg training throughout on RCV1 (0.255 to 0.112 versus 0.270 to 0.228). On EURLEX it yields lower error through $t=6$ and slightly higher error thereafter (0.158 versus 0.153 at $t=9$). On UKLEX the initial errors are 0.063 and 0.198, respectively. From $t=4$ onward FedAvg is closer except at $t=6$. Thus training gains need not coincide with lower error at every step.

\begin{table}[!htbp]
\centering
\scriptsize
\setlength{\tabcolsep}{2.6pt}
% generated by analysis/make_latex_tables.py -- do not edit
\begin{tabular}{@{}rccccccccccccccc@{}}
\toprule
 & \multicolumn{5}{c}{RCV1} & \multicolumn{5}{c}{EURLEX} & \multicolumn{5}{c}{UKLEX} \\
\cmidrule(lr){2-6}\cmidrule(lr){7-11}\cmidrule(l){12-16}
$t$ & CoCA & Avg & ratio & c-al & cnt & CoCA & Avg & ratio & c-al & cnt & CoCA & Avg & ratio & c-al & cnt \\
\midrule
0 & 0.255 & 0.270 & 0.271 & 0.198 & 0.015 & 0.209 & 0.252 & 0.214 & 0.219 & 0.017 & 0.063 & 0.198 & 0.180 & 0.072 & 0.015 \\
1 & 0.265 & 0.275 & 0.282 & 0.204 & 0.012 & 0.171 & 0.213 & 0.194 & 0.159 & 0.014 & 0.028 & 0.119 & 0.059 & 0.049 & 0.012 \\
2 & 0.240 & 0.274 & 0.280 & 0.187 & 0.010 & 0.143 & 0.187 & 0.149 & 0.131 & 0.013 & 0.031 & 0.055 & 0.043 & 0.035 & 0.012 \\
3 & 0.195 & 0.270 & 0.262 & 0.172 & 0.009 & 0.137 & 0.172 & 0.138 & 0.124 & 0.012 & 0.030 & 0.034 & 0.040 & 0.030 & 0.011 \\
4 & 0.160 & 0.269 & 0.205 & 0.140 & 0.008 & 0.139 & 0.164 & 0.139 & 0.124 & 0.011 & 0.027 & 0.023 & 0.042 & 0.032 & 0.010 \\
5 & 0.133 & 0.260 & 0.165 & 0.135 & 0.008 & 0.144 & 0.154 & 0.143 & 0.128 & 0.011 & 0.027 & 0.025 & 0.043 & 0.030 & 0.010 \\
6 & 0.124 & 0.256 & 0.148 & 0.124 & 0.007 & 0.147 & 0.150 & 0.148 & 0.131 & 0.010 & 0.025 & 0.026 & 0.044 & 0.027 & 0.010 \\
7 & 0.118 & 0.252 & 0.134 & 0.115 & 0.007 & 0.152 & 0.151 & 0.152 & 0.136 & 0.010 & 0.030 & 0.023 & 0.041 & 0.028 & 0.009 \\
8 & 0.115 & 0.241 & 0.125 & 0.109 & 0.006 & 0.154 & 0.150 & 0.157 & 0.139 & 0.010 & 0.027 & 0.021 & 0.040 & 0.030 & 0.009 \\
9 & 0.112 & 0.228 & 0.121 & 0.109 & 0.006 & 0.158 & 0.153 & 0.158 & 0.141 & 0.009 & 0.028 & 0.020 & 0.044 & 0.031 & 0.008 \\
\bottomrule
\end{tabular}

\caption{Mean absolute error relative to empirical conditional probabilities from all clients' training labels at each acquisition step $t$ (five seeds). CoCA and Avg use the shared LCPM under FedCoCA and FedAvg training. The other estimates use the mean of client ratios (ratio), alignment to label counts (c-al), or observed counts in the labeled pools (cnt).}
\label{tab:A-corr}
\end{table}

\clearpage
%------------------------------------------------------------------------
\section{The Conditional-Absence Rule}
\label{app:B}

\paragraph{Thresholding absence directly.} A natural rule flags a pair $(m,n)$ when the conditional absence $\negcons[m,n]=1-P(m\mid n)$ or $\negcons[n,m]$ exceeds $2\sigma$, with $\sigma$ the standard deviation of the off-diagonal entries of $\negcons$; our OrigCRAB baseline uses this rule. Because $1-P(m\mid n)$ is large whenever $m$ is rare, the rule fires for almost every pair. For a parent topic $m$ and its child $n$, $P(m\mid n)=1$ but $P(n\mid m)$ is small, so $\negcons[n,m]$ is large and the pair is flagged although the two labels co-occur by construction.

\paragraph{Lift.} With the marginals $P(m)=\sum_k\denk[m]/\sum_k n_k$ from the same statistics, FedCoCA flags a pair when
\[
\lift[m,n]=\frac{\cons[m,n]}{P(m)}=\frac{P(m,n)}{P(m)P(n)}<\kappa,
\]
equivalently $\negcons[m,n]>1-\kappa P(m)$. Lift is symmetric, equals 1 under independence, and is below $\kappa=0.5$ only when the two labels co-occur less than half as often as independence implies. With observed labels, a parent--child pair has lift $1/P(m)\ge 1$ and is never flagged. The only extra communication is the scalar $n_k=|\Lk|$ per client.

\paragraph{Observed labels.} For this diagnostic only, we apply both rules to empirical conditional probabilities computed on the full training split, including the validation subset (Table~\ref{tab:A-rule}). The threshold rule flags 99.9--100\% of all pairs, including 94 of the 97 direct parent--child pairs of the RCV1 topic hierarchy (the parent of a code is the code without its last character, or the top category CCAT, ECAT, GCAT or MCAT for three-character and non-numeric G codes, e.g.\ C15$\to$C151, CCAT$\to$C15). The lift rule flags none of the parent--child pairs. It still flags 46--78\% of all pairs, but most of them never co-occur, and the path only draws instances whose pseudo-labels contain both labels, which such pairs rarely produce.

\paragraph{In the runs.} With the shared LCPM from the trained models, the lift rule flags 9, 5 and 75 pairs per client and acquisition round on RCV1, EURLEX and UKLEX, against 5050, 4950 and 153 (all pairs) for the threshold rule (Table~\ref{tab:A-design}). Replacing the lift rule by the threshold rule lowers every metric on every dataset by 0.6--4.4 points (Table~\ref{tab:A-design-mean}), because the conditional-absence path then floods the candidate pool with instances that merely co-predict a frequent and a rare label.

\begin{table}[!htbp]
\centering
\small
\setlength{\tabcolsep}{3pt}
% generated by analysis/rule_stats.py -- do not edit
\begin{tabular}{@{}lrrrrrr@{}}
\toprule
 & & & \multicolumn{2}{c}{pairs flagged (\%)} & \multicolumn{2}{c}{parent--child flagged} \\
\cmidrule(lr){4-5}\cmidrule(l){6-7}
Dataset & $C$ & pairs & $>2\sigma$ & lift & $>2\sigma$ & lift \\
\midrule
RCV1 & 101 & 5050 & 99.9 & 78.1 & 94/97 & 0/97 \\
EURLEX & 100 & 4950 & 100.0 & 46.4 & -- & -- \\
UKLEX & 18 & 153 & 100.0 & 74.5 & -- & -- \\
\bottomrule
\end{tabular}

\caption{Label pairs flagged by the threshold rule ($\negcons>2\sigma$ in either direction) and the lift rule ($\kappa=0.5$) using observed labels from the full training split. Parent--child: direct pairs of the RCV1 topic hierarchy among the 101 topics.}
\label{tab:A-rule}
\end{table}

\clearpage
%------------------------------------------------------------------------
\section{Training, Acquisition, and Design Studies}
\label{app:C}

\paragraph{Factorial.} Tables~\ref{tab:A-fact-OF1-mean}--\ref{tab:A-fact-mAP-final} cross the training methods FedAvg, FedHarmony and FedCoCA with the acquisition rules Random, Uncertainty, AUDI, FairFAL, OrigCRAB and FedCoCA (Uncertainty and FairFAL were not run on FedHarmony training), in all metrics, averaged over rounds and at the final round. Round 0 precedes any acquisition and depends only on training. FedCoCA training with FedCoCA acquisition is the best cell of its dataset in 15 of the 18 blocks (three metrics, mean and final, three datasets). The exceptions are MaF1 on RCV1, where FedCoCA training with FairFAL is higher by 0.2 (mean) and 0.8 (final, not significant), and final OF1 on EURLEX, where FedAvg training with Uncertainty reaches 50.0 against 49.9. Relative to FedAvg training, FedCoCA training raises the mean over rounds of every acquisition rule in every metric on RCV1 and UKLEX and in OF1 on EURLEX; the exceptions are Uncertainty and AUDI on EURLEX, whose MaF1 ($-0.3$, $-0.6$) and mAP ($-0.1$ each) do not improve.

\paragraph{Conditional effects.} The two factors interact, so we report each effect with the other factor held at each of two levels (Random or FedCoCA acquisition; FedAvg or FedCoCA training) rather than as shares of a total gain. Moving from FedAvg to FedCoCA training adds $+7.3$, $+1.9$ and $+4.4$ mean OF1 on RCV1, EURLEX and UKLEX under Random acquisition and $+6.6$, $+1.2$ and $+6.4$ under FedCoCA acquisition; moving from Random to FedCoCA acquisition adds $+3.5$, $+5.8$ and $0.0$ under FedAvg training and $+2.8$, $+5.2$ and $+2.0$ under FedCoCA training. In OF1 the training effect is thus larger on RCV1 and UKLEX, and the acquisition effect larger on EURLEX, at either of these levels. In MaF1 the acquisition effect is the larger one on RCV1 (under FedCoCA acquisition, training adds $+2.0$; under FedCoCA training, acquisition adds $+3.4$), while on UKLEX training remains larger ($+8.6$ vs.\ $+3.5$).

\paragraph{What produces the round-0 lead.} Round 0 is evaluated before any acquisition, on identical initial pools, so it isolates training; all acquisition variants of FedCoCA indeed have exactly the same round-0 results. Table~\ref{tab:A-round0} removes or replaces parts of FedCoCA's training. On RCV1 (seeds 42--44), removing alignment ($\lambda=0$) while retaining quality weighting lowers round-0 OF1 from 45.7 to 41.9, below FedAvg (42.8 on the same seeds). MaF1 and mAP also fall. With $\lambda=0.5$, 1 and 2, OF1 reaches 44.0, 45.7 and 46.7, respectively. Without quality weighting, i.e.\ with size-weighted instead of near-uniform averaging (Appendix~\ref{app:E}), the lead remains and even grows slightly (46.3 on RCV1, 48.1 on UKLEX; not significant in OF1). Removing both, i.e.\ FedAvg training, loses 2.8, 2.7 and 7.5 points of round-0 OF1. The aligned object matters too: the complete FedHarmony training gives at most 0.8 points over FedAvg, averaging client ratios loses much of it on RCV1 and UKLEX, and the label-count target loses most of it on RCV1 and UKLEX but exceeds $\cons$ on EURLEX (44.6 vs.\ 41.6). The alignment term is therefore the component behind the round-0 lead. On RCV1 its effect at round 0 is mainly on precision: from $\lambda=0$ to $\lambda=2$ micro-precision rises from 38.0 to 54.4 while recall falls from 46.7 to 43.4. Against FedAvg training, round-0 micro-precision rises from 39.9 to 44.6 and recall from 46.3 to 46.7 on RCV1; on UKLEX both rise (78.3 to 81.0 and 26.5 to 33.2).

\begin{table}[!htbp]
\centering
\scriptsize
\setlength{\tabcolsep}{2.6pt}
% generated by analysis/make_latex_tables.py -- do not edit
\begin{tabular}{@{}lccccccccc@{}}
\toprule
 & \multicolumn{3}{c}{RCV1} & \multicolumn{3}{c}{EURLEX} & \multicolumn{3}{c}{UKLEX} \\
\cmidrule(lr){2-4}\cmidrule(lr){5-7}\cmidrule(l){8-10}
Training at round 0 & OF1 & MaF1 & mAP & OF1 & MaF1 & mAP & OF1 & MaF1 & mAP \\
\midrule
\multicolumn{10}{@{}l}{\emph{5 seeds}} \\
FedCoCA training (alignment + QA) & 45.6\std{1.7} & 10.6\std{0.6} & 11.9\std{0.7} & 41.6\std{1.7} & 17.4\std{1.5} & 20.9\std{0.5} & 47.0\std{2.8} & 24.3\std{0.9} & 33.6\std{1.0} \\
w/o quality-weighted aggregation & 46.3\std{1.5} & 11.0\std{0.6}\sig & 12.4\std{0.7}\sig & -- & -- & -- & 48.1\std{3.2} & 25.2\std{0.9} & 34.0\std{1.3} \\
w/o both = FedAvg training & 42.8\std{1.4}\sig & 10.1\std{0.5}\sig & 11.8\std{0.7} & 38.9\std{1.5}\sig & 16.7\std{0.9} & 19.8\std{1.0}\sig & 39.5\std{3.8}\sig & 19.7\std{1.1}\sig & 26.4\std{0.9}\sig \\
FedHarmony training (complete baseline) & 42.8\std{1.2}\sig & 9.8\std{0.5}\sig & 11.6\std{0.6} & 39.7\std{1.4} & 16.2\std{1.0} & 19.1\std{1.0}\sig & 40.0\std{2.6}\sig & 21.3\std{1.0}\sig & 28.0\std{1.1}\sig \\
$\cons$ = mean of client ratios & 43.0\std{1.4}\sig & 9.8\std{0.6}\sig & 11.4\std{0.7}\sig & 41.6\std{0.7} & 16.7\std{1.3} & 19.7\std{0.8}\sig & 42.9\std{3.0}\sig & 23.0\std{1.1}\sig & 29.3\std{0.9}\sig \\
alignment target = label counts & 43.4\std{2.1} & 11.6\std{0.6}\sig & 13.1\std{0.7}\sig & 44.6\std{0.8}\sig & 18.6\std{0.6} & 20.6\std{0.6} & 42.0\std{2.9}\sig & 22.2\std{0.7}\sig & 30.1\std{1.0}\sig \\
\midrule
\multicolumn{10}{@{}l}{\emph{RCV1, seeds 42--44: alignment weight $\lambda$ (QA kept)}} \\
$\lambda=0$ (w/o alignment) & 41.9\std{2.0}\sig & 9.6\std{0.7}\sig & 11.2\std{0.8}\sig & -- & -- & -- & -- & -- & -- \\
$\lambda=0.5$ & 44.0\std{2.0}\sig & 10.2\std{0.8}\sig & 11.7\std{0.8} & -- & -- & -- & -- & -- & -- \\
$\lambda=1$ (default) & 45.7\std{2.0} & 10.6\std{0.8} & 11.9\std{0.8} & -- & -- & -- & -- & -- & -- \\
$\lambda=2$ & 46.7\std{2.4} & 9.9\std{2.3} & 12.6\std{1.2} & -- & -- & -- & -- & -- & -- \\
\bottomrule
\end{tabular}

\caption{Round 0 (before any acquisition; \%, mean $\pm$ std) with parts of FedCoCA's training removed or replaced; $^{*}$: paired $t$-test against FedCoCA training on the same seeds, $p<0.05$. QA: quality-weighted aggregation. The $\lambda$ block uses seeds 42--44; quality weighting was removed on RCV1 and UKLEX only.}
\label{tab:A-round0}
\end{table}

\paragraph{Acquisition with training held fixed.} Table~\ref{tab:A-same} pairs FedCoCA acquisition with each other acquisition rule under the same training. Under FedCoCA training it is higher in 44 of the 45 dataset--metric comparisons with Random, Uncertainty, AUDI, FairFAL and OrigCRAB, with 42 nominally significant differences and 34 after Holm correction; it is lower only in MaF1 on RCV1 against FairFAL ($-0.2$, not significant), and not significantly higher in OF1 against AUDI ($+0.4$) and in mAP against FairFAL ($+0.8$) on RCV1. Under FedAvg training, FedCoCA acquisition leads in 39 of 45 comparisons (33 significant). On RCV1, OF1 is lower than with Uncertainty, AUDI and FairFAL by 1.3--1.9 points, and MaF1 is within 0.1 points of FairFAL. On UKLEX, OF1 is within 0.1 points of Random and 0.14 points below OrigCRAB ($p=0.594$, not significant). Under FedHarmony training it is higher in 26 of 27 comparisons, the exception being OF1 against AUDI on RCV1.

\paragraph{Without positive weights.} In the main comparison, all methods use BCE with per-label positive weights, with which the models over-predict at the 0.5 threshold on RCV1 and EURLEX (FedAvg with Random: micro-precision 37 and 32, recall 64 and 63) but not on UKLEX (76 and 44). Table~\ref{tab:A-pw} repeats the RCV1 $2{\times}2$ of FedAvg/FedCoCA training and Random/FedCoCA acquisition with unweighted BCE. Without the weights, precision rises and recall falls for every cell, and OF1 rises by 5--15 points (FedAvg with Random: 45.9$\to$60.8 mean). FedCoCA training then adds $+1.1$ mean OF1 under either acquisition ($p<0.05$), $-1.0$ (Random) and $+0.5$ (FedCoCA acquisition) final OF1, $+1.2$ and $0.0$ mean MaF1, and $+3.5$ and $+3.4$ mean mAP ($p<0.05$; final $+3.5$ and $+3.1$). FedCoCA acquisition adds $+1.5$ (FedAvg training) and $+1.4$ (FedCoCA training) mean mAP and $+1.5$ and $+0.3$ MaF1, but lowers mean OF1 by 0.6. At round 0, FedCoCA training still adds $+3.3$ OF1 and $+0.7$ mAP. The weighted loss gives the highest MaF1 of the eight cells (21.4, FedCoCA), the unweighted loss the highest OF1 (62.0, FedCoCA training with Random) and mAP (26.4, FedCoCA). On RCV1, much of the OF1 gain of FedCoCA training under the weighted loss therefore offsets over-prediction, whereas its mAP gain does not depend on the loss; the other datasets were not run with the unweighted loss. Two of the unweighted BCE runs (FedAvg training with FedCoCA acquisition, seeds 43 and 46) ran on an A100 instead of an L40S; their round-0 values differ from those of the matching Random runs by 0.1--0.2 OF1, which is within floating-point non-determinism across GPUs.

\begin{table}[!htbp]
\centering
\scriptsize
\setlength{\tabcolsep}{2.6pt}
% generated by analysis/make_latex_tables.py -- do not edit
\begin{tabular}{@{}llccccccccc@{}}
\toprule
 & & \multicolumn{2}{c}{Round 0} & \multicolumn{5}{c}{Mean over rounds 0--10} & \multicolumn{2}{c}{Final} \\
\cmidrule(lr){3-4}\cmidrule(lr){5-9}\cmidrule(l){10-11}
Training + acquisition & BCE & OF1 & mAP & OF1 & MaF1 & mAP & micro-P & micro-R & OF1 & mAP \\
\midrule
FedAvg + Random & weighted & 42.8\std{1.4} & 11.8\std{0.7} & 45.9\std{0.5} & 15.8\std{0.7} & 18.5\std{0.8} & 37.1\std{0.7} & 63.6\std{1.0} & 47.7\std{1.0} & 25.6\std{1.5} \\
 & unweighted & 47.9\std{1.6} & 12.2\std{0.4} & 60.8\std{1.1} & 17.7\std{1.0} & 21.5\std{0.9} & 83.7\std{0.4} & 48.2\std{1.2} & 67.7\std{1.1} & 28.5\std{1.2} \\
\midrule
FedAvg + FedCoCA acq. & weighted & 42.8\std{1.4} & 11.8\std{0.7} & 49.4\std{0.7} & 19.4\std{0.7} & 21.7\std{0.9} & 40.1\std{0.9} & 65.0\std{0.4} & 52.8\std{1.2} & 28.6\std{0.9} \\
 & unweighted & 47.9\std{1.5} & 12.2\std{0.3} & 60.3\std{0.6} & 19.2\std{0.8} & 23.0\std{0.9} & 85.0\std{0.4} & 47.0\std{0.7} & 66.5\std{0.7} & 30.6\std{1.2} \\
\midrule
FedCoCA training + Random & weighted & 45.6\std{1.7} & 11.9\std{0.7} & 53.2\std{0.6} & 18.1\std{0.5} & 21.3\std{0.6} & 48.8\std{1.2} & 61.0\std{0.7} & 55.0\std{0.9} & 30.3\std{1.0} \\
 & unweighted & 51.1\std{1.2} & 12.9\std{0.4} & 62.0\std{0.7} & 19.0\std{0.5} & 25.0\std{0.7} & 75.9\std{1.4} & 52.8\std{0.4} & 66.7\std{0.8} & 31.9\std{0.9} \\
\midrule
FedCoCA & weighted & 45.6\std{1.7} & 11.9\std{0.7} & 56.0\std{0.4} & 21.4\std{0.7} & 24.2\std{0.8} & 51.6\std{0.6} & 62.0\std{1.2} & 60.8\std{0.6} & 34.4\std{0.8} \\
 & unweighted & 51.1\std{1.2} & 12.9\std{0.4} & 61.4\std{0.6} & 19.2\std{0.5} & 26.4\std{0.6} & 81.0\std{0.8} & 49.7\std{0.6} & 67.0\std{0.5} & 33.6\std{0.5} \\
\bottomrule
\end{tabular}

\caption{RCV1 with the weighted BCE used in the main comparison and with unweighted BCE (\%, mean $\pm$ std over 5 seeds); micro-P and micro-R are micro precision and recall at threshold 0.5, averaged over rounds.}
\label{tab:A-pw}
\end{table}

\paragraph{Design study.} Tables~\ref{tab:A-design-mean} and \ref{tab:A-design-final} give the design and ablation differences of the main paper with win counts, averaged over rounds and at the final round; Table~\ref{tab:A-design} gives the round-0, final and mean OF1 of each design variant together with the error of its acquisition LCPM and the number of flagged pairs. Two results complement the main text.
(i) Alignment target: under FedCoCA acquisition, mean OF1 is 56.0/55.5 (RCV1), 49.6/51.4 (EURLEX) and 61.4/59.7 (UKLEX) with the $\cons$ / label-count target, against 49.4/48.4/54.9 for FedAvg training and 48.8/48.3/58.5 for FedHarmony training. The label-count target starts lower at round 0 on RCV1 and UKLEX (43.4 and 42.0 against 45.6 and 47.0) and higher on EURLEX (44.6 against 41.6).
(ii) Local versus aggregated counts in OrigCRAB: $+0.6$, $+0.2$ and $+0.3$ OF1 for local counts, none significant, so aggregating label counts across clients does not by itself help CRAB-style acquisition.

\begin{table}[!htbp]
\centering
\small
\setlength{\tabcolsep}{3.0pt}
% generated by analysis/make_latex_tables.py -- do not edit
\begin{tabular}{@{}lccccccccc@{}}
\toprule
Acquisition $\backslash$ training & \multicolumn{3}{c}{RCV1} & \multicolumn{3}{c}{EURLEX} & \multicolumn{3}{c}{UKLEX} \\
\cmidrule(l{2pt}r{2pt}){2-4}\cmidrule(l{2pt}r{2pt}){5-7}\cmidrule(l{2pt}r{2pt}){8-10}
 & FedAvg & FedHar. & FedCoCA & FedAvg & FedHar. & FedCoCA & FedAvg & FedHar. & FedCoCA \\
\midrule
Rnd 0 (training only) & 42.8 & 42.8 & 45.6 & 38.9 & 39.7 & 41.6 & 39.5 & 40.0 & 47.0 \\
\midrule
Random & 45.9 & 45.5 & 53.2 & 42.5 & 42.5 & 44.4 & 54.9 & 58.0 & 59.4 \\
Uncertainty & 50.6 & -- & 55.1 & 47.9 & -- & 48.5 & 51.1 & -- & 55.4 \\
AUDI & 51.3 & 50.5 & 55.6 & 48.1 & 48.0 & 48.9 & 53.9 & 53.6 & 56.4 \\
FairFAL & 51.0 & -- & 55.4 & 47.6 & -- & 48.8 & 53.8 & -- & 56.8 \\
OrigCRAB & 47.2 & 47.3 & 54.8 & 46.0 & 46.1 & 47.3 & 55.1 & 57.1 & 60.3 \\
FedCoCA & 49.4 & 48.8 & \textbf{56.0} & 48.4 & 48.3 & \textbf{49.6} & 54.9 & 58.5 & \textbf{61.4} \\
\bottomrule
\end{tabular}

\caption{Training $\times$ acquisition, OF1 (\%), mean over rounds 0--10 (5 seeds); columns are training methods (FedHar.: FedHarmony), rows acquisition rules. Rnd 0: before any acquisition. Uncertainty and FairFAL were not run on FedHarmony training; best cell per dataset in bold.}
\label{tab:A-fact-OF1-mean}
\end{table}
\begin{table}[!htbp]
\centering
\small
\setlength{\tabcolsep}{3.0pt}
% generated by analysis/make_latex_tables.py -- do not edit
\begin{tabular}{@{}lccccccccc@{}}
\toprule
Acquisition $\backslash$ training & \multicolumn{3}{c}{RCV1} & \multicolumn{3}{c}{EURLEX} & \multicolumn{3}{c}{UKLEX} \\
\cmidrule(l{2pt}r{2pt}){2-4}\cmidrule(l{2pt}r{2pt}){5-7}\cmidrule(l{2pt}r{2pt}){8-10}
 & FedAvg & FedHar. & FedCoCA & FedAvg & FedHar. & FedCoCA & FedAvg & FedHar. & FedCoCA \\
\midrule
Rnd 0 (training only) & 42.8 & 42.8 & 45.6 & 38.9 & 39.7 & 41.6 & 39.5 & 40.0 & 47.0 \\
\midrule
Random & 47.7 & 47.4 & 55.0 & 42.9 & 42.6 & 43.0 & 62.8 & 65.0 & 65.2 \\
Uncertainty & 51.6 & -- & 59.9 & \textbf{50.0} & -- & 48.3 & 60.4 & -- & 64.2 \\
AUDI & 53.6 & 52.4 & 59.7 & 49.4 & 49.7 & 49.7 & 63.0 & 64.0 & 64.2 \\
FairFAL & 52.3 & -- & 59.3 & 49.4 & -- & 48.5 & 64.0 & -- & 65.1 \\
OrigCRAB & 50.8 & 50.3 & 58.3 & 46.9 & 46.5 & 47.3 & 62.7 & 64.5 & 67.0 \\
FedCoCA & 52.8 & 52.2 & \textbf{60.8} & 49.5 & 49.3 & 49.9 & 66.0 & 67.4 & \textbf{69.1} \\
\bottomrule
\end{tabular}

\caption{Training $\times$ acquisition, OF1 (\%), final round (5 seeds); columns are training methods (FedHar.: FedHarmony), rows acquisition rules. Rnd 0: before any acquisition. Uncertainty and FairFAL were not run on FedHarmony training; best cell per dataset in bold.}
\label{tab:A-fact-OF1-final}
\end{table}
\begin{table}[!htbp]
\centering
\small
\setlength{\tabcolsep}{3.0pt}
% generated by analysis/make_latex_tables.py -- do not edit
\begin{tabular}{@{}lccccccccc@{}}
\toprule
Acquisition $\backslash$ training & \multicolumn{3}{c}{RCV1} & \multicolumn{3}{c}{EURLEX} & \multicolumn{3}{c}{UKLEX} \\
\cmidrule(l{2pt}r{2pt}){2-4}\cmidrule(l{2pt}r{2pt}){5-7}\cmidrule(l{2pt}r{2pt}){8-10}
 & FedAvg & FedHar. & FedCoCA & FedAvg & FedHar. & FedCoCA & FedAvg & FedHar. & FedCoCA \\
\midrule
Rnd 0 (training only) & 10.1 & 9.8 & 10.6 & 16.7 & 16.2 & 17.4 & 19.7 & 21.3 & 24.3 \\
\midrule
Random & 15.8 & 16.0 & 18.1 & 25.4 & 26.2 & 27.3 & 35.4 & 40.8 & 41.0 \\
Uncertainty & 18.1 & -- & 19.8 & 27.4 & -- & 27.0 & 30.8 & -- & 35.9 \\
AUDI & 19.0 & 18.8 & 20.7 & 28.3 & 28.1 & 27.7 & 33.5 & 36.0 & 37.2 \\
FairFAL & 19.4 & -- & \textbf{21.6} & 28.6 & -- & 28.7 & 33.6 & -- & 37.9 \\
OrigCRAB & 17.6 & 17.4 & 19.9 & 27.6 & 28.0 & 28.5 & 35.1 & 39.2 & 42.1 \\
FedCoCA & 19.4 & 19.2 & 21.4 & 30.2 & 30.5 & \textbf{31.2} & 35.8 & 41.2 & \textbf{44.4} \\
\bottomrule
\end{tabular}

\caption{Training $\times$ acquisition, MaF1 (\%), mean over rounds 0--10 (5 seeds); columns are training methods (FedHar.: FedHarmony), rows acquisition rules. Rnd 0: before any acquisition. Uncertainty and FairFAL were not run on FedHarmony training; best cell per dataset in bold.}
\label{tab:A-fact-MaF1-mean}
\end{table}
\begin{table}[!htbp]
\centering
\small
\setlength{\tabcolsep}{3.0pt}
% generated by analysis/make_latex_tables.py -- do not edit
\begin{tabular}{@{}lccccccccc@{}}
\toprule
Acquisition $\backslash$ training & \multicolumn{3}{c}{RCV1} & \multicolumn{3}{c}{EURLEX} & \multicolumn{3}{c}{UKLEX} \\
\cmidrule(l{2pt}r{2pt}){2-4}\cmidrule(l{2pt}r{2pt}){5-7}\cmidrule(l{2pt}r{2pt}){8-10}
 & FedAvg & FedHar. & FedCoCA & FedAvg & FedHar. & FedCoCA & FedAvg & FedHar. & FedCoCA \\
\midrule
Rnd 0 (training only) & 10.1 & 9.8 & 10.6 & 16.7 & 16.2 & 17.4 & 19.7 & 21.3 & 24.3 \\
\midrule
Random & 21.2 & 21.7 & 25.7 & 29.9 & 31.3 & 31.2 & 44.9 & 50.1 & 50.7 \\
Uncertainty & 22.9 & -- & 27.6 & 33.4 & -- & 32.0 & 41.1 & -- & 47.1 \\
AUDI & 24.3 & 24.6 & 29.0 & 33.8 & 34.7 & 34.1 & 44.2 & 47.6 & 48.4 \\
FairFAL & 24.6 & -- & \textbf{30.8} & 34.2 & -- & 33.8 & 45.5 & -- & 49.9 \\
OrigCRAB & 23.2 & 23.6 & 28.2 & 32.4 & 33.5 & 33.1 & 44.0 & 48.8 & 51.5 \\
FedCoCA & 25.7 & 25.6 & 29.9 & 35.2 & 36.0 & \textbf{36.4} & 49.5 & 53.4 & \textbf{56.4} \\
\bottomrule
\end{tabular}

\caption{Training $\times$ acquisition, MaF1 (\%), final round (5 seeds); columns are training methods (FedHar.: FedHarmony), rows acquisition rules. Rnd 0: before any acquisition. Uncertainty and FairFAL were not run on FedHarmony training; best cell per dataset in bold.}
\label{tab:A-fact-MaF1-final}
\end{table}
\begin{table}[!htbp]
\centering
\small
\setlength{\tabcolsep}{3.0pt}
% generated by analysis/make_latex_tables.py -- do not edit
\begin{tabular}{@{}lccccccccc@{}}
\toprule
Acquisition $\backslash$ training & \multicolumn{3}{c}{RCV1} & \multicolumn{3}{c}{EURLEX} & \multicolumn{3}{c}{UKLEX} \\
\cmidrule(l{2pt}r{2pt}){2-4}\cmidrule(l{2pt}r{2pt}){5-7}\cmidrule(l{2pt}r{2pt}){8-10}
 & FedAvg & FedHar. & FedCoCA & FedAvg & FedHar. & FedCoCA & FedAvg & FedHar. & FedCoCA \\
\midrule
Rnd 0 (training only) & 11.8 & 11.6 & 11.9 & 19.8 & 19.1 & 20.9 & 26.4 & 28.0 & 33.6 \\
\midrule
Random & 18.5 & 18.7 & 21.3 & 28.6 & 29.6 & 30.8 & 40.9 & 46.6 & 48.5 \\
Uncertainty & 19.4 & -- & 21.4 & 28.5 & -- & 28.4 & 40.2 & -- & 46.6 \\
AUDI & 20.5 & 20.5 & 22.5 & 29.4 & 29.3 & 29.3 & 43.9 & 46.0 & 48.7 \\
FairFAL & 21.2 & -- & 23.4 & 29.9 & -- & 30.2 & 43.7 & -- & 49.1 \\
OrigCRAB & 20.2 & 19.9 & 23.0 & 29.7 & 30.5 & 30.8 & 42.3 & 47.6 & 50.3 \\
FedCoCA & 21.7 & 21.4 & \textbf{24.2} & 31.8 & 32.3 & \textbf{33.1} & 44.4 & 49.3 & \textbf{53.2} \\
\bottomrule
\end{tabular}

\caption{Training $\times$ acquisition, mAP (\%), mean over rounds 0--10 (5 seeds); columns are training methods (FedHar.: FedHarmony), rows acquisition rules. Rnd 0: before any acquisition. Uncertainty and FairFAL were not run on FedHarmony training; best cell per dataset in bold.}
\label{tab:A-fact-mAP-mean}
\end{table}
\begin{table}[!htbp]
\centering
\small
\setlength{\tabcolsep}{3.0pt}
% generated by analysis/make_latex_tables.py -- do not edit
\begin{tabular}{@{}lccccccccc@{}}
\toprule
Acquisition $\backslash$ training & \multicolumn{3}{c}{RCV1} & \multicolumn{3}{c}{EURLEX} & \multicolumn{3}{c}{UKLEX} \\
\cmidrule(l{2pt}r{2pt}){2-4}\cmidrule(l{2pt}r{2pt}){5-7}\cmidrule(l{2pt}r{2pt}){8-10}
 & FedAvg & FedHar. & FedCoCA & FedAvg & FedHar. & FedCoCA & FedAvg & FedHar. & FedCoCA \\
\midrule
Rnd 0 (training only) & 11.8 & 11.6 & 11.9 & 19.8 & 19.1 & 20.9 & 26.4 & 28.0 & 33.6 \\
\midrule
Random & 25.6 & 26.4 & 30.3 & 34.1 & 35.7 & 36.3 & 50.0 & 55.0 & 56.6 \\
Uncertainty & 25.1 & -- & 30.5 & 34.1 & -- & 32.5 & 48.1 & -- & 54.7 \\
AUDI & 26.9 & 27.4 & 32.0 & 35.0 & 35.9 & 35.4 & 52.3 & 55.3 & 55.9 \\
FairFAL & 27.8 & -- & 33.6 & 35.6 & -- & 35.2 & 53.2 & -- & 56.7 \\
OrigCRAB & 26.8 & 27.3 & 32.5 & 35.0 & 36.5 & 36.6 & 50.7 & 55.1 & 58.0 \\
FedCoCA & 28.6 & 28.9 & \textbf{34.4} & 37.7 & 38.7 & \textbf{39.1} & 55.8 & 58.4 & \textbf{61.6} \\
\bottomrule
\end{tabular}

\caption{Training $\times$ acquisition, mAP (\%), final round (5 seeds); columns are training methods (FedHar.: FedHarmony), rows acquisition rules. Rnd 0: before any acquisition. Uncertainty and FairFAL were not run on FedHarmony training; best cell per dataset in bold.}
\label{tab:A-fact-mAP-final}
\end{table}

\begin{table}[!htbp]
\centering
\scriptsize
\setlength{\tabcolsep}{2.8pt}
% generated by analysis/make_latex_tables.py -- do not edit
\begin{tabular}{@{}lrrrrrrrrr@{}}
\toprule
 & \multicolumn{3}{c}{RCV1} & \multicolumn{3}{c}{EURLEX} & \multicolumn{3}{c}{UKLEX} \\
\cmidrule(lr){2-4}\cmidrule(lr){5-7}\cmidrule(l){8-10}
FedCoCA acquisition & OF1 & MaF1 & mAP & OF1 & MaF1 & mAP & OF1 & MaF1 & mAP \\
\midrule
\multicolumn{10}{@{}l}{\emph{FedAvg training}} \\
vs.\ Random & +3.5\sig (5/5) & +3.6\sig (5/5) & +3.1\sig (5/5) & +5.8\sig (5/5) & +4.8\sig (5/5) & +3.1\sig (5/5) & $-$0.0 (3/5) & +0.4 (3/5) & +3.5\sig (5/5) \\
vs.\ Uncertainty & $-$1.3\sig (0/5) & +1.3\sig (5/5) & +2.3\sig (5/5) & +0.5 (5/5) & +2.8\sig (5/5) & +3.2\sig (5/5) & +3.9\sig (5/5) & +5.0\sig (5/5) & +4.2\sig (5/5) \\
vs.\ AUDI & $-$1.9\sig (0/5) & +0.4\sig (4/5) & +1.2\sig (5/5) & +0.3 (4/5) & +1.9\sig (5/5) & +2.3\sig (5/5) & +1.1\sig (5/5) & +2.3\sig (5/5) & +0.5\sig (4/5) \\
vs.\ FairFAL & $-$1.6\sig (0/5) & $-$0.0 (3/5) & +0.5\sig (5/5) & +0.8\sig (5/5) & +1.6\sig (5/5) & +1.9\sig (5/5) & +1.2 (4/5) & +2.2\sig (5/5) & +0.7 (5/5) \\
vs.\ OrigCRAB & +2.2\sig (5/5) & +1.8\sig (5/5) & +1.4\sig (5/5) & +2.4\sig (5/5) & +2.6\sig (5/5) & +2.0\sig (5/5) & $-$0.1 (3/5) & +0.7 (4/5) & +2.1\sig (5/5) \\
\midrule
\multicolumn{10}{@{}l}{\emph{FedHarmony training}} \\
vs.\ Random & +3.2\sig (5/5) & +3.2\sig (5/5) & +2.7\sig (5/5) & +5.8\sig (5/5) & +4.3\sig (5/5) & +2.6\sig (5/5) & +0.5 (3/5) & +0.5 (3/5) & +2.7\sig (5/5) \\
vs.\ AUDI & $-$1.7\sig (0/5) & +0.4 (4/5) & +0.9\sig (5/5) & +0.3 (3/5) & +2.4\sig (5/5) & +3.0\sig (5/5) & +4.8\sig (5/5) & +5.3\sig (5/5) & +3.4\sig (5/5) \\
vs.\ OrigCRAB & +1.4 (4/5) & +1.8\sig (5/5) & +1.5\sig (5/5) & +2.2\sig (5/5) & +2.5\sig (5/5) & +1.8\sig (5/5) & +1.4 (4/5) & +2.0 (5/5) & +1.8 (4/5) \\
\midrule
\multicolumn{10}{@{}l}{\emph{FedCoCA training}} \\
vs.\ Random & +2.8\sig (5/5) & +3.4\sig (5/5) & +2.9\sig (5/5) & +5.2\sig (5/5) & +3.9\sig (5/5) & +2.3\sig (5/5) & +2.0\sig (5/5) & +3.5\sig (5/5) & +4.6\sig (5/5) \\
vs.\ Uncertainty & +0.9\sig (5/5) & +1.6\sig (5/5) & +2.8\sig (5/5) & +1.0\sig (5/5) & +4.1\sig (5/5) & +4.7\sig (5/5) & +6.0\sig (5/5) & +8.5\sig (5/5) & +6.6\sig (5/5) \\
vs.\ AUDI & +0.4 (3/5) & +0.7\sig (5/5) & +1.7\sig (5/5) & +0.6\sig (5/5) & +3.4\sig (5/5) & +3.8\sig (5/5) & +5.0\sig (5/5) & +7.3\sig (5/5) & +4.5\sig (5/5) \\
vs.\ FairFAL & +0.6\sig (5/5) & $-$0.2 (3/5) & +0.8 (4/5) & +0.8\sig (5/5) & +2.4\sig (5/5) & +2.9\sig (5/5) & +4.5\sig (5/5) & +6.5\sig (5/5) & +4.1\sig (5/5) \\
vs.\ OrigCRAB & +1.2\sig (5/5) & +1.5\sig (5/5) & +1.2\sig (5/5) & +2.3\sig (5/5) & +2.7\sig (5/5) & +2.3\sig (5/5) & +1.1\sig (5/5) & +2.3\sig (5/5) & +2.9\sig (5/5) \\
\bottomrule
\end{tabular}

\caption{Paired differences in percentage points (FedCoCA acquisition minus each alternative) under the same training, averaged over rounds 0--10. $^*$ indicates $p<0.05$. Parentheses give the number of seeds on which FedCoCA acquisition scores higher.}
\label{tab:A-same}
\end{table}

\begin{table}[!htbp]
\centering
\scriptsize
\setlength{\tabcolsep}{2.8pt}
% generated by analysis/make_latex_tables.py -- do not edit
\begin{tabular}{@{}lrrrrrrrrr@{}}
\toprule
 & \multicolumn{3}{c}{RCV1} & \multicolumn{3}{c}{EURLEX} & \multicolumn{3}{c}{UKLEX} \\
\cmidrule(lr){2-4}\cmidrule(lr){5-7}\cmidrule(l){8-10}
Variant ($\Delta$ vs.\ reference) & OF1 & MaF1 & mAP & OF1 & MaF1 & mAP & OF1 & MaF1 & mAP \\
\midrule
\multicolumn{10}{@{}l}{\emph{Shared LCPM and acquisition design}} \\
$\cons$ = mean of client ratios & $-$1.77\sig (0/5) & $-$1.14\sig (0/5) & $-$1.71\sig (0/5) & +0.05 (3/5) & $-$0.31 (1/5) & $-$0.36 (1/5) & $-$0.68 (1/5) & $-$0.20 (2/5) & $-$1.01\sig (0/5) \\
absence rule $\negcons > 2\sigma$ & $-$0.59\sig (0/5) & $-$0.66\sig (1/5) & $-$1.81\sig (0/5) & $-$0.81\sig (0/5) & $-$3.83\sig (0/5) & $-$4.36\sig (0/5) & $-$0.79\sig (0/5) & $-$1.63\sig (0/5) & $-$2.35\sig (0/5) \\
alignment target = label counts & $-$0.47 (1/5) & +3.31\sig (5/5) & +2.23\sig (5/5) & +1.81\sig (5/5) & $-$0.45 (1/5) & $-$0.95\sig (0/5) & $-$1.67\sig (0/5) & $-$1.34\sig (0/5) & $-$2.17\sig (0/5) \\
CRAB on each client's own counts$^\dagger$ & +0.64 (4/5) & +0.34 (4/5) & +0.25 (4/5) & +0.22 (2/5) & +0.04 (2/5) & +0.20 (3/5) & +0.27 (2/5) & $-$0.18 (2/5) & $-$0.09 (2/5) \\
\midrule
\multicolumn{10}{@{}l}{\emph{Component ablation}} \\
w/o label-wise path (Pos) & $-$1.87\sig (0/5) & $-$2.69\sig (0/5) & $-$2.19\sig (0/5) & -- & -- & -- & $-$1.02\sig (0/5) & $-$2.05\sig (0/5) & $-$2.00\sig (0/5) \\
w/o conditional-absence path (Neg) & $-$0.00 (3/5) & +0.04 (3/5) & +0.03 (4/5) & -- & -- & -- & +0.16 (4/5) & +0.40 (4/5) & $-$0.34 (1/5) \\
w/o hard-to-learn path (Hard) & +0.03 (3/5) & +0.16 (3/5) & +0.10 (3/5) & -- & -- & -- & $-$1.48\sig (0/5) & $-$2.62\sig (0/5) & $-$2.54\sig (0/5) \\
uniform weights ($a_n{=}1$) & $-$0.00 (3/5) & +0.19 (4/5) & +0.18 (4/5) & -- & -- & -- & $-$0.04 (2/5) & $-$0.25 (2/5) & $-$0.28 (2/5) \\
frequency weights ($a_n{=}P(n)$) & $-$0.03 (2/5) & +0.18 (3/5) & +0.24 (3/5) & -- & -- & -- & $-$0.30 (1/5) & $-$0.80 (1/5) & $-$0.46\sig (1/5) \\
statistics on labeled + unlabeled & +0.00 (3/5) & +0.53 (4/5) & +0.07 (2/5) & -- & -- & -- & $-$0.15 (2/5) & +0.01 (3/5) & $-$0.31 (3/5) \\
w/o quality-weighted aggregation & +0.90\sig (5/5) & +1.41\sig (5/5) & +1.19\sig (5/5) & -- & -- & -- & $-$0.39 (1/5) & $-$1.25 (1/5) & $-$1.25\sig (0/5) \\
\bottomrule
\end{tabular}

\caption{Round-averaged differences from FedCoCA in percentage points. For $^\dagger$, the reference is OrigCRAB with pooled counts and both variants use FedAvg training. $^*$ indicates $p<0.05$. Parentheses give the number of seeds on which the variant scores higher.}
\label{tab:A-design-mean}
\end{table}

\begin{table}[!htbp]
\centering
\scriptsize
\setlength{\tabcolsep}{2.8pt}
% generated by analysis/make_latex_tables.py -- do not edit
\begin{tabular}{@{}lrrrrrrrrr@{}}
\toprule
 & \multicolumn{3}{c}{RCV1} & \multicolumn{3}{c}{EURLEX} & \multicolumn{3}{c}{UKLEX} \\
\cmidrule(lr){2-4}\cmidrule(lr){5-7}\cmidrule(l){8-10}
Variant ($\Delta$ vs.\ reference) & OF1 & MaF1 & mAP & OF1 & MaF1 & mAP & OF1 & MaF1 & mAP \\
\midrule
\multicolumn{10}{@{}l}{\emph{Shared LCPM and acquisition design}} \\
$\cons$ = mean of client ratios & $-$0.55 (2/5) & $-$1.08\sig (0/5) & $-$1.62\sig (0/5) & +0.16 (3/5) & $-$0.09 (3/5) & $-$0.04 (2/5) & $-$0.78 (1/5) & $-$0.72 (2/5) & $-$1.06 (1/5) \\
absence rule $\negcons > 2\sigma$ & $-$0.56 (2/5) & $-$1.18 (1/5) & $-$2.20\sig (0/5) & $-$0.85 (2/5) & $-$4.02\sig (0/5) & $-$6.14\sig (0/5) & $-$2.19\sig (0/5) & $-$3.48\sig (0/5) & $-$3.74 (0/5) \\
alignment target = label counts & $-$1.54\sig (0/5) & +2.74\sig (5/5) & +1.39 (3/5) & +1.00 (4/5) & $-$1.90\sig (0/5) & $-$3.49\sig (0/5) & $-$0.54 (2/5) & +0.16 (3/5) & $-$0.28 (2/5) \\
CRAB on each client's own counts$^\dagger$ & +0.18 (3/5) & +0.36 (3/5) & +0.74 (4/5) & +0.29 (3/5) & $-$0.16 (2/5) & +0.07 (4/5) & +0.15 (3/5) & $-$0.25 (1/5) & +0.09 (4/5) \\
\midrule
\multicolumn{10}{@{}l}{\emph{Component ablation}} \\
w/o label-wise path (Pos) & $-$3.46\sig (0/5) & $-$2.63\sig (0/5) & $-$2.44\sig (0/5) & -- & -- & -- & $-$0.78 (0/5) & $-$1.14 (1/5) & $-$1.37 (0/5) \\
w/o conditional-absence path (Neg) & +0.15 (3/5) & +0.35 (5/5) & +0.27 (3/5) & -- & -- & -- & $-$0.63 (1/5) & $-$0.36 (2/5) & $-$1.09 (2/5) \\
w/o hard-to-learn path (Hard) & +0.09 (3/5) & +0.62 (5/5) & +0.63\sig (5/5) & -- & -- & -- & $-$2.77\sig (0/5) & $-$4.00\sig (0/5) & $-$3.95\sig (0/5) \\
uniform weights ($a_n{=}1$) & $-$0.07 (2/5) & +0.90\sig (5/5) & +0.78\sig (5/5) & -- & -- & -- & $-$0.54 (1/5) & $-$0.64 (1/5) & $-$0.73 (3/5) \\
frequency weights ($a_n{=}P(n)$) & $-$0.30 (1/5) & +0.29 (4/5) & +0.62\sig (4/5) & -- & -- & -- & $-$0.54 (1/5) & $-$0.59 (2/5) & $-$0.62 (1/5) \\
statistics on labeled + unlabeled & $-$0.05 (2/5) & +0.41 (4/5) & $-$0.30 (1/5) & -- & -- & -- & $-$0.50 (1/5) & $-$0.11 (2/5) & $-$0.99 (1/5) \\
w/o quality-weighted aggregation & +0.28 (4/5) & +1.23\sig (5/5) & +1.31\sig (5/5) & -- & -- & -- & $-$0.53 (2/5) & $-$0.62 (3/5) & $-$1.27 (1/5) \\
\bottomrule
\end{tabular}

\caption{As Table~\ref{tab:A-design-mean}, at the final round.}
\label{tab:A-design-final}
\end{table}

\begin{table}[!htbp]
\centering
\scriptsize
\setlength{\tabcolsep}{2.5pt}
% generated by analysis/make_latex_tables.py -- do not edit
\begin{tabular}{@{}lccccc@{}}
\toprule
Variant & Rnd 0 & Final & Mean & MAE & flagged pairs \\
\midrule
\multicolumn{6}{@{}l}{\emph{RCV1}} \\
FedCoCA & 45.6\std{1.7} & 60.8\std{0.6} & 56.0\std{0.4} & 0.172\std{0.010} & 9\std{4} \\
$\cons$ = mean of client ratios & 43.0\std{1.4} & 60.3\std{1.0} & 54.2\std{0.5} & 0.199\std{0.003} & 2\std{1} \\
absence rule $\negcons > 2\sigma$ & 45.6\std{1.7} & 60.3\std{0.9} & 55.4\std{0.3} & 0.203\std{0.012} & 5050\std{0} \\
alignment target = label counts & 43.4\std{2.1} & 59.3\std{1.6} & 55.5\std{1.4} & 0.149\std{0.011} & 26\std{27} \\
\midrule
\multicolumn{6}{@{}l}{\emph{EURLEX}} \\
FedCoCA & 41.6\std{1.7} & 49.9\std{0.8} & 49.6\std{0.4} & 0.156\std{0.004} & 5\std{5} \\
$\cons$ = mean of client ratios & 41.6\std{0.7} & 50.1\std{1.3} & 49.6\std{0.5} & 0.159\std{0.004} & 2\std{2} \\
absence rule $\negcons > 2\sigma$ & 41.6\std{1.7} & 49.0\std{1.0} & 48.8\std{0.2} & 0.151\std{0.003} & 4950\std{0} \\
alignment target = label counts & 44.6\std{0.8} & 50.9\std{0.9} & 51.4\std{0.2} & 0.143\std{0.002} & 1\std{1} \\
\midrule
\multicolumn{6}{@{}l}{\emph{UKLEX}} \\
FedCoCA & 47.0\std{2.8} & 69.1\std{0.8} & 61.4\std{1.0} & 0.032\std{0.001} & 75\std{5} \\
$\cons$ = mean of client ratios & 42.9\std{3.0} & 68.4\std{0.7} & 60.7\std{0.9} & 0.058\std{0.003} & 38\std{6} \\
absence rule $\negcons > 2\sigma$ & 47.0\std{2.8} & 67.0\std{0.8} & 60.6\std{0.8} & 0.039\std{0.003} & 153\std{0} \\
alignment target = label counts & 42.0\std{2.9} & 68.6\std{1.3} & 59.7\std{1.2} & 0.036\std{0.003} & 70\std{7} \\
\bottomrule
\end{tabular}

\caption{FedCoCA variants. We report round-0, final and round-averaged OF1. MAE measures the error of the acquisition LCPM relative to empirical conditional probabilities (Appendix~\ref{app:A}), averaged over acquisition steps. Flagged pairs are conditional-absence pairs per client per acquisition round.}
\label{tab:A-design}
\end{table}

\clearpage
%------------------------------------------------------------------------
\section{Results at Every Acquisition Round}
\label{app:D}

\begin{figure}[!htbp]
\centering
\includegraphics[width=\textwidth]{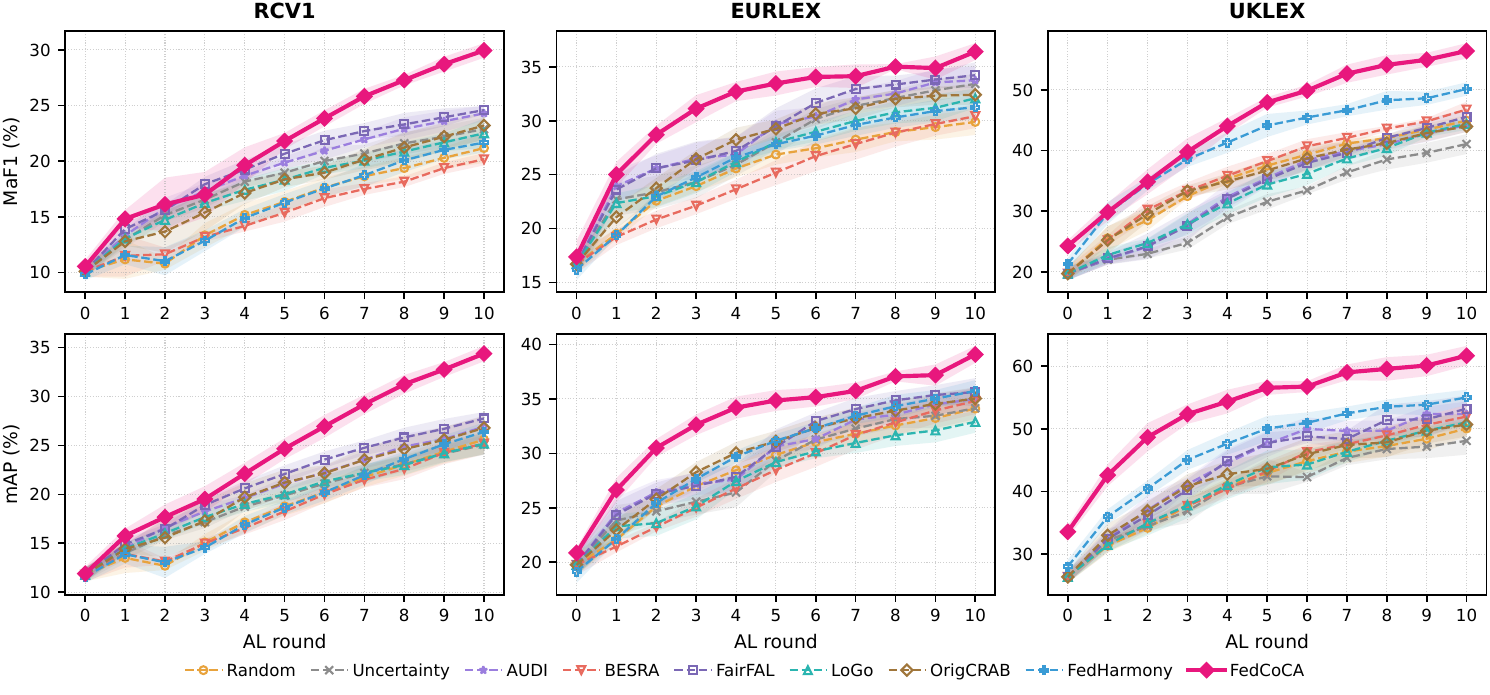}
\caption{MaF1 and mAP at every acquisition round (mean $\pm$ std over 5 seeds).}
\label{fig:A-macro}
\end{figure}

Tables~\ref{tab:A-rcv1}--\ref{tab:A-uklex} list every method at every acquisition round in all three metrics, Table~\ref{tab:A-gaps} the paired gap between FedCoCA and each baseline, and Figure~\ref{fig:A-macro} the MaF1 and mAP curves. FedCoCA is higher than every baseline on every seed in all three metrics averaged over rounds, on all datasets. Two patterns are worth noting. On EURLEX, FedCoCA's OF1 rises quickly, peaks around round 4 and then declines slightly while the uncertainty-based baselines catch up by rounds 7--9; its MaF1 and mAP, however, rise almost monotonically and peak at the final round, so the late convergence in OF1 reflects frequent labels rather than a general loss of quality. On UKLEX, FedHarmony is the strongest baseline in every metric, which matches the factorial result that FedHarmony training helps on UKLEX but not on RCV1 and EURLEX.

\begin{table}[!htbp]
\centering
\scriptsize
\setlength{\tabcolsep}{2.6pt}
% generated by analysis/make_latex_tables.py -- do not edit
\begin{tabular}{@{}lrrrrrrrrr@{}}
\toprule
 & \multicolumn{3}{c}{RCV1} & \multicolumn{3}{c}{EURLEX} & \multicolumn{3}{c}{UKLEX} \\
\cmidrule(lr){2-4}\cmidrule(lr){5-7}\cmidrule(l){8-10}
Baseline & OF1 & MaF1 & mAP & OF1 & MaF1 & mAP & OF1 & MaF1 & mAP \\
\midrule
\multicolumn{10}{@{}l}{\emph{Mean over rounds}} \\
Random & +10.1\sig (5/5) & +5.6\sig (5/5) & +5.7\sig (5/5) & +7.0\sig (5/5) & +5.8\sig (5/5) & +4.4\sig (5/5) & +6.4\sig (5/5) & +9.0\sig (5/5) & +12.2\sig (5/5) \\
Uncertainty & +5.3\sig (5/5) & +3.3\sig (5/5) & +4.8\sig (5/5) & +1.7\sig (5/5) & +3.8\sig (5/5) & +4.6\sig (5/5) & +10.3\sig (5/5) & +13.6\sig (5/5) & +12.9\sig (5/5) \\
AUDI & +4.7\sig (5/5) & +2.4\sig (5/5) & +3.7\sig (5/5) & +1.5\sig (5/5) & +2.9\sig (5/5) & +3.7\sig (5/5) & +7.5\sig (5/5) & +11.0\sig (5/5) & +9.3\sig (5/5) \\
BESRA & +11.9\sig (5/5) & +6.1\sig (5/5) & +5.8\sig (5/5) & +8.0\sig (5/5) & +6.5\sig (5/5) & +5.1\sig (5/5) & +5.4\sig (5/5) & +8.0\sig (5/5) & +11.4\sig (5/5) \\
FairFAL & +5.0\sig (5/5) & +2.0\sig (5/5) & +3.0\sig (5/5) & +2.0\sig (5/5) & +2.5\sig (5/5) & +3.2\sig (5/5) & +7.6\sig (5/5) & +10.8\sig (5/5) & +9.4\sig (5/5) \\
LoGo & +6.8\sig (5/5) & +3.7\sig (5/5) & +4.7\sig (5/5) & +2.5\sig (5/5) & +4.5\sig (5/5) & +5.2\sig (5/5) & +8.3\sig (5/5) & +11.4\sig (5/5) & +11.8\sig (5/5) \\
OrigCRAB & +8.8\sig (5/5) & +3.8\sig (5/5) & +4.0\sig (5/5) & +3.6\sig (5/5) & +3.5\sig (5/5) & +3.4\sig (5/5) & +6.3\sig (5/5) & +9.3\sig (5/5) & +10.9\sig (5/5) \\
FedHarmony & +10.4\sig (5/5) & +5.5\sig (5/5) & +5.5\sig (5/5) & +7.1\sig (5/5) & +5.0\sig (5/5) & +3.4\sig (5/5) & +3.3\sig (5/5) & +3.6\sig (5/5) & +6.6\sig (5/5) \\
\midrule
\multicolumn{10}{@{}l}{\emph{Final round}} \\
Random & +13.1\sig (5/5) & +8.8\sig (5/5) & +8.8\sig (5/5) & +7.0\sig (5/5) & +6.5\sig (5/5) & +5.0\sig (5/5) & +6.4\sig (5/5) & +11.5\sig (5/5) & +11.6\sig (5/5) \\
Uncertainty & +9.2\sig (5/5) & +7.1\sig (5/5) & +9.3\sig (5/5) & $-$0.1 (3/5) & +3.0\sig (5/5) & +4.9\sig (5/5) & +8.8\sig (5/5) & +15.3\sig (5/5) & +13.6\sig (5/5) \\
AUDI & +7.2\sig (5/5) & +5.6\sig (5/5) & +7.5\sig (5/5) & +0.5 (4/5) & +2.7\sig (5/5) & +4.1\sig (5/5) & +6.2\sig (5/5) & +12.2\sig (5/5) & +9.3\sig (5/5) \\
BESRA & +16.2\sig (5/5) & +9.8\sig (5/5) & +9.2\sig (5/5) & +6.9\sig (5/5) & +6.0\sig (5/5) & +4.3\sig (5/5) & +5.5\sig (5/5) & +9.6\sig (5/5) & +9.7\sig (5/5) \\
FairFAL & +8.5\sig (5/5) & +5.4\sig (5/5) & +6.6\sig (5/5) & +0.5 (4/5) & +2.2\sig (5/5) & +3.5\sig (5/5) & +5.1\sig (5/5) & +10.9\sig (5/5) & +8.5\sig (5/5) \\
LoGo & +9.8\sig (5/5) & +7.4\sig (5/5) & +9.2\sig (5/5) & +1.0\sig (5/5) & +4.3\sig (5/5) & +6.2\sig (5/5) & +6.2\sig (5/5) & +12.0\sig (5/5) & +10.6\sig (5/5) \\
OrigCRAB & +10.1\sig (5/5) & +6.7\sig (5/5) & +7.6\sig (5/5) & +3.0\sig (5/5) & +4.0\sig (5/5) & +4.1\sig (5/5) & +6.5\sig (5/5) & +12.4\sig (5/5) & +11.0\sig (5/5) \\
FedHarmony & +13.4\sig (5/5) & +8.3\sig (5/5) & +8.0\sig (5/5) & +7.3\sig (5/5) & +5.2\sig (5/5) & +3.4\sig (5/5) & +4.2\sig (5/5) & +6.3\sig (5/5) & +6.6\sig (5/5) \\
\bottomrule
\end{tabular}

\caption{Paired differences in percentage points (FedCoCA minus each baseline) over five seeds. $^*$ indicates $p<0.05$. Parentheses give the number of seeds on which FedCoCA scores higher.}
\label{tab:A-gaps}
\end{table}

\begin{table}[!htbp]
\centering
\scriptsize
\setlength{\tabcolsep}{2.4pt}
% generated by analysis/make_latex_tables.py -- do not edit
\begin{tabular}{@{}rccccccccc@{}}
\toprule
Rnd & Random & Uncert. & AUDI & BESRA & FairFAL & LoGo & OrigCRAB & FedHarm. & FedCoCA \\
\midrule
\multicolumn{10}{@{}l}{\emph{OF1 (\%)}} \\
0 & \underline{42.8\std{1.4}} & 42.8\std{1.4} & 42.8\std{1.4} & 42.8\std{1.4} & 42.8\std{1.4} & 42.8\std{1.4} & 42.8\std{1.4} & 42.8\std{1.2} & \textbf{45.6\std{1.7}} \\
1 & 43.0\std{0.4} & 47.3\std{1.3} & 47.6\std{1.3} & 43.4\std{0.9} & \underline{48.2\std{1.1}} & 47.0\std{1.5} & 45.1\std{1.3} & 42.7\std{0.9} & \textbf{49.5\std{0.8}} \\
2 & 46.1\std{0.9} & 50.3\std{0.6} & \underline{50.9\std{1.0}} & 46.6\std{1.0} & 50.0\std{1.3} & 48.1\std{1.2} & 46.6\std{2.1} & 45.3\std{1.4} & \textbf{51.8\std{0.8}} \\
3 & 46.1\std{1.5} & 51.6\std{0.9} & \underline{52.5\std{0.5}} & 45.8\std{0.7} & 51.7\std{0.5} & 49.4\std{1.4} & 46.8\std{1.0} & 45.8\std{1.6} & \textbf{53.1\std{0.7}} \\
4 & 46.1\std{1.0} & 52.5\std{1.0} & \underline{53.0\std{0.5}} & 44.1\std{1.0} & 52.6\std{0.8} & 49.8\std{2.1} & 46.8\std{1.1} & 45.8\std{0.8} & \textbf{56.0\std{0.5}} \\
5 & 46.0\std{0.9} & 52.6\std{1.2} & 53.2\std{0.8} & 42.8\std{1.4} & \underline{53.2\std{0.8}} & 50.0\std{2.4} & 47.2\std{0.7} & 45.6\std{0.8} & \textbf{58.2\std{0.6}} \\
6 & 46.2\std{0.7} & 52.6\std{1.6} & 52.8\std{1.2} & 43.2\std{1.3} & \underline{53.2\std{0.9}} & 50.7\std{1.4} & 46.6\std{1.3} & 45.7\std{0.6} & \textbf{59.5\std{0.6}} \\
7 & 46.4\std{0.7} & 52.1\std{0.7} & 52.5\std{1.0} & 43.3\std{1.3} & \underline{52.9\std{1.0}} & 50.5\std{1.5} & 47.2\std{1.3} & 46.0\std{0.7} & \textbf{60.1\std{0.7}} \\
8 & 47.0\std{1.0} & 52.1\std{1.6} & \underline{52.7\std{1.0}} & 43.6\std{1.0} & 52.4\std{1.5} & 50.7\std{2.0} & 49.0\std{2.1} & 46.8\std{1.0} & \textbf{60.4\std{0.6}} \\
9 & 47.4\std{0.7} & 51.7\std{1.7} & \underline{52.7\std{1.3}} & 44.4\std{0.9} & 51.7\std{1.0} & 51.0\std{2.0} & 49.8\std{1.1} & 47.1\std{0.8} & \textbf{60.7\std{0.5}} \\
10 & 47.7\std{1.0} & 51.6\std{2.0} & \underline{53.6\std{1.1}} & 44.6\std{0.4} & 52.3\std{0.4} & 51.0\std{2.7} & 50.8\std{1.1} & 47.4\std{0.8} & \textbf{60.8\std{0.6}} \\
mean & 45.9\std{0.5} & 50.6\std{0.7} & \underline{51.3\std{0.5}} & 44.1\std{0.8} & 51.0\std{0.7} & 49.2\std{1.3} & 47.2\std{0.6} & 45.5\std{0.4} & \textbf{56.0\std{0.4}} \\
\midrule
\multicolumn{10}{@{}l}{\emph{MaF1 (\%)}} \\
0 & \underline{10.1\std{0.5}} & 10.1\std{0.5} & 10.1\std{0.5} & 10.1\std{0.5} & 10.1\std{0.5} & 10.1\std{0.5} & 10.1\std{0.5} & 9.8\std{0.5} & \textbf{10.6\std{0.6}} \\
1 & 11.2\std{1.8} & 13.0\std{0.8} & 13.3\std{0.5} & 11.5\std{1.9} & \underline{13.9\std{0.5}} & 13.0\std{0.4} & 12.8\std{0.4} & 11.6\std{0.8} & \textbf{14.8\std{0.8}} \\
2 & 10.8\std{0.5} & 15.2\std{0.6} & \underline{15.8\std{0.9}} & 11.6\std{0.6} & 15.6\std{0.5} & 14.7\std{0.8} & 13.7\std{1.9} & 11.0\std{1.3} & \textbf{16.1\std{2.4}} \\
3 & 13.3\std{1.1} & 16.5\std{0.8} & \underline{17.3\std{0.7}} & 13.2\std{0.4} & \textbf{17.9\std{0.7}} & 16.2\std{0.7} & 15.4\std{1.6} & 12.9\std{0.9} & 17.0\std{2.0} \\
4 & 15.2\std{1.0} & 18.2\std{0.5} & 18.7\std{0.4} & 14.2\std{0.5} & \underline{19.2\std{0.9}} & 17.4\std{1.0} & 17.1\std{1.0} & 14.9\std{0.8} & \textbf{19.6\std{1.6}} \\
5 & 16.3\std{1.0} & 19.0\std{0.6} & 19.9\std{0.5} & 15.4\std{0.8} & \underline{20.7\std{0.8}} & 18.3\std{1.0} & 18.4\std{0.7} & 16.3\std{0.8} & \textbf{21.8\std{0.7}} \\
6 & 17.6\std{0.9} & 20.0\std{1.3} & 20.9\std{0.8} & 16.7\std{0.8} & \underline{21.9\std{0.9}} & 19.4\std{0.6} & 19.0\std{0.6} & 17.6\std{0.7} & \textbf{23.8\std{0.7}} \\
7 & 18.6\std{0.9} & 20.7\std{0.8} & 22.0\std{0.7} & 17.5\std{0.5} & \underline{22.7\std{0.7}} & 20.0\std{0.7} & 20.1\std{1.0} & 18.7\std{1.0} & \textbf{25.8\std{0.7}} \\
8 & 19.4\std{1.0} & 21.6\std{1.0} & 22.9\std{1.0} & 18.2\std{0.5} & \underline{23.3\std{1.0}} & 20.9\std{0.8} & 21.2\std{1.3} & 20.1\std{1.0} & \textbf{27.3\std{0.5}} \\
9 & 20.3\std{1.0} & 22.2\std{1.0} & 23.6\std{0.9} & 19.4\std{0.5} & \underline{23.9\std{0.8}} & 21.7\std{0.8} & 22.2\std{1.2} & 21.0\std{0.8} & \textbf{28.7\std{0.7}} \\
10 & 21.2\std{1.3} & 22.9\std{1.0} & 24.3\std{0.7} & 20.2\std{0.6} & \underline{24.6\std{0.4}} & 22.5\std{1.3} & 23.2\std{1.2} & 21.7\std{0.9} & \textbf{29.9\std{0.7}} \\
mean & 15.8\std{0.7} & 18.1\std{0.5} & 19.0\std{0.5} & 15.3\std{0.5} & \underline{19.4\std{0.6}} & 17.7\std{0.6} & 17.6\std{0.8} & 16.0\std{0.6} & \textbf{21.4\std{0.7}} \\
\midrule
\multicolumn{10}{@{}l}{\emph{mAP (\%)}} \\
0 & \underline{11.8\std{0.7}} & 11.8\std{0.7} & 11.8\std{0.7} & 11.8\std{0.7} & 11.8\std{0.7} & 11.8\std{0.7} & 11.8\std{0.7} & 11.6\std{0.6} & \textbf{11.9\std{0.7}} \\
1 & 13.5\std{1.6} & 14.0\std{0.7} & 14.5\std{0.4} & 13.9\std{1.4} & \underline{14.9\std{0.5}} & 14.5\std{0.6} & 14.4\std{0.4} & 13.9\std{1.0} & \textbf{15.8\std{0.7}} \\
2 & 12.7\std{0.4} & 15.8\std{0.5} & \underline{16.6\std{0.8}} & 13.1\std{0.3} & 16.5\std{0.5} & 16.0\std{0.7} & 15.6\std{2.0} & 13.1\std{1.6} & \textbf{17.7\std{1.3}} \\
3 & 15.1\std{0.8} & 17.2\std{0.6} & 18.3\std{0.6} & 15.0\std{0.5} & \underline{18.9\std{0.7}} & 17.7\std{0.7} & 17.3\std{2.1} & 14.6\std{0.6} & \textbf{19.5\std{1.3}} \\
4 & 17.1\std{1.0} & 18.7\std{0.3} & 19.6\std{0.3} & 16.6\std{0.7} & \underline{20.6\std{0.7}} & 19.0\std{0.8} & 19.7\std{1.4} & 16.9\std{0.9} & \textbf{22.1\std{1.1}} \\
5 & 18.8\std{0.9} & 19.9\std{0.6} & 21.1\std{0.6} & 18.3\std{0.9} & \underline{22.1\std{0.9}} & 20.0\std{0.9} & 21.2\std{1.3} & 18.7\std{0.7} & \textbf{24.7\std{1.1}} \\
6 & 20.2\std{1.1} & 21.1\std{1.1} & 22.2\std{0.7} & 20.0\std{0.9} & \underline{23.6\std{0.8}} & 21.3\std{0.6} & 22.2\std{0.8} & 20.2\std{0.8} & \textbf{26.9\std{1.2}} \\
7 & 21.8\std{1.0} & 22.2\std{0.8} & 23.5\std{0.9} & 21.5\std{0.8} & \underline{24.8\std{0.7}} & 22.2\std{0.9} & 23.5\std{1.2} & 22.0\std{1.0} & \textbf{29.2\std{1.0}} \\
8 & 23.0\std{1.1} & 23.1\std{0.8} & 24.9\std{1.3} & 22.6\std{1.0} & \underline{25.8\std{1.0}} & 23.0\std{1.0} & 24.6\std{1.3} & 23.6\std{0.8} & \textbf{31.3\std{1.0}} \\
9 & 24.4\std{1.2} & 24.2\std{0.8} & 25.6\std{1.2} & 24.3\std{1.2} & \underline{26.7\std{1.0}} & 24.2\std{0.9} & 25.6\std{1.3} & 25.1\std{0.9} & \textbf{32.8\std{0.8}} \\
10 & 25.6\std{1.5} & 25.1\std{1.0} & 26.9\std{1.1} & 25.2\std{1.1} & \underline{27.8\std{0.7}} & 25.2\std{1.1} & 26.8\std{1.2} & 26.4\std{1.0} & \textbf{34.4\std{0.8}} \\
mean & 18.5\std{0.8} & 19.4\std{0.5} & 20.5\std{0.6} & 18.4\std{0.7} & \underline{21.2\std{0.6}} & 19.5\std{0.6} & 20.2\std{1.0} & 18.7\std{0.6} & \textbf{24.2\std{0.8}} \\
\bottomrule
\end{tabular}

\caption{RCV1: every acquisition round (\%, mean $\pm$ std over 5 seeds); best in bold, second underlined.}
\label{tab:A-rcv1}
\end{table}
\begin{table}[!htbp]
\centering
\scriptsize
\setlength{\tabcolsep}{2.4pt}
% generated by analysis/make_latex_tables.py -- do not edit
\begin{tabular}{@{}rccccccccc@{}}
\toprule
Rnd & Random & Uncert. & AUDI & BESRA & FairFAL & LoGo & OrigCRAB & FedHarm. & FedCoCA \\
\midrule
\multicolumn{10}{@{}l}{\emph{OF1 (\%)}} \\
0 & 38.9\std{1.5} & 38.9\std{1.5} & 38.9\std{1.5} & 38.9\std{1.5} & 38.9\std{1.5} & 38.9\std{1.5} & 38.9\std{1.5} & \underline{39.7\std{1.4}} & \textbf{41.6\std{1.7}} \\
1 & 42.1\std{1.4} & 46.2\std{1.4} & \underline{46.3\std{0.5}} & 42.7\std{1.8} & 45.8\std{0.8} & 45.5\std{0.4} & 43.4\std{1.3} & 42.2\std{1.0} & \textbf{48.3\std{1.3}} \\
2 & 42.5\std{0.8} & 46.7\std{0.8} & \underline{48.3\std{0.6}} & 41.0\std{1.1} & 47.5\std{1.3} & 46.0\std{1.2} & 44.6\std{1.5} & 42.9\std{0.9} & \textbf{51.0\std{0.5}} \\
3 & 42.5\std{0.9} & 46.8\std{1.1} & \underline{48.1\std{1.0}} & 40.6\std{1.6} & 47.5\std{1.3} & 46.3\std{0.9} & 46.6\std{0.8} & 42.8\std{0.9} & \textbf{51.4\std{1.2}} \\
4 & 42.9\std{0.7} & 46.9\std{1.1} & \underline{48.0\std{1.1}} & 40.4\std{1.0} & 47.1\std{0.6} & 47.4\std{1.4} & 46.9\std{1.2} & 43.0\std{0.6} & \textbf{51.5\std{0.3}} \\
5 & 43.3\std{0.9} & 48.8\std{2.0} & \underline{49.7\std{1.1}} & 40.9\std{1.5} & 47.7\std{1.3} & 49.0\std{0.6} & 47.6\std{0.8} & 43.1\std{0.8} & \textbf{51.3\std{0.4}} \\
6 & 43.1\std{0.7} & \underline{50.4\std{1.5}} & 49.5\std{1.0} & 42.0\std{1.0} & 49.8\std{0.7} & 48.6\std{0.8} & 47.8\std{1.0} & 42.7\std{0.4} & \textbf{50.9\std{0.4}} \\
7 & 43.4\std{1.0} & \textbf{50.8\std{0.6}} & 50.0\std{1.4} & 42.6\std{1.1} & 50.1\std{0.6} & 49.3\std{0.9} & 47.9\std{0.8} & 43.1\std{1.0} & \underline{50.4\std{0.7}} \\
8 & 43.3\std{0.7} & \textbf{50.5\std{0.6}} & 50.0\std{0.9} & 42.9\std{0.9} & \underline{50.1\std{1.0}} & 49.1\std{0.7} & 47.8\std{0.5} & 42.9\std{0.8} & 49.9\std{0.7} \\
9 & 43.2\std{0.4} & \underline{50.4\std{0.5}} & \textbf{50.5\std{0.9}} & 42.8\std{0.6} & 49.4\std{0.7} & 48.4\std{1.1} & 47.6\std{0.6} & 42.8\std{0.6} & 49.1\std{0.8} \\
10 & 42.9\std{0.8} & \textbf{50.0\std{0.5}} & 49.4\std{0.6} & 43.0\std{0.5} & 49.4\std{0.3} & 48.9\std{0.7} & 46.9\std{0.6} & 42.6\std{1.0} & \underline{49.9\std{0.8}} \\
mean & 42.5\std{0.8} & 47.9\std{0.5} & \underline{48.1\std{0.4}} & 41.6\std{0.9} & 47.6\std{0.5} & 47.1\std{0.7} & 46.0\std{0.7} & 42.5\std{0.7} & \textbf{49.6\std{0.4}} \\
\midrule
\multicolumn{10}{@{}l}{\emph{MaF1 (\%)}} \\
0 & \underline{16.7\std{0.9}} & 16.7\std{0.9} & 16.7\std{0.9} & 16.7\std{0.9} & 16.7\std{0.9} & 16.7\std{0.9} & 16.7\std{0.9} & 16.2\std{1.0} & \textbf{17.4\std{1.5}} \\
1 & 19.5\std{0.5} & 22.7\std{1.5} & \underline{23.9\std{1.5}} & 19.2\std{0.8} & 23.6\std{1.3} & 22.4\std{0.9} & 21.1\std{1.0} & 19.4\std{0.2} & \textbf{25.0\std{1.2}} \\
2 & 22.6\std{0.6} & 23.4\std{1.5} & 25.6\std{1.2} & 20.8\std{0.8} & \underline{25.6\std{1.3}} & 23.0\std{1.0} & 23.7\std{1.0} & 23.0\std{0.4} & \textbf{28.7\std{0.8}} \\
3 & 23.9\std{0.5} & 24.3\std{1.5} & \underline{26.5\std{1.5}} & 22.1\std{0.8} & 26.3\std{1.7} & 24.3\std{1.0} & 26.5\std{0.8} & 24.7\std{0.4} & \textbf{31.1\std{1.3}} \\
4 & 25.6\std{0.8} & 25.9\std{1.0} & 26.9\std{1.6} & 23.6\std{0.9} & 27.2\std{1.3} & 26.2\std{0.9} & \underline{28.2\std{1.1}} & 26.6\std{0.4} & \textbf{32.7\std{0.9}} \\
5 & 26.9\std{0.9} & 28.0\std{1.1} & \underline{29.7\std{1.2}} & 25.2\std{1.2} & 29.5\std{1.7} & 28.0\std{0.7} & 29.3\std{0.9} & 27.8\std{0.6} & \textbf{33.5\std{1.1}} \\
6 & 27.5\std{0.8} & 30.2\std{0.9} & 30.4\std{0.9} & 26.7\std{1.4} & \underline{31.7\std{1.4}} & 29.0\std{0.9} & 30.6\std{1.0} & 28.6\std{0.8} & \textbf{34.1\std{0.9}} \\
7 & 28.3\std{1.2} & 31.4\std{0.7} & 32.0\std{1.0} & 27.8\std{1.4} & \underline{33.0\std{1.2}} & 30.0\std{0.9} & 31.2\std{1.0} & 29.6\std{1.0} & \textbf{34.1\std{1.1}} \\
8 & 29.0\std{0.9} & 32.1\std{0.8} & 32.5\std{1.2} & 28.9\std{1.3} & \underline{33.4\std{0.8}} & 30.8\std{1.0} & 32.0\std{0.8} & 30.3\std{1.0} & \textbf{35.0\std{0.2}} \\
9 & 29.4\std{1.2} & 32.8\std{1.0} & 33.6\std{1.2} & 29.7\std{1.1} & \underline{33.8\std{0.8}} & 31.2\std{1.2} & 32.3\std{0.8} & 30.9\std{1.0} & \textbf{34.9\std{1.1}} \\
10 & 29.9\std{1.2} & 33.4\std{0.9} & 33.8\std{1.3} & 30.4\std{1.1} & \underline{34.2\std{1.2}} & 32.1\std{0.9} & 32.4\std{1.0} & 31.3\std{1.1} & \textbf{36.4\std{0.8}} \\
mean & 25.4\std{0.7} & 27.4\std{0.9} & 28.3\std{1.1} & 24.7\std{1.0} & \underline{28.6\std{1.1}} & 26.7\std{0.9} & 27.6\std{0.8} & 26.2\std{0.5} & \textbf{31.2\std{0.8}} \\
\midrule
\multicolumn{10}{@{}l}{\emph{mAP (\%)}} \\
0 & \underline{19.8\std{1.0}} & 19.8\std{1.0} & 19.8\std{1.0} & 19.8\std{1.0} & 19.8\std{1.0} & 19.8\std{1.0} & 19.8\std{1.0} & 19.1\std{1.0} & \textbf{20.9\std{0.5}} \\
1 & 22.1\std{0.4} & 23.8\std{1.4} & \underline{24.5\std{1.5}} & 21.4\std{0.5} & 24.4\std{1.3} & 23.3\std{1.1} & 23.0\std{0.9} & 22.1\std{0.3} & \textbf{26.6\std{1.1}} \\
2 & 25.1\std{0.2} & 24.7\std{1.1} & \underline{26.4\std{1.1}} & 23.2\std{0.4} & 26.3\std{1.0} & 23.6\std{1.2} & 25.8\std{0.9} & 25.4\std{0.3} & \textbf{30.5\std{0.8}} \\
3 & 27.0\std{0.4} & 25.6\std{1.2} & 27.2\std{1.0} & 25.0\std{0.8} & 27.0\std{1.3} & 25.1\std{1.2} & \underline{28.3\std{0.9}} & 27.6\std{0.4} & \textbf{32.6\std{0.9}} \\
4 & 28.5\std{0.5} & 26.4\std{1.4} & 27.6\std{1.2} & 26.8\std{0.9} & 27.8\std{1.1} & 27.5\std{0.8} & \underline{30.0\std{1.0}} & 29.7\std{0.6} & \textbf{34.2\std{1.0}} \\
5 & 29.9\std{0.8} & 29.3\std{1.0} & 30.6\std{0.7} & 28.5\std{1.1} & 30.6\std{1.6} & 29.2\std{0.5} & 31.1\std{1.0} & \underline{31.2\std{0.6}} & \textbf{34.9\std{1.0}} \\
6 & 31.0\std{0.7} & 31.3\std{0.5} & 31.3\std{0.9} & 30.0\std{1.3} & \underline{33.0\std{0.8}} & 30.2\std{0.6} & 32.3\std{0.9} & 32.3\std{0.6} & \textbf{35.2\std{0.9}} \\
7 & 31.8\std{1.1} & 32.3\std{0.7} & 33.1\std{0.7} & 31.7\std{1.4} & \underline{34.1\std{1.0}} & 31.0\std{0.9} & 33.2\std{1.0} & 33.5\std{0.7} & \textbf{35.7\std{0.8}} \\
8 & 32.6\std{0.9} & 33.2\std{0.8} & 33.6\std{0.9} & 32.8\std{1.2} & \underline{34.9\std{0.9}} & 31.7\std{1.0} & 33.9\std{0.8} & 34.3\std{1.1} & \textbf{37.1\std{0.5}} \\
9 & 33.2\std{1.1} & 33.5\std{1.1} & 34.5\std{0.9} & 33.9\std{1.2} & \underline{35.4\std{0.9}} & 32.1\std{1.1} & 34.5\std{1.0} & 35.0\std{0.8} & \textbf{37.2\std{1.0}} \\
10 & 34.1\std{1.2} & 34.1\std{1.0} & 35.0\std{1.0} & 34.8\std{1.2} & 35.6\std{1.3} & 32.9\std{1.0} & 35.0\std{1.0} & \underline{35.7\std{1.0}} & \textbf{39.1\std{0.8}} \\
mean & 28.6\std{0.6} & 28.5\std{0.7} & 29.4\std{0.7} & 28.0\std{0.9} & \underline{29.9\std{1.0}} & 27.8\std{0.8} & 29.7\std{0.9} & 29.6\std{0.5} & \textbf{33.1\std{0.6}} \\
\bottomrule
\end{tabular}

\caption{EURLEX: every acquisition round (\%, mean $\pm$ std over 5 seeds); best in bold, second underlined.}
\label{tab:A-eurlex}
\end{table}
\begin{table}[!htbp]
\centering
\scriptsize
\setlength{\tabcolsep}{2.4pt}
% generated by analysis/make_latex_tables.py -- do not edit
\begin{tabular}{@{}rccccccccc@{}}
\toprule
Rnd & Random & Uncert. & AUDI & BESRA & FairFAL & LoGo & OrigCRAB & FedHarm. & FedCoCA \\
\midrule
\multicolumn{10}{@{}l}{\emph{OF1 (\%)}} \\
0 & 39.5\std{3.8} & 39.5\std{3.8} & 39.5\std{3.8} & 39.5\std{3.8} & 39.5\std{3.8} & 39.5\std{3.8} & 39.5\std{3.8} & \underline{40.0\std{2.6}} & \textbf{47.0\std{2.8}} \\
1 & 46.7\std{1.0} & 42.3\std{2.5} & 42.2\std{2.4} & 47.4\std{2.3} & 42.6\std{3.3} & 43.9\std{3.3} & 46.3\std{4.2} & \underline{49.3\std{2.0}} & \textbf{50.7\std{2.3}} \\
2 & 49.4\std{1.4} & 42.2\std{1.0} & 44.0\std{3.4} & 51.1\std{2.1} & 43.9\std{2.6} & 45.3\std{3.4} & 50.2\std{2.4} & \underline{53.7\std{1.0}} & \textbf{55.4\std{2.1}} \\
3 & 52.8\std{0.9} & 45.3\std{3.5} & 50.0\std{2.4} & 53.8\std{1.2} & 49.2\std{2.8} & 48.2\std{4.4} & 54.1\std{1.1} & \underline{57.3\std{1.1}} & \textbf{59.1\std{1.7}} \\
4 & 55.5\std{0.8} & 50.4\std{1.1} & 53.9\std{1.8} & 56.2\std{1.0} & 54.1\std{1.0} & 51.8\std{2.6} & 55.3\std{1.4} & \underline{59.4\std{1.1}} & \textbf{61.8\std{1.0}} \\
5 & 57.7\std{0.7} & 52.6\std{3.3} & 56.7\std{1.6} & 57.8\std{0.5} & 57.1\std{1.4} & 55.3\std{3.4} & 56.6\std{2.1} & \underline{61.2\std{1.2}} & \textbf{64.2\std{0.6}} \\
6 & 58.5\std{1.2} & 53.4\std{1.1} & 59.5\std{1.5} & 60.4\std{0.7} & 58.8\std{1.4} & 56.3\std{3.0} & 58.3\std{2.4} & \underline{62.2\std{0.4}} & \textbf{65.1\std{0.6}} \\
7 & 60.0\std{1.2} & 57.2\std{1.2} & 60.2\std{1.0} & 61.0\std{0.8} & 58.6\std{1.6} & 58.3\std{1.9} & 60.2\std{0.5} & \underline{62.9\std{0.6}} & \textbf{66.9\std{0.9}} \\
8 & 60.2\std{0.8} & 59.1\std{1.5} & 60.7\std{1.0} & 61.8\std{0.8} & 61.7\std{1.6} & 60.2\std{1.4} & 60.9\std{1.2} & \underline{63.5\std{0.6}} & \textbf{67.5\std{0.9}} \\
9 & 61.0\std{1.0} & 59.1\std{1.9} & 62.7\std{1.1} & 62.6\std{0.9} & 61.9\std{2.2} & 61.5\std{0.6} & 61.7\std{1.3} & \underline{63.9\std{0.4}} & \textbf{68.1\std{0.7}} \\
10 & 62.8\std{0.3} & 60.4\std{1.7} & 63.0\std{0.7} & 63.7\std{1.1} & 64.0\std{0.8} & 62.9\std{0.7} & 62.7\std{0.7} & \underline{65.0\std{0.5}} & \textbf{69.1\std{0.8}} \\
mean & 54.9\std{1.0} & 51.1\std{1.5} & 53.9\std{1.3} & 55.9\std{0.7} & 53.8\std{1.2} & 53.0\std{2.3} & 55.1\std{1.4} & \underline{58.0\std{0.7}} & \textbf{61.4\std{1.0}} \\
\midrule
\multicolumn{10}{@{}l}{\emph{MaF1 (\%)}} \\
0 & 19.7\std{1.1} & 19.7\std{1.1} & 19.7\std{1.1} & 19.7\std{1.1} & 19.7\std{1.1} & 19.7\std{1.1} & 19.7\std{1.1} & \underline{21.3\std{1.0}} & \textbf{24.3\std{0.9}} \\
1 & 25.5\std{2.0} & 22.0\std{0.8} & 22.1\std{0.8} & 25.2\std{0.8} & 22.2\std{1.0} & 22.8\std{1.3} & 25.2\std{2.2} & \underline{29.7\std{1.8}} & \textbf{29.8\std{1.5}} \\
2 & 28.5\std{1.7} & 23.0\std{0.8} & 24.2\std{1.2} & 30.2\std{1.5} & 24.2\std{2.1} & 24.8\std{0.7} & 29.5\std{1.3} & \underline{34.5\std{1.1}} & \textbf{34.8\std{2.0}} \\
3 & 32.5\std{0.5} & 24.8\std{1.1} & 27.9\std{1.6} & 33.3\std{1.4} & 27.6\std{2.4} & 27.9\std{1.8} & 33.3\std{0.9} & \underline{38.5\std{1.2}} & \textbf{39.8\std{2.3}} \\
4 & 35.3\std{0.9} & 29.0\std{1.1} & 32.3\std{2.3} & 35.8\std{1.5} & 32.0\std{1.5} & 31.3\std{1.8} & 34.9\std{1.3} & \underline{41.3\std{1.7}} & \textbf{44.0\std{1.3}} \\
5 & 37.5\std{1.0} & 31.5\std{1.3} & 35.5\std{1.4} & 38.3\std{1.2} & 35.2\std{1.0} & 34.4\std{2.1} & 36.7\std{1.6} & \underline{44.1\std{1.9}} & \textbf{47.9\std{0.9}} \\
6 & 39.3\std{0.8} & 33.4\std{0.6} & 38.4\std{1.4} & 40.7\std{1.2} & 37.9\std{1.1} & 36.2\std{1.9} & 38.7\std{2.2} & \underline{45.4\std{1.2}} & \textbf{49.9\std{1.0}} \\
7 & 41.1\std{0.7} & 36.4\std{1.2} & 39.9\std{1.5} & 42.1\std{0.9} & 39.6\std{0.5} & 38.7\std{1.3} & 40.1\std{1.2} & \underline{46.6\std{1.0}} & \textbf{52.6\std{1.5}} \\
8 & 42.0\std{0.6} & 38.5\std{1.7} & 41.0\std{0.9} & 43.6\std{0.4} & 42.1\std{0.5} & 40.4\std{1.3} & 41.2\std{1.0} & \underline{48.3\std{1.5}} & \textbf{54.1\std{1.6}} \\
9 & 43.4\std{1.0} & 39.6\std{1.6} & 42.8\std{1.4} & 44.8\std{0.5} & 43.7\std{1.4} & 42.9\std{0.7} & 42.9\std{1.4} & \underline{48.6\std{1.1}} & \textbf{54.9\std{1.1}} \\
10 & 44.9\std{0.9} & 41.1\std{1.6} & 44.2\std{1.1} & 46.7\std{1.3} & 45.5\std{1.3} & 44.4\std{1.0} & 44.0\std{0.9} & \underline{50.1\std{1.1}} & \textbf{56.4\std{1.3}} \\
mean & 35.4\std{0.6} & 30.8\std{0.7} & 33.5\std{1.1} & 36.4\std{0.5} & 33.6\std{0.6} & 33.0\std{1.2} & 35.1\std{1.1} & \underline{40.8\std{0.9}} & \textbf{44.4\std{1.0}} \\
\midrule
\multicolumn{10}{@{}l}{\emph{mAP (\%)}} \\
0 & 26.4\std{0.9} & 26.4\std{0.9} & 26.4\std{0.9} & 26.4\std{0.9} & 26.4\std{0.9} & 26.4\std{0.9} & 26.4\std{0.9} & \underline{28.0\std{1.1}} & \textbf{33.6\std{1.0}} \\
1 & 31.3\std{1.1} & 32.2\std{1.9} & 32.4\std{1.3} & 31.5\std{0.5} & 32.4\std{1.1} & 31.5\std{0.9} & 33.0\std{1.9} & \underline{36.0\std{1.2}} & \textbf{42.6\std{1.7}} \\
2 & 34.2\std{0.9} & 34.4\std{0.7} & 37.0\std{2.4} & 34.9\std{1.0} & 36.2\std{2.4} & 34.9\std{2.0} & 36.9\std{1.3} & \underline{40.4\std{1.3}} & \textbf{48.6\std{2.3}} \\
3 & 37.7\std{1.2} & 36.8\std{1.9} & 41.1\std{1.2} & 37.7\std{1.0} & 40.3\std{1.7} & 37.8\std{2.1} & 40.8\std{1.9} & \underline{45.0\std{1.6}} & \textbf{52.3\std{1.5}} \\
4 & 40.9\std{1.2} & 40.7\std{1.1} & 44.5\std{2.3} & 40.4\std{1.3} & 44.8\std{1.7} & 41.0\std{2.3} & 42.7\std{2.1} & \underline{47.6\std{1.8}} & \textbf{54.3\std{1.9}} \\
5 & 42.9\std{1.7} & 42.4\std{2.8} & 47.6\std{2.1} & 43.2\std{1.6} & 47.7\std{1.7} & 43.8\std{2.7} & 43.6\std{2.6} & \underline{50.0\std{2.0}} & \textbf{56.5\std{1.1}} \\
6 & 44.8\std{1.9} & 42.3\std{0.8} & 50.0\std{1.8} & 46.3\std{1.2} & 48.8\std{1.1} & 44.3\std{2.4} & 45.9\std{2.6} & \underline{50.9\std{1.6}} & \textbf{56.7\std{0.9}} \\
7 & 46.4\std{1.8} & 45.3\std{1.2} & 49.6\std{1.6} & 47.5\std{0.8} & 48.4\std{1.4} & 46.3\std{1.7} & 47.4\std{2.2} & \underline{52.4\std{1.1}} & \textbf{59.0\std{1.3}} \\
8 & 47.2\std{1.7} & 46.8\std{1.6} & 49.7\std{1.6} & 48.9\std{1.4} & 51.4\std{2.5} & 48.1\std{1.1} & 47.8\std{2.4} & \underline{53.5\std{1.2}} & \textbf{59.5\std{1.9}} \\
9 & 48.4\std{1.9} & 47.1\std{1.9} & 52.4\std{1.2} & 50.6\std{1.5} & 51.5\std{2.9} & 49.7\std{0.7} & 49.7\std{2.1} & \underline{53.8\std{1.6}} & \textbf{60.1\std{1.7}} \\
10 & 50.0\std{1.2} & 48.1\std{2.2} & 52.3\std{2.0} & 51.9\std{1.9} & 53.2\std{2.1} & 51.0\std{0.6} & 50.7\std{1.9} & \underline{55.0\std{1.2}} & \textbf{61.6\std{1.6}} \\
mean & 40.9\std{1.0} & 40.2\std{0.7} & 43.9\std{1.3} & 41.8\std{0.7} & 43.7\std{0.7} & 41.3\std{1.1} & 42.3\std{1.2} & \underline{46.6\std{1.0}} & \textbf{53.2\std{0.9}} \\
\bottomrule
\end{tabular}

\caption{UKLEX: every acquisition round (\%, mean $\pm$ std over 5 seeds); best in bold, second underlined.}
\label{tab:A-uklex}
\end{table}

\clearpage
%------------------------------------------------------------------------
\section{Ablation and Acquisition Paths}
\label{app:E}

\begin{figure}[!htbp]
\centering
\includegraphics[width=0.8\textwidth]{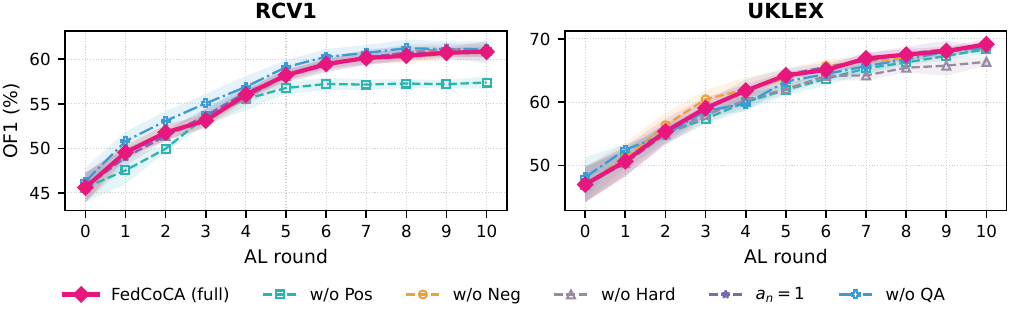}
\caption{OF1 by acquisition round (mean $\pm$ standard deviation over five seeds). Pos, Neg and Hard denote the label-wise, conditional-absence and hard-to-learn paths. QA denotes quality-weighted aggregation. Uniform weights use $a_n=1$.}
\label{fig:A-abl}
\end{figure}

\paragraph{Protocol.} To ablate a path, we replace its candidates with the same number of examples drawn uniformly from $\Uk$ outside the candidates retained from other paths. For ranking, we compare LCPM weights with uniform weights ($a_n=1$) and frequency weights ($a_n=P(n)$). The L$\cup$U variant uses labeled and unlabeled examples to estimate $\Amat_k$ and $\cons$. The variant without quality weighting (w/o QA) uses only client data sizes for aggregation. With $\eta=1$ the quality scores barely differ between clients: over all runs the logged weights $q_k$ lie in $[0.091,0.104]$ for $K=10$ clients, so once $\rho(r)=0$ (after the first $T_0=5$ communication rounds of a run) FedCoCA and FedHarmony aggregate by a nearly uniform average. ``w/o QA'' therefore compares size-weighted with nearly uniform averaging. The quality score $d_k=\Psi(\Amat_k,\cons)$ is computed at the server from each client's $\Amat_k$, so this part, unlike the shared LCPM, is not covered by secure aggregation of the statistics. The ablation was run on RCV1 and UKLEX (Tables~\ref{tab:A-abl-rcv1}, \ref{tab:A-abl-uklex}; Figure~\ref{fig:A-abl}).

\begin{figure}[!htbp]
\centering
\includegraphics[width=\textwidth]{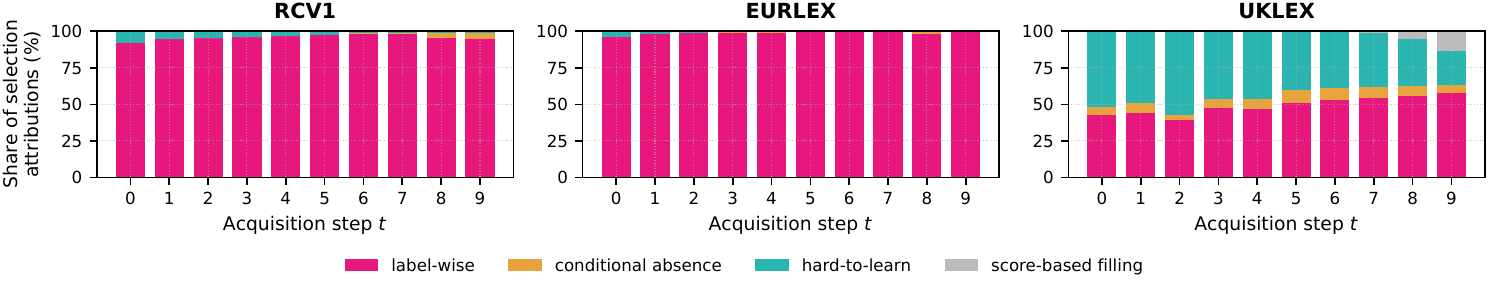}
\caption{Share of selection attributions at each acquisition step, computed from counts pooled across five seeds. An example proposed by two paths counts once for each.}
\label{fig:A-paths}
\end{figure}

\paragraph{Selection attributions.} Each selected example counts once for every path that proposed it. An example added by score to fill the budget counts once under score-based filling. Each share uses the total number of attributions as its denominator (Figure~\ref{fig:A-paths}, Table~\ref{tab:A-paths}). The label-wise path accounts for 96\% of attributions on RCV1 and 99\% on EURLEX. On UKLEX it accounts for 49\%, the hard-to-learn path for 42\%, and the conditional-absence path for 6.5\%. UKLEX has only 18 labels, so drawing up to $N=2$ examples per label initially yields few candidates. Many examples have no predicted label in early rounds. Replacing the hard-to-learn path on UKLEX lowers round-averaged OF1, MaF1 and mAP by 1.5, 2.6 and 2.5 points and final MaF1 by 4.0 points. On RCV1 this path accounts for 3\% of attributions and its replacement has no significant effect.

\paragraph{Other ablations.} On both datasets, removing the conditional-absence path or replacing LCPM weights with uniform weights has no significant effect on round-averaged scores. Frequency weights lower mAP on UKLEX by 0.46 points ($p<0.05$). On RCV1, replacing the hard-to-learn path or using uniform weights raises final MaF1 and mAP by 0.6--0.9 points (Table~\ref{tab:A-design-final}) without a significant change in round-averaged scores. Size-weighted averaging (``w/o QA'') lowers mAP on UKLEX ($-1.25$; MaF1 $-1.25$, not significant) and improves RCV1 ($+0.9$ OF1, $+1.4$ MaF1, $+1.2$ mAP) relative to the nearly uniform averaging of FedCoCA. Using both labeled and unlabeled examples to estimate the LCPMs has no significant effect on any metric.

\begin{table}[!htbp]
\centering
\small
\setlength{\tabcolsep}{3pt}
% generated by analysis/make_latex_tables.py -- do not edit
\begin{tabular}{@{}lrrrrr@{}}
\toprule
Dataset & label-wise & conditional absence & hard-to-learn & score-based filling & attributions \\
\midrule
RCV1 & 96.0 & 0.9 & 3.2 & 0.0 & 6253 \\
EURLEX & 99.0 & 0.3 & 0.7 & 0.0 & 14855 \\
UKLEX & 49.2 & 6.5 & 42.3 & 2.0 & 5461 \\
\bottomrule
\end{tabular}

\caption{Share of selection attributions (\%) across all acquisition steps and five seeds. Each selected example counts once per proposing path or once for score-based filling. The last column gives the mean number of attributions per run, rounded to the nearest integer.}
\label{tab:A-paths}
\end{table}

\begin{table}[!htbp]
\centering
\scriptsize
\setlength{\tabcolsep}{2.6pt}
% generated by analysis/make_latex_tables.py -- do not edit
\begin{tabular}{@{}rcccccccc@{}}
\toprule
Rnd & Full & w/o Pos & w/o Neg & w/o Hard & $a_n{=}1$ & $a_n{=}P(n)$ & stats on L$\cup$U & w/o QA \\
\midrule
\multicolumn{9}{@{}l}{\emph{OF1 (\%)}} \\
0 & \underline{45.6\std{1.7}} & 45.6\std{1.7} & 45.6\std{1.7} & 45.6\std{1.7} & 45.6\std{1.7} & 45.6\std{1.7} & 45.3\std{1.5} & \textbf{46.3\std{1.5}} \\
1 & 49.5\std{0.8} & 47.5\std{1.5} & 49.5\std{0.8} & 49.6\std{0.4} & 49.0\std{1.0} & 49.4\std{0.6} & \underline{50.7\std{0.9}} & \textbf{50.8\std{1.1}} \\
2 & 51.8\std{0.8} & 50.0\std{0.4} & 51.8\std{0.8} & 51.4\std{0.5} & 51.4\std{0.5} & 51.3\std{1.5} & \underline{52.7\std{0.5}} & \textbf{53.1\std{1.1}} \\
3 & 53.1\std{0.7} & 53.6\std{0.9} & 53.1\std{0.7} & 53.4\std{1.1} & 53.7\std{0.8} & 53.2\std{0.9} & \underline{54.0\std{1.4}} & \textbf{55.1\std{1.1}} \\
4 & 56.0\std{0.5} & 55.5\std{1.3} & 56.0\std{0.5} & 55.6\std{0.8} & \underline{56.3\std{0.8}} & 55.9\std{0.9} & 54.9\std{2.0} & \textbf{56.9\std{1.2}} \\
5 & \underline{58.2\std{0.6}} & 56.8\std{0.6} & 58.2\std{0.6} & 58.1\std{0.9} & 58.1\std{0.6} & 58.2\std{0.4} & 57.3\std{1.6} & \textbf{59.1\std{0.8}} \\
6 & 59.5\std{0.6} & 57.2\std{0.7} & 59.5\std{0.6} & \underline{59.5\std{0.8}} & 59.3\std{0.8} & 59.4\std{0.4} & 58.9\std{1.1} & \textbf{60.3\std{0.9}} \\
7 & 60.1\std{0.7} & 57.2\std{0.6} & 60.2\std{0.6} & 60.1\std{0.8} & \underline{60.2\std{0.9}} & 60.2\std{0.7} & 59.9\std{0.9} & \textbf{60.7\std{0.9}} \\
8 & 60.4\std{0.6} & 57.3\std{0.5} & 60.3\std{0.7} & 60.8\std{0.9} & 60.7\std{0.7} & \underline{60.8\std{0.5}} & 60.5\std{0.7} & \textbf{61.2\std{1.0}} \\
9 & 60.7\std{0.5} & 57.2\std{0.5} & 60.6\std{0.6} & \textbf{61.2\std{0.6}} & 60.8\std{0.7} & 60.9\std{0.4} & 60.8\std{0.8} & \underline{61.1\std{0.9}} \\
10 & 60.8\std{0.6} & 57.4\std{0.7} & \underline{61.0\std{1.0}} & 60.9\std{0.7} & 60.8\std{1.2} & 60.5\std{0.5} & 60.8\std{0.9} & \textbf{61.1\std{0.9}} \\
mean & 56.0\std{0.4} & 54.1\std{0.6} & 56.0\std{0.4} & \underline{56.0\std{0.5}} & 56.0\std{0.6} & 56.0\std{0.5} & 56.0\std{0.8} & \textbf{56.9\std{0.6}} \\
\midrule
\multicolumn{9}{@{}l}{\emph{MaF1 (\%)}} \\
0 & 10.6\std{0.6} & 10.6\std{0.6} & 10.6\std{0.6} & 10.6\std{0.6} & 10.6\std{0.6} & 10.6\std{0.6} & \underline{10.7\std{0.6}} & \textbf{11.0\std{0.6}} \\
1 & 14.8\std{0.8} & 13.2\std{0.5} & 14.8\std{0.8} & 14.7\std{0.5} & 14.6\std{0.8} & 14.8\std{0.8} & \underline{14.9\std{0.4}} & \textbf{15.2\std{0.8}} \\
2 & 16.1\std{2.4} & 10.7\std{0.1} & 16.1\std{2.4} & 15.8\std{2.0} & 16.2\std{2.4} & 16.0\std{2.3} & \underline{17.4\std{0.7}} & \textbf{17.9\std{0.6}} \\
3 & 17.0\std{2.0} & 13.9\std{0.8} & 17.0\std{2.0} & 17.0\std{2.4} & 17.1\std{2.2} & 17.8\std{2.5} & \underline{18.9\std{2.2}} & \textbf{19.9\std{2.2}} \\
4 & 19.6\std{1.6} & 16.6\std{0.7} & 19.6\std{1.6} & 19.7\std{1.4} & 19.8\std{2.0} & 19.8\std{1.2} & \underline{20.8\std{2.2}} & \textbf{21.4\std{2.7}} \\
5 & 21.8\std{0.7} & 19.4\std{0.7} & 21.8\std{0.7} & 21.9\std{0.7} & 21.6\std{0.5} & 21.9\std{0.5} & \underline{22.0\std{1.0}} & \textbf{23.6\std{1.7}} \\
6 & 23.8\std{0.7} & 21.3\std{0.9} & 23.8\std{0.7} & 24.1\std{0.8} & 24.0\std{0.5} & 24.0\std{0.4} & \underline{24.2\std{1.2}} & \textbf{25.3\std{0.8}} \\
7 & 25.8\std{0.7} & 22.6\std{1.0} & 25.7\std{0.6} & 25.9\std{0.7} & \underline{26.1\std{0.2}} & 26.0\std{0.4} & 25.4\std{0.8} & \textbf{27.4\std{1.1}} \\
8 & 27.3\std{0.5} & 24.5\std{0.8} & 27.3\std{0.5} & \underline{27.7\std{0.8}} & 27.7\std{0.3} & 27.6\std{0.4} & 27.7\std{1.3} & \textbf{28.5\std{0.8}} \\
9 & 28.7\std{0.7} & 25.8\std{0.3} & 28.8\std{0.8} & \underline{29.3\std{0.6}} & 29.1\std{0.6} & 29.0\std{0.4} & 29.0\std{1.1} & \textbf{29.7\std{0.9}} \\
10 & 29.9\std{0.7} & 27.3\std{0.4} & 30.3\std{0.8} & 30.6\std{0.9} & \underline{30.8\std{0.9}} & 30.2\std{0.5} & 30.3\std{1.1} & \textbf{31.2\std{0.7}} \\
mean & 21.4\std{0.7} & 18.7\std{0.3} & 21.4\std{0.7} & 21.6\std{0.7} & 21.6\std{0.7} & 21.6\std{0.6} & \underline{21.9\std{0.9}} & \textbf{22.8\std{0.9}} \\
\midrule
\multicolumn{9}{@{}l}{\emph{mAP (\%)}} \\
0 & 11.9\std{0.7} & 11.9\std{0.7} & 11.9\std{0.7} & 11.9\std{0.7} & 11.9\std{0.7} & 11.9\std{0.7} & \underline{12.1\std{0.6}} & \textbf{12.4\std{0.7}} \\
1 & 15.8\std{0.7} & 14.6\std{0.4} & 15.8\std{0.7} & 15.6\std{0.6} & 15.6\std{0.8} & 15.8\std{0.8} & \underline{16.0\std{0.5}} & \textbf{16.0\std{0.8}} \\
2 & 17.7\std{1.3} & 15.0\std{0.6} & 17.7\std{1.3} & 17.3\std{0.8} & 17.8\std{1.5} & 17.6\std{1.4} & \underline{18.2\std{0.6}} & \textbf{18.7\std{0.7}} \\
3 & 19.5\std{1.3} & 17.3\std{0.6} & 19.5\std{1.3} & 19.4\std{1.2} & 19.4\std{1.2} & 19.7\std{1.5} & \underline{20.4\std{1.2}} & \textbf{21.1\std{1.2}} \\
4 & 22.1\std{1.1} & 19.7\std{0.6} & 22.1\std{1.1} & 22.0\std{1.0} & 22.2\std{1.2} & 22.0\std{0.8} & \underline{22.6\std{1.4}} & \textbf{23.4\std{1.7}} \\
5 & 24.7\std{1.1} & 22.4\std{0.5} & 24.7\std{1.1} & 24.8\std{1.1} & 24.8\std{0.8} & \underline{24.9\std{0.7}} & 24.5\std{0.8} & \textbf{26.1\std{1.3}} \\
6 & 26.9\std{1.2} & 24.5\std{0.7} & 26.9\std{1.2} & \underline{27.2\std{1.3}} & 27.2\std{0.7} & 27.1\std{0.8} & 26.8\std{0.9} & \textbf{28.7\std{1.2}} \\
7 & 29.2\std{1.0} & 26.2\std{0.4} & 29.2\std{0.9} & 29.3\std{1.3} & 29.5\std{0.9} & \underline{29.6\std{0.7}} & 28.8\std{0.8} & \textbf{30.7\std{1.4}} \\
8 & 31.3\std{1.0} & 28.5\std{0.4} & 31.3\std{1.1} & 31.2\std{1.1} & 31.5\std{0.7} & \underline{31.8\std{0.9}} & 31.0\std{0.9} & \textbf{32.4\std{1.3}} \\
9 & 32.8\std{0.8} & 30.1\std{0.5} & 32.9\std{0.7} & 33.4\std{0.8} & 33.2\std{1.1} & \underline{33.5\std{0.7}} & 32.6\std{1.1} & \textbf{33.9\std{1.0}} \\
10 & 34.4\std{0.8} & 32.0\std{0.6} & 34.7\std{0.6} & 35.0\std{0.9} & \underline{35.2\std{1.1}} & 35.0\std{0.9} & 34.1\std{1.0} & \textbf{35.7\std{0.6}} \\
mean & 24.2\std{0.8} & 22.0\std{0.4} & 24.2\std{0.8} & 24.3\std{0.7} & 24.4\std{0.7} & \underline{24.4\std{0.7}} & 24.3\std{0.7} & \textbf{25.4\std{0.8}} \\
\bottomrule
\end{tabular}

\caption{Ablation on RCV1 by acquisition round (\%, five seeds). Bold and underlining indicate the two highest scores in order. Pos, Neg, Hard and QA are defined in Figure~\ref{fig:A-abl}. Uniform and frequency weights use $a_n=1$ and $a_n=P(n)$, respectively. L$\cup$U includes labeled and unlabeled examples in the LCPM estimates.}
\label{tab:A-abl-rcv1}
\end{table}
\begin{table}[!htbp]
\centering
\scriptsize
\setlength{\tabcolsep}{2.6pt}
% generated by analysis/make_latex_tables.py -- do not edit
\begin{tabular}{@{}rcccccccc@{}}
\toprule
Rnd & Full & w/o Pos & w/o Neg & w/o Hard & $a_n{=}1$ & $a_n{=}P(n)$ & stats on L$\cup$U & w/o QA \\
\midrule
\multicolumn{9}{@{}l}{\emph{OF1 (\%)}} \\
0 & \underline{47.0\std{2.8}} & 47.0\std{2.8} & 47.0\std{2.8} & 47.0\std{2.8} & 47.0\std{2.8} & 47.0\std{2.8} & 46.4\std{1.8} & \textbf{48.1\std{3.2}} \\
1 & 50.7\std{2.3} & \underline{51.3\std{1.6}} & 51.2\std{2.4} & 50.4\std{1.9} & 50.4\std{2.1} & 50.4\std{2.4} & 50.9\std{1.7} & \textbf{52.5\std{0.8}} \\
2 & \underline{55.4\std{2.1}} & 55.1\std{1.5} & \textbf{56.4\std{1.9}} & 54.9\std{1.6} & 55.2\std{1.4} & 54.7\std{2.2} & 55.2\std{1.2} & 54.9\std{0.7} \\
3 & \underline{59.1\std{1.7}} & 57.4\std{0.9} & \textbf{60.5\std{1.4}} & 58.0\std{1.2} & 59.0\std{1.2} & 59.0\std{1.4} & 58.6\std{2.0} & 58.7\std{0.8} \\
4 & 61.8\std{1.0} & 60.0\std{1.2} & \underline{62.0\std{1.9}} & 60.3\std{1.0} & 61.9\std{1.6} & 61.4\std{0.7} & \textbf{62.3\std{1.4}} & 59.7\std{1.2} \\
5 & \underline{64.2\std{0.6}} & 62.0\std{0.9} & 63.7\std{1.4} & 62.1\std{0.7} & \textbf{64.3\std{1.0}} & 63.8\std{0.8} & 63.8\std{1.8} & 63.3\std{0.9} \\
6 & 65.1\std{0.6} & 63.7\std{1.0} & \textbf{65.7\std{1.1}} & 64.2\std{0.6} & 65.6\std{0.6} & 65.1\std{0.9} & \underline{65.7\std{1.2}} & 64.5\std{0.9} \\
7 & \textbf{66.9\std{0.9}} & 65.3\std{0.9} & 66.4\std{0.8} & 64.2\std{0.8} & \underline{66.5\std{1.2}} & 66.2\std{0.9} & 66.2\std{0.8} & 65.7\std{1.1} \\
8 & \underline{67.5\std{0.9}} & 66.3\std{0.5} & 67.0\std{0.8} & 65.4\std{0.8} & \textbf{67.7\std{1.1}} & 67.0\std{0.6} & 67.1\std{0.9} & 66.8\std{0.6} \\
9 & 68.1\std{0.7} & 67.3\std{0.6} & 68.3\std{0.3} & 65.8\std{1.6} & \underline{68.4\std{1.3}} & 68.3\std{0.8} & \textbf{68.5\std{1.0}} & 68.0\std{0.6} \\
10 & \textbf{69.1\std{0.8}} & 68.4\std{0.8} & 68.5\std{0.6} & 66.4\std{0.6} & 68.6\std{0.2} & 68.6\std{0.7} & \underline{68.6\std{0.5}} & 68.6\std{0.8} \\
mean & \underline{61.4\std{1.0}} & 60.3\std{0.9} & \textbf{61.5\std{1.1}} & 59.9\std{1.0} & 61.3\std{1.1} & 61.1\std{1.1} & 61.2\std{1.0} & 61.0\std{0.7} \\
\midrule
\multicolumn{9}{@{}l}{\emph{MaF1 (\%)}} \\
0 & \underline{24.3\std{0.9}} & 24.3\std{0.9} & 24.3\std{0.9} & 24.3\std{0.9} & 24.3\std{0.9} & 24.3\std{0.9} & 23.8\std{1.0} & \textbf{25.2\std{0.9}} \\
1 & 29.8\std{1.5} & 29.2\std{1.6} & \textbf{30.5\std{2.3}} & 28.9\std{1.2} & \underline{30.1\std{1.1}} & 29.3\std{1.5} & 29.1\std{2.2} & 29.6\std{0.8} \\
2 & 34.8\std{2.0} & 33.3\std{1.2} & \textbf{36.1\std{1.8}} & 34.4\std{2.0} & \underline{35.1\std{1.6}} & 34.0\std{2.5} & 34.7\std{1.6} & 33.9\std{1.1} \\
3 & 39.8\std{2.3} & 37.3\std{0.5} & \textbf{41.7\std{1.5}} & 38.5\std{1.4} & 39.6\std{1.5} & 38.7\std{2.3} & \underline{40.1\std{1.3}} & 38.6\std{0.8} \\
4 & 44.0\std{1.3} & 41.0\std{1.0} & \underline{44.8\std{2.5}} & 41.6\std{1.2} & 44.4\std{2.1} & 43.0\std{1.2} & \textbf{45.1\std{1.7}} & 41.7\std{1.2} \\
5 & \underline{47.9\std{0.9}} & 44.4\std{1.2} & 47.7\std{2.2} & 44.0\std{0.7} & 47.3\std{2.5} & 45.7\std{1.9} & \textbf{47.9\std{1.9}} & 45.3\std{1.2} \\
6 & 49.9\std{1.0} & 47.1\std{1.1} & \textbf{50.8\std{1.8}} & 46.8\std{0.8} & 49.4\std{1.5} & 49.4\std{1.6} & \underline{50.7\std{2.0}} & 48.2\std{1.3} \\
7 & \textbf{52.6\std{1.5}} & 49.3\std{1.1} & \underline{52.4\std{2.0}} & 47.9\std{1.2} & 51.5\std{1.7} & 51.2\std{1.4} & 51.7\std{2.2} & 49.9\std{1.2} \\
8 & \textbf{54.1\std{1.6}} & 51.4\std{0.6} & 53.3\std{1.8} & 49.9\std{1.4} & 53.5\std{1.5} & 53.1\std{0.6} & \underline{53.6\std{1.1}} & 52.4\std{0.9} \\
9 & 54.9\std{1.1} & 53.7\std{0.8} & \underline{55.5\std{0.8}} & 51.2\std{2.0} & 55.0\std{1.6} & 55.3\std{1.2} & \textbf{55.7\std{1.3}} & 54.3\std{1.6} \\
10 & \textbf{56.4\std{1.3}} & 55.3\std{0.8} & 56.0\std{0.7} & 52.4\std{1.2} & 55.8\std{0.6} & 55.8\std{0.9} & \underline{56.3\std{0.6}} & 55.8\std{1.2} \\
mean & 44.4\std{1.0} & 42.4\std{0.6} & \textbf{44.8\std{1.3}} & 41.8\std{1.0} & 44.2\std{1.2} & 43.6\std{1.2} & \underline{44.4\std{1.1}} & 43.2\std{0.6} \\
\midrule
\multicolumn{9}{@{}l}{\emph{mAP (\%)}} \\
0 & \underline{33.6\std{1.0}} & 33.6\std{1.0} & 33.6\std{1.0} & 33.6\std{1.0} & 33.6\std{1.0} & 33.6\std{1.0} & 33.3\std{1.1} & \textbf{34.0\std{1.3}} \\
1 & 42.6\std{1.7} & 41.7\std{1.1} & \textbf{43.2\std{1.8}} & 41.1\std{1.3} & 42.1\std{1.5} & 41.8\std{1.2} & 42.4\std{2.4} & \underline{42.8\std{1.8}} \\
2 & \textbf{48.6\std{2.3}} & 45.3\std{1.0} & \underline{48.4\std{1.7}} & 46.2\std{1.5} & 47.3\std{1.5} & 47.2\std{2.4} & 47.2\std{1.7} & 47.0\std{1.2} \\
3 & \textbf{52.3\std{1.5}} & 48.6\std{2.0} & \underline{52.1\std{2.3}} & 48.7\std{2.1} & 51.8\std{1.2} & 51.7\std{1.8} & 51.4\std{2.3} & 50.3\std{1.6} \\
4 & \underline{54.3\std{1.9}} & 51.5\std{3.1} & 53.6\std{2.7} & 51.6\std{1.9} & 53.7\std{2.8} & 53.3\std{1.6} & \textbf{55.4\std{2.1}} & 51.1\std{0.8} \\
5 & \textbf{56.5\std{1.1}} & 53.6\std{1.9} & 55.1\std{2.1} & 53.0\std{1.0} & \underline{56.3\std{1.6}} & 55.8\std{1.6} & 55.5\std{2.6} & 55.3\std{1.9} \\
6 & 56.7\std{0.9} & 55.1\std{1.2} & \underline{57.5\std{1.5}} & 55.3\std{1.6} & 57.2\std{1.2} & \textbf{57.6\std{2.3}} & 57.4\std{2.7} & 55.8\std{2.1} \\
7 & \textbf{59.0\std{1.3}} & 56.8\std{1.6} & 57.8\std{2.1} & 55.7\std{1.5} & \underline{58.5\std{2.0}} & 58.3\std{1.6} & 58.0\std{2.2} & 56.8\std{1.6} \\
8 & \textbf{59.5\std{1.9}} & 57.6\std{0.8} & 58.9\std{1.6} & 57.1\std{1.9} & \underline{59.5\std{2.3}} & 58.8\std{1.2} & 59.2\std{1.6} & 57.8\std{1.8} \\
9 & 60.1\std{1.7} & 58.9\std{1.0} & 60.5\std{0.6} & 57.1\std{2.7} & \underline{60.9\std{1.4}} & 60.7\std{1.1} & \textbf{61.1\std{1.2}} & 59.8\std{1.5} \\
10 & \textbf{61.6\std{1.6}} & 60.3\std{1.6} & 60.6\std{0.9} & 57.7\std{1.5} & 60.9\std{1.1} & \underline{61.0\std{1.0}} & 60.7\std{0.9} & 60.4\std{1.3} \\
mean & \textbf{53.2\std{0.9}} & 51.2\std{1.1} & 52.8\std{1.1} & 50.6\std{1.1} & \underline{52.9\std{1.1}} & 52.7\std{1.0} & 52.9\std{1.4} & 51.9\std{0.7} \\
\bottomrule
\end{tabular}

\caption{Ablation on UKLEX by acquisition round (\%, five seeds). Bold and underlining indicate the two highest scores in order. Pos, Neg, Hard and QA are defined in Figure~\ref{fig:A-abl}. Uniform and frequency weights use $a_n=1$ and $a_n=P(n)$, respectively. L$\cup$U includes labeled and unlabeled examples in the LCPM estimates.}
\label{tab:A-abl-uklex}
\end{table}

\clearpage
%------------------------------------------------------------------------
\section{Heterogeneity and Sensitivity}
\label{app:F}

\begin{figure}[!htbp]
\centering
\includegraphics[width=\textwidth]{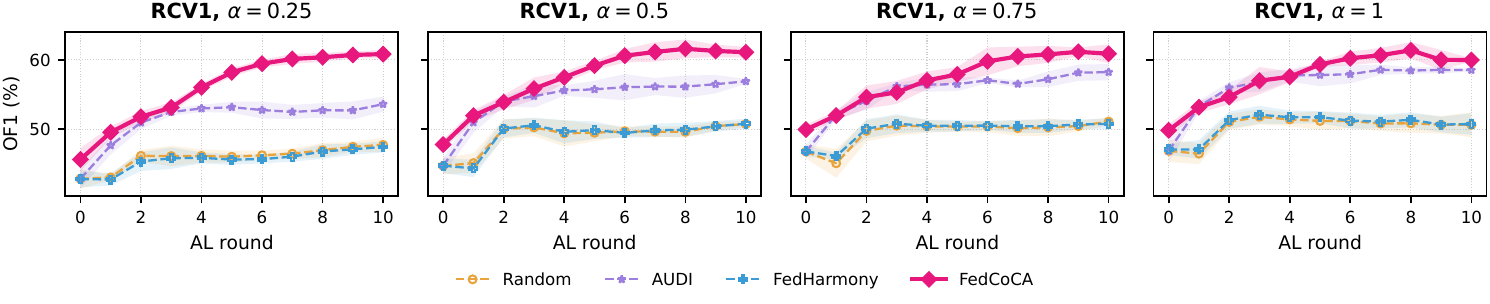}
\caption{RCV1 at four Dirichlet concentrations, OF1 at every round (mean $\pm$ std over 5 seeds).}
\label{fig:A-het}
\end{figure}

\paragraph{Heterogeneity.} Figure~\ref{fig:A-het} and Table~\ref{tab:A-het} repeat Random, AUDI, FedHarmony and FedCoCA on RCV1 with Dirichlet $\alpha\in\{0.25,0.5,0.75,1\}$. FedCoCA is best in all six metrics at every $\alpha$. As the partition becomes less heterogeneous, all methods improve and FedCoCA's OF1 margin over AUDI shrinks (mean 4.7, 3.1, 1.9, 1.2; final 7.2, 4.2, 2.7, 1.5), while its MaF1 margin stays between 2.4 and 4.4 (mean) and 4.5 and 7.3 (final). FedHarmony training with Random acquisition is within 0.4 mean OF1 of FedAvg with Random at every $\alpha$.

\begin{figure}[!htbp]
\centering
\includegraphics[width=.56\textwidth]{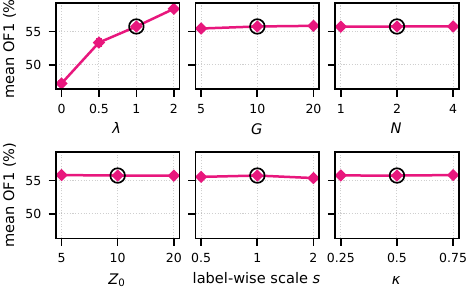}
\caption{Sensitivity on RCV1 (mean OF1 over rounds, seeds 42--44), one hyperparameter varied at a time; circles mark the defaults.}
\label{fig:A-sens}
\end{figure}

\paragraph{Sensitivity.} One hyperparameter at a time is varied around the defaults on RCV1, seeds 42--44 (the default row uses the same three seeds): $\lambda\in\{0,0.5,1,2\}$, $G\in\{5,10,20\}$, $N\in\{1,2,4\}$, $Z_0\in\{5,10,20\}$, $s\in\{0.5,1,2\}$ and $\kappa\in\{0.25,0.5,0.75\}$ (Table~\ref{tab:A-sens}, Figure~\ref{fig:A-sens}). The defaults were fixed before the experiments; no value was selected on test or validation results. Only $\lambda$ has a clear effect, monotone over the range tried: mean OF1 47.2, 53.3, 55.7 and 58.4, mean MaF1 17.9, 19.8, 20.9 and 24.8. A larger alignment weight than our default would therefore likely help. With $\lambda=0$ only quality-weighted aggregation remains, and mean OF1 (47.2) is below FedAvg training with FedCoCA acquisition on the same seeds (49.1), consistent with the negative effect of quality weighting on RCV1. The other five parameters change mean OF1 by at most 0.3 and mean MaF1 and mAP by at most 1.0, within about two standard deviations over the three seeds.

\begin{table}[!htbp]
\centering
\scriptsize
\setlength{\tabcolsep}{2.4pt}
% generated by analysis/make_latex_tables.py -- do not edit
\begin{tabular}{@{}lcccccc@{}}
\toprule
 & \multicolumn{3}{c}{Mean over rounds} & \multicolumn{3}{c}{Final round} \\
\cmidrule(lr){2-4}\cmidrule(l){5-7}
Method & OF1 & MaF1 & mAP & OF1 & MaF1 & mAP \\
\midrule
\multicolumn{7}{@{}l}{\emph{$\alpha = 0.25$}} \\
Random & 45.9\std{0.5} & 15.8\std{0.7} & 18.5\std{0.8} & 47.7\std{1.0} & 21.2\std{1.3} & 25.6\std{1.5} \\
AUDI & \underline{51.3\std{0.5}} & \underline{19.0\std{0.5}} & \underline{20.5\std{0.6}} & \underline{53.6\std{1.1}} & \underline{24.3\std{0.7}} & \underline{26.9\std{1.1}} \\
FedHarmony & 45.5\std{0.4} & 16.0\std{0.6} & 18.7\std{0.6} & 47.4\std{0.8} & 21.7\std{0.9} & 26.4\std{1.0} \\
FedCoCA & \textbf{56.0\std{0.4}} & \textbf{21.4\std{0.7}} & \textbf{24.2\std{0.8}} & \textbf{60.8\std{0.6}} & \textbf{29.9\std{0.7}} & \textbf{34.4\std{0.8}} \\
\midrule
\multicolumn{7}{@{}l}{\emph{$\alpha = 0.5$}} \\
Random & 49.0\std{0.8} & 18.9\std{0.5} & 22.1\std{0.6} & 50.7\std{0.4} & 25.3\std{0.3} & 30.5\std{0.6} \\
AUDI & \underline{54.3\std{0.7}} & \underline{22.6\std{0.6}} & \underline{23.3\std{0.7}} & \underline{56.9\std{0.4}} & \underline{29.8\std{0.6}} & 30.9\std{0.7} \\
FedHarmony & 49.0\std{0.8} & 19.2\std{0.4} & 22.5\std{0.6} & 50.8\std{0.7} & 25.2\std{0.6} & \underline{31.2\std{0.7}} \\
FedCoCA & \textbf{57.4\std{0.6}} & \textbf{27.0\std{1.3}} & \textbf{28.8\std{0.9}} & \textbf{61.1\std{0.8}} & \textbf{37.1\std{1.2}} & \textbf{40.0\std{1.2}} \\
\midrule
\multicolumn{7}{@{}l}{\emph{$\alpha = 0.75$}} \\
Random & 49.6\std{0.9} & 19.8\std{0.2} & 23.1\std{0.3} & 51.1\std{0.6} & 26.0\std{0.3} & 31.5\std{0.8} \\
AUDI & \underline{55.4\std{0.4}} & \underline{24.0\std{0.4}} & \underline{24.2\std{0.3}} & \underline{58.2\std{1.2}} & \underline{31.3\std{1.1}} & 32.3\std{1.0} \\
FedHarmony & 49.8\std{0.7} & 20.0\std{0.3} & 23.5\std{0.2} & 50.8\std{0.8} & 26.0\std{0.2} & \underline{32.5\std{0.6}} \\
FedCoCA & \textbf{57.3\std{0.7}} & \textbf{27.8\std{0.4}} & \textbf{28.8\std{0.6}} & \textbf{60.9\std{1.4}} & \textbf{37.4\std{1.4}} & \textbf{40.5\std{1.2}} \\
\midrule
\multicolumn{7}{@{}l}{\emph{$\alpha = 1$}} \\
Random & 50.3\std{0.9} & 20.7\std{0.5} & 24.3\std{0.6} & 50.6\std{1.8} & 26.5\std{1.0} & 32.8\std{0.9} \\
AUDI & \underline{56.4\std{0.3}} & \underline{25.3\std{0.2}} & \underline{25.3\std{0.3}} & \underline{58.5\std{0.2}} & \underline{32.7\std{1.0}} & 33.5\std{1.1} \\
FedHarmony & 50.5\std{0.8} & 20.8\std{0.6} & 24.4\std{0.7} & 50.7\std{1.6} & 26.8\std{0.9} & \underline{33.7\std{0.8}} \\
FedCoCA & \textbf{57.6\std{0.4}} & \textbf{28.4\std{0.4}} & \textbf{29.0\std{0.3}} & \textbf{60.0\std{0.3}} & \textbf{37.2\std{0.9}} & \textbf{39.9\std{0.7}} \\
\bottomrule
\end{tabular}

\caption{RCV1 across Dirichlet $\alpha$ (\%, 5 seeds); best in bold, second underlined.}
\label{tab:A-het}
\end{table}

\begin{table}[!htbp]
\centering
\scriptsize
\setlength{\tabcolsep}{2.4pt}
% generated by analysis/make_latex_tables.py -- do not edit
\begin{tabular}{@{}lcccccc@{}}
\toprule
 & \multicolumn{3}{c}{Mean over rounds} & \multicolumn{3}{c}{Final round} \\
\cmidrule(lr){2-4}\cmidrule(l){5-7}
Setting & OF1 & MaF1 & mAP & OF1 & MaF1 & mAP \\
\midrule
$\lambda$ = 0 & 47.2\std{0.3} & 17.9\std{0.3} & 20.5\std{0.2} & 49.5\std{2.2} & 23.8\std{1.0} & 27.4\std{0.3} \\
$\lambda$ = 0.5 & 53.3\std{0.5} & 19.8\std{0.8} & 21.9\std{1.0} & 58.1\std{0.9} & 28.0\std{0.3} & 31.8\std{0.9} \\
$\lambda$ = 1 (default) & 55.7\std{0.2} & 20.9\std{0.4} & 23.7\std{0.4} & 60.5\std{0.5} & 29.6\std{0.7} & 34.0\std{0.8} \\
$\lambda$ = 2 & 58.4\std{0.3} & 24.8\std{0.9} & 27.7\std{0.3} & 60.3\std{1.3} & 32.1\std{1.3} & 37.3\std{0.2} \\
\midrule
$G$ = 5 & 55.4\std{0.3} & 21.7\std{0.5} & 24.1\std{0.6} & 59.8\std{1.2} & 30.6\std{1.4} & 34.5\std{1.2} \\
$G$ = 10 (default) & 55.7\std{0.2} & 20.9\std{0.4} & 23.7\std{0.4} & 60.5\std{0.5} & 29.6\std{0.7} & 34.0\std{0.8} \\
$G$ = 20 & 55.8\std{0.1} & 21.8\std{0.5} & 24.7\std{0.6} & 60.4\std{1.1} & 31.1\std{1.2} & 35.4\std{1.3} \\
\midrule
$N$ = 1 & 55.7\std{0.3} & 21.2\std{0.5} & 24.1\std{0.5} & 60.1\std{1.1} & 30.0\std{0.7} & 34.7\std{1.2} \\
$N$ = 2 (default) & 55.7\std{0.2} & 20.9\std{0.4} & 23.7\std{0.4} & 60.5\std{0.5} & 29.6\std{0.7} & 34.0\std{0.8} \\
$N$ = 4 & 55.7\std{0.3} & 21.3\std{0.2} & 23.5\std{0.3} & 60.7\std{1.3} & 30.8\std{0.4} & 34.4\std{0.6} \\
\midrule
$Z_0$ = 5 & 55.8\std{0.2} & 21.6\std{0.3} & 24.2\std{0.2} & 60.2\std{0.3} & 30.1\std{0.7} & 34.8\std{0.6} \\
$Z_0$ = 10 (default) & 55.7\std{0.2} & 20.9\std{0.4} & 23.7\std{0.4} & 60.5\std{0.5} & 29.6\std{0.7} & 34.0\std{0.8} \\
$Z_0$ = 20 & 55.7\std{0.3} & 21.1\std{0.7} & 23.9\std{0.6} & 60.2\std{0.9} & 29.8\std{0.6} & 34.5\std{1.0} \\
\midrule
$s$ (label-wise) = 0.5 & 55.5\std{0.0} & 21.2\std{0.5} & 23.9\std{0.7} & 60.5\std{0.8} & 30.4\std{0.8} & 34.7\std{1.3} \\
$s$ (label-wise) = 1 (default) & 55.7\std{0.2} & 20.9\std{0.4} & 23.7\std{0.4} & 60.5\std{0.5} & 29.6\std{0.7} & 34.0\std{0.8} \\
$s$ (label-wise) = 2 & 55.4\std{0.1} & 21.1\std{0.5} & 23.7\std{0.7} & 59.9\std{0.6} & 29.6\std{0.6} & 34.1\std{0.9} \\
\midrule
$\kappa$ = 0.25 & 55.7\std{0.2} & 20.9\std{0.4} & 23.7\std{0.4} & 60.5\std{0.6} & 30.0\std{0.8} & 34.3\std{0.6} \\
$\kappa$ = 0.5 (default) & 55.7\std{0.2} & 20.9\std{0.4} & 23.7\std{0.4} & 60.5\std{0.5} & 29.6\std{0.7} & 34.0\std{0.8} \\
$\kappa$ = 0.75 & 55.8\std{0.2} & 21.0\std{0.5} & 23.7\std{0.6} & 60.6\std{1.1} & 30.0\std{0.6} & 34.3\std{1.2} \\
\bottomrule
\end{tabular}

\caption{Hyperparameter sensitivity on RCV1 (\%, seeds 42--44), one parameter varied at a time.}
\label{tab:A-sens}
\end{table}

\clearpage
%------------------------------------------------------------------------
\section{Runtime and Communication}
\label{app:G}

\paragraph{Measurement.} Wall-clock time is recorded per section---local training, client-side label statistics, server-side pooling, grouping and aggregation, and acquisition---with CUDA synchronization at section boundaries; validation and test evaluation are excluded. The ten clients are simulated one after another on one GPU, and three runs share an NVIDIA L40S, so absolute times are pessimistic for a real deployment but comparable across methods. Traffic is counted at 32 bits per value: model weights up and down; label statistics up ($\numk$: $C^2$ values, $\denk$: $C$) and down ($\cons$ and the group assignment); and acquisition messages (FedCoCA: statistics from the trained shared model, $n_k$, and $\cons$ with the marginals; OrigCRAB: label counts; FairFAL: one scalar per client).

\paragraph{Results.} Table~\ref{tab:A-cost} reports the cost per run. The extra traffic is at most 0.17\% of the model traffic, because the label statistics have $C^2+C$ entries against 6.2--6.6M model parameters. FedCoCA training takes 7.5, 19.5 and 5.8 seconds per communication round on RCV1, EURLEX and UKLEX, against 2.5, 6.1 and 2.1 for FedAvg; the label statistics and the server side account for only 0.1--0.3 seconds of it, so the overhead is the alignment loss, which is computed on every mini-batch in our implementation. FedHarmony costs about the same (8.3, 20.6, 6.6). FedCoCA acquisition takes 0.5--1.2 seconds per acquisition round, comparable to Uncertainty and AUDI and far below BESRA (11--213 seconds) and LoGo (14--55 seconds), which need MC-dropout passes or an additional local model.

\begin{table}[!htbp]
\centering
\small
\setlength{\tabcolsep}{4pt}
% generated by analysis/make_latex_tables.py -- do not edit
\begin{tabular}{@{}lccccccc@{}}
\toprule
Method & comm.\ rds & s/comm.\ rd & corr.\ s/rd & acq.\ s/AL rd & total min & extra MB & extra \% \\
\midrule
\multicolumn{8}{@{}l}{\emph{RCV1}} \\
Random & 472\std{7} & 2.48\std{0.12} & 0.001\std{0.000} & 0.0\std{0.0} & 19.5\std{1.0} & 0.0\std{0.0} & 0.000 \\
Uncertainty & 568\std{23} & 2.59\std{0.19} & 0.001\std{0.000} & 0.6\std{0.1} & 24.6\std{1.7} & 0.0\std{0.0} & 0.000 \\
AUDI & 562\std{19} & 2.66\std{0.16} & 0.002\std{0.000} & 1.4\std{0.1} & 25.1\std{1.2} & 0.0\std{0.0} & 0.000 \\
BESRA & 470\std{6} & 2.33\std{0.17} & 0.001\std{0.000} & 93.5\std{3.3} & 33.8\std{1.3} & 0.0\std{0.0} & 0.000 \\
FairFAL & 574\std{10} & 2.79\std{0.22} & 0.002\std{0.000} & 4.9\std{0.4} & 27.5\std{2.2} & 0.0\std{0.0} & 0.000 \\
LoGo & 568\std{33} & 2.59\std{0.23} & 0.001\std{0.000} & 17.5\std{1.0} & 27.5\std{3.6} & 0.0\std{0.0} & 0.000 \\
OrigCRAB & 522\std{29} & 2.61\std{0.24} & 0.001\std{0.000} & 3.6\std{0.4} & 23.4\std{3.2} & 7.8\std{0.0} & 0.003 \\
FedHarmony & 476\std{5} & 8.30\std{0.69} & 0.683\std{0.031} & 0.0\std{0.0} & 65.9\std{5.8} & 372.3\std{3.8} & 0.165 \\
FedCoCA & 498\std{17} & 7.51\std{0.51} & 0.134\std{0.008} & 0.6\std{0.0} & 62.5\std{4.9} & 399.3\std{13.5} & 0.167 \\
FedCoCA train + Random & 468\std{4} & 8.94\std{1.62} & 0.158\std{0.029} & 0.0\std{0.0} & 69.7\std{12.5} & 367.8\std{3.1} & 0.166 \\
FedHarmony + CRAB & 504\std{31} & 9.57\std{1.39} & 0.829\std{0.114} & 3.4\std{0.3} & 81.4\std{14.5} & 402.0\std{24.0} & 0.166 \\
\midrule
\multicolumn{8}{@{}l}{\emph{EURLEX}} \\
Random & 448\std{4} & 6.11\std{0.03} & 0.002\std{0.000} & 0.0\std{0.0} & 45.6\std{0.2} & 0.0\std{0.0} & 0.000 \\
Uncertainty & 488\std{10} & 5.70\std{0.45} & 0.002\std{0.000} & 1.0\std{0.1} & 46.5\std{2.9} & 0.0\std{0.0} & 0.000 \\
AUDI & 492\std{10} & 5.60\std{0.23} & 0.002\std{0.000} & 2.4\std{0.2} & 46.3\std{2.0} & 0.0\std{0.0} & 0.000 \\
BESRA & 448\std{4} & 6.01\std{0.46} & 0.001\std{0.000} & 212.7\std{7.3} & 80.3\std{2.7} & 0.0\std{0.0} & 0.000 \\
FairFAL & 490\std{0} & 6.24\std{0.53} & 0.002\std{0.000} & 10.0\std{0.9} & 52.6\std{4.5} & 0.0\std{0.0} & 0.000 \\
LoGo & 474\std{8} & 6.06\std{0.57} & 0.002\std{0.000} & 54.9\std{2.1} & 57.1\std{5.1} & 0.0\std{0.0} & 0.000 \\
OrigCRAB & 452\std{7} & 6.30\std{0.38} & 0.002\std{0.000} & 7.4\std{0.3} & 48.7\std{3.0} & 7.7\std{0.0} & 0.003 \\
FedHarmony & 444\std{5} & 20.57\std{2.40} & 1.273\std{0.022} & 0.0\std{0.0} & 152.3\std{18.6} & 340.4\std{3.8} & 0.153 \\
FedCoCA & 530\std{13} & 19.46\std{1.09} & 0.256\std{0.011} & 1.2\std{0.0} & 172.1\std{10.2} & 416.1\std{9.7} & 0.155 \\
FedCoCA train + Random & 516\std{8} & 16.09\std{1.79} & 0.227\std{0.014} & 0.0\std{0.0} & 138.2\std{13.7} & 397.6\std{6.2} & 0.153 \\
FedHarmony + CRAB & 446\std{8} & 16.01\std{1.66} & 1.182\std{0.073} & 6.7\std{0.2} & 120.2\std{12.7} & 349.6\std{6.1} & 0.154 \\
\midrule
\multicolumn{8}{@{}l}{\emph{UKLEX}} \\
Random & 758\std{7} & 2.14\std{0.05} & 0.001\std{0.000} & 0.0\std{0.0} & 27.0\std{0.7} & 0.0\std{0.0} & 0.000 \\
Uncertainty & 692\std{22} & 2.36\std{0.22} & 0.002\std{0.000} & 0.4\std{0.1} & 27.3\std{2.4} & 0.0\std{0.0} & 0.000 \\
AUDI & 630\std{25} & 2.29\std{0.22} & 0.002\std{0.000} & 0.9\std{0.1} & 24.3\std{3.2} & 0.0\std{0.0} & 0.000 \\
BESRA & 752\std{12} & 2.40\std{0.18} & 0.002\std{0.000} & 11.2\std{0.3} & 31.9\std{2.0} & 0.0\std{0.0} & 0.000 \\
FairFAL & 674\std{21} & 2.17\std{0.16} & 0.001\std{0.000} & 3.2\std{0.2} & 24.9\std{2.2} & 0.0\std{0.0} & 0.000 \\
LoGo & 726\std{15} & 2.15\std{0.09} & 0.001\std{0.000} & 13.5\std{0.4} & 28.3\std{1.7} & 0.0\std{0.0} & 0.000 \\
OrigCRAB & 694\std{15} & 2.34\std{0.06} & 0.002\std{0.000} & 1.5\std{0.1} & 27.4\std{0.7} & 0.3\std{0.0} & 0.000 \\
FedHarmony & 770\std{0} & 6.61\std{0.26} & 0.516\std{0.039} & 0.0\std{0.0} & 84.9\std{3.3} & 19.6\std{0.0} & 0.005 \\
FedCoCA & 766\std{8} & 5.76\std{0.41} & 0.108\std{0.006} & 0.5\std{0.0} & 73.6\std{5.5} & 20.2\std{0.2} & 0.005 \\
FedCoCA train + Random & 768\std{4} & 5.08\std{0.71} & 0.099\std{0.008} & 0.0\std{0.0} & 65.0\std{9.1} & 20.0\std{0.1} & 0.005 \\
FedHarmony + CRAB & 762\std{7} & 5.90\std{0.74} & 0.465\std{0.040} & 1.2\std{0.1} & 75.2\std{9.8} & 19.6\std{0.2} & 0.005 \\
\bottomrule
\end{tabular}

\caption{Cost per run (mean $\pm$ std over 5 seeds): communication rounds over all 11 training stages; training seconds per communication round (all 10 clients); of which label statistics and pooling; acquisition seconds per acquisition round; total minutes (training and acquisition); extra traffic beyond model weights (MB per run and \% of model traffic).}
\label{tab:A-cost}
\end{table}

\clearpage
%------------------------------------------------------------------------
\section{Implementation Details}
\label{app:H}

\paragraph{Data.} RCV1: the LIBSVM release of the RCV1 topic data (stemmed tokens); the 102 most frequent training topics are requested, of which 101 occur; the test set is the first 6,223 test documents. EURLEX: the LexGLUE version (100 EuroVoc concepts). UKLEX: the original UK-LEX release with 18 labels (document body, else title). For EURLEX and UKLEX, text is lower-cased and split into alphanumeric tokens. The vocabulary consists of the 50,000 most frequent training tokens plus padding and unknown tokens. Official development splits are not used; 10\% of each training split is held out with the seed before partitioning. This validation set is fully labeled, held by the server, used by every method only for early stopping and not counted in the annotation budget; it is larger than the initial labeled pools (2,315 / 5,500 / 2,000 versus 1,041 / 2,475 / 898 documents for seed 42). Table~\ref{tab:A-data} gives sizes and budgets.

\paragraph{Protocol.} The remaining training data are split over ten clients by a Dirichlet distribution over labels with concentration $\alpha$. Each client's initial labeled pool is a random 5\% of its data, drawn with the seed and identical for all methods; each client selects 3\% of its data per round for annotation. In every acquisition round the model is re-initialized from the same initial weights and trained by federated averaging (or the method's own aggregation) for at most 70 communication rounds of 5 local epochs on the labeled pools, with early stopping on validation OF1 (checked every 10 rounds, patience 3) and the best checkpoint restored.

\paragraph{Baselines.} All acquisition baselines run on FedAvg training with the same schedule.
\emph{Uncertainty} queries the top instances by $\sum_c(1-|2p_c-1|)$.
\emph{AUDI} (adapted from \cite{huang2013active}) scores $U(x)=\sum_c p_c(1-p_c)$ and selects greedily by $U(x)$ times one minus the largest cosine similarity of the instance's penultimate-layer features to those already selected.
\emph{BESRA} \cite{tan2024harnessing} uses three MC-dropout passes, a random estimation pool of 100 instances, the expected change of the beta score with parameters $(0.1,3)$, and k-means on the change vectors, querying the instance nearest to each centre.
\emph{FairFAL} \cite{zong2026federated}, adapted to multi-label outputs: the server computes an imbalance ratio from the clients' predicted label rates; each client trains a local model, chooses the global or local model for querying by the divergence of their predicted label rates (threshold 0.75), builds a candidate pool of four times the budget from per-label entropy and prototype similarity, and selects by greedy k-center in feature space.
\emph{LoGo} \cite{kim2023rethinking}, adapted to multi-label outputs: a local model is trained for 20 epochs, BADGE-style gradient embeddings of the unlabeled pool are projected to 256 dimensions and clustered into $B_k$ clusters, and the instance with the highest summed binary entropy under the global model is queried from each cluster.
\emph{OrigCRAB} \cite{qi2025multi}: CRAB's label-wise, negative and hard paths on co-occurrence counted from the labeled pools (aggregated by the server, or local with ``own counts''), the threshold rule $\negcons>2\sigma$, the beta proper scoring rule under three MC-dropout passes weighted by CRAB's correlation attention (Eqs.~13--14 of \cite{qi2025multi}: the normalized matrix $\hat A[m,n]=A[m,n]/(\gamma\max_{m'}A[m',n])$ is summed over $n$, i.e.\ row sums; FedCoCA sums over $m$, i.e.\ column sums), and k-means on the scores.
\emph{FedHarmony} \cite{kou2026fedharmony}, re-implemented from the paper: phi coefficients of each client's predictions over its whole local data, a leave-one-out mean of the other clients' matrices as each client's target, per-client spectral groups, and the same block-wise alignment distance, $\lambda$, $G$, quality map and schedule as FedCoCA; the paper does not specify the alignment distance and weight, and we use FedCoCA's values for the rest for comparability. CMAL \cite{yu2022cmal} is excluded because it queries example--label pairs, and KAFAL \cite{cao2023knowledge} because its knowledge-specialized sampling and knowledge-compensatory update are defined on the class distribution of softmax classifiers, with no direct counterpart for independent sigmoid outputs; LoGo and FairFAL represent federated active learning. Table~\ref{tab:A-components} lists the components of every method.
The other baselines' hyperparameters follow the original papers; none was tuned.

\paragraph{Hardware and software.} PyTorch 2.7 with CUDA 12.8 on NVIDIA L40S GPUs (two unweighted BCE runs on an NVIDIA A100, Appendix~\ref{app:C}), mixed precision, gradient-norm clipping at 1.0; three runs share one GPU. A FedCoCA run takes about 1 hour on RCV1 and UKLEX and 2--3 hours on EURLEX.

\begin{table}[!htbp]
\centering
\footnotesize
\setlength{\tabcolsep}{2pt}
\begin{tabular}{@{}lrrr@{}}
\toprule
 & RCV1 & EURLEX & UKLEX \\
\midrule
labels $C$ & 101 & 100 & 18 \\
training pool (10 clients) & 20{,}834 & 49{,}500 & 18{,}000 \\
validation (early stopping) & 2{,}315 & 5{,}500 & 2{,}000 \\
test & 6{,}223 & 5{,}000 & 8{,}500 \\
client sizes (seed 42) & 1{,}610--2{,}826 & 3{,}447--7{,}551 & 330--3{,}427 \\
max.\ tokens & 256 & 512 & 512 \\
initially labeled (5\%) & 1{,}041 & 2{,}475 & 898 \\
selected per acquisition round (3\%) & 625 & 1{,}485 & 540 \\
labeled after 10 rounds & 7{,}291 & 17{,}325 & 6{,}298 \\
TextCNN parameters & 6.22M & 6.59M & 6.56M \\
\bottomrule
\end{tabular}
\caption{Datasets and budgets ($\alpha=0.25$). Client sizes and labeling counts are shown for seed 42. Totals vary slightly across seeds because each client rounds its own allocation.}
\label{tab:A-data}
\end{table}
\clearpage

\begin{table}[H]
\centering
\scriptsize
\setlength{\tabcolsep}{3pt}
\begin{tabular}{@{}l>{\raggedright\arraybackslash}p{2.7cm}>{\raggedright\arraybackslash}p{1.4cm}>{\raggedright\arraybackslash}p{2.4cm}>{\raggedright\arraybackslash}p{2.6cm}>{\raggedright\arraybackslash}p{3.3cm}c@{}}
\toprule
Method & Training alignment & Aggregation & Label relationships & Candidate pool & Score and selection & Passes \\
\midrule
FedAvg + Random & -- & data size & -- & all of $\Uk$ & uniform & 1 \\
Uncertainty & -- & data size & -- & all of $\Uk$ & top-$B_k$ summed uncertainty & 1 \\
AUDI & -- & data size & -- & all of $\Uk$ & uncertainty $\times$ feature diversity, greedy & 1 \\
BESRA & -- & data size & -- & random pool of 100 & expected beta-score change, k-means & 3 \\
FairFAL & -- & data size & none (predicted label rates) & $4B_k$ by entropy and prototypes & greedy k-center (global or local model) & 1 \\
LoGo & -- & data size & -- & all of $\Uk$ & local-model gradient clusters, max global entropy & 2 \\
OrigCRAB & -- & data size & label counts of the labeled pools & label-wise, $\negcons>2\sigma$, hard & beta score, attention row sums, k-means & 3 \\
FedHarmony & phi, all local data; mean of other clients & quality-weighted & model predictions & all of $\Uk$ & uniform (Random) & 1 \\
FedCoCA & $\cons$, labeled pools; shared LCPM & quality-weighted & model predictions ($\cons$, lift) & label-wise, lift $<\kappa$, hard & uncertainty, LCPM column sums, top-$B_k$ & 1 \\
\bottomrule
\end{tabular}
\caption{Components of every method. Passes: forward passes per unlabeled instance at acquisition. Quality-weighted aggregation is nearly uniform in our runs (Appendix~\ref{app:E}). In the factorial study, the acquisition rules are also run on FedHarmony and FedCoCA training.}
\label{tab:A-components}
\end{table}

\begin{table}[H]
\centering
\small
\setlength{\tabcolsep}{3pt}
\begin{tabular}{@{}lp{9.5cm}@{}}
\toprule
Clients / partition & 10, Dirichlet $\alpha=0.25$ \\
Backbone & TextCNN, emb.\ 128, kernels $\{2,3,4\}$ $\times$ 128, dropout 0.5 \\
Optimiser & AdamW, lr $10^{-3}$, weight decay $10^{-4}$, batch 32 \\
Loss & BCE, positive weights $(1-\pi_{kc})/\pi_{kc}$ clipped to $[0.1,50]$ \\
Federated schedule & $\le$70 comm.\ rounds per AL round, 5 local epochs \\
Early stopping & val.\ OF1 every 10 comm.\ rounds, patience 3 \\
Active learning & 10 rounds, 5\% initial, 3\% per round \\
Alignment & $\lambda=1$, $G=10$ groups (spectral clustering) \\
Quality aggregation & $\eta=1$, $T_0=5$ \\
Acquisition & $N=2$, $Z_0=10$, $s=1$, $\kappa=0.5$, $\gamma=2$ \\
BESRA / OrigCRAB & beta rule $(0.1, 3)$, 3 MC-dropout passes \\
Seeds & 42--46 (sensitivity: 42--44) \\
\bottomrule
\end{tabular}
\caption{Hyperparameters (identical for all methods that use them).}
\label{tab:A-hyper}
\end{table}

\section{Reproducibility}
\label{app:I}

\begin{itemize}
\item \emph{Code.} The code and records for the 519 reported runs are available at \url{https://github.com/Qingfeng-Liu/FedCoCA}. The datasets are public. The project README describes the expected files and directory layout. Three scripts cover these runs in batches of 419, 50, and 50. They resume after interruption and write one JSON record per run. The file \texttt{experiments.py} defines the experimental plan, and \texttt{jobs.txt} lists the commands.
\item \emph{Records.} Each record contains the full configuration and, for every acquisition round, all metrics, the number of communication rounds, the validation score, the per-path acquisition log, the conditional-probability error diagnostics, and the measured runtime and traffic. The analysis scripts use these records to produce the performance tables and data figures. Table~\ref{tab:A-rule} uses the original training labels and the RCV1 topic hierarchy.
\item \emph{Hyperparameters.} Final values are in Table~\ref{tab:A-hyper}; the values tried and the selection criterion (none; defaults fixed in advance) are in Appendix~\ref{app:F}.
\item \emph{Infrastructure.} Appendices~\ref{app:G} and \ref{app:H}.
\end{itemize}

\end{document}